\documentclass{article}

\usepackage[T1]{fontenc}
\usepackage{microtype}
\usepackage{graphicx}
\usepackage{subcaption}
\usepackage{booktabs}
\usepackage{hyperref}

\ifdefined\anonymous
  \usepackage{icml2027}
\else
  \usepackage[preprint]{icml2027}
  \hypersetup{pdfsubject={}}
\fi

\usepackage{amsmath}
\usepackage{amssymb}
\usepackage{xcolor}
\usepackage{enumitem}
\usepackage[capitalize,noabbrev]{cleveref}

\newcommand{\bfp}{BF16}
\newcommand{\fpp}{FP32}

\newcommand{\sciqa}{Science Q\&A}
\newcommand{\countdown}{Countdown}

\newcommand{\runin}[1]{\textbf{#1}}

\newcounter{finding}
\newcommand{\finding}[1]{\refstepcounter{finding}\textbf{Finding~\thefinding: #1}}
\newcommand{\additional}{\emph{Additional findings.}}

\newenvironment{researchquestion}
  {\begin{center}\begin{minipage}{0.92\linewidth}\itshape\centering}
  {\end{minipage}\end{center}}



\newcommand{\turned}[1]{\rotatebox{90}{#1}}

\newcommand{\paperSftLostShenfeld}{12.1}
\newcommand{\paperSdftLostShenfeld}{1.0}
\newcommand{\paperGapShenfeld}{11.1}
\newcommand{\sdftFlops}{2.5}
\newcommand{\paperSftLostJoshi}{4.65}
\newcommand{\paperSdftLostJoshi}{4.02}
\newcommand{\paperGapJoshi}{0.63}

\newcommand{\numRuns}{100}
\newcommand{\runsAloneNote}{Two more runs are left out of the table and of the counts: their partners in the other precision have not run yet. One enters one comparison (\cref{tab:sdft-detail}). }

\newcommand{\sciTrainRows}{2,674}
\newcommand{\sciTestItems}{507}
\newcommand{\cdTrainRows}{10,000}
\newcommand{\cdValItems}{1,000}
\newcommand{\cdHeldItems}{256}
\newcommand{\sciUntouched}{32.3}
\newcommand{\cdUntouched}{49.9}
\newcommand{\untouchedAverage}{65.4}
\newcommand{\windowSci}{10}
\newcommand{\windowCd}{20}
\newcommand{\bootResamples}{10,000}

\newcommand{\precisionSettings}{eight}
\newcommand{\gapSciStd}{9.6}

\newcommand{\lostSciHighBf}{11.8}

\newcommand{\accSciStdBf}{69.6}
\newcommand{\accSciStdFp}{69.0}
\newcommand{\lostSciStdBf}{1.36}
\newcommand{\lostSciStdFp}{10.94}
\newcommand{\readSciStd}{9.58 [8.34, 10.83]}
\newcommand{\readSciHalf}{11.79 [10.57, 12.99]}
\newcommand{\readCdMid}{16.61 [15.13, 18.08]}
\newcommand{\readCdStd}{15.42 [14.36, 16.50]}
\newcommand{\gapSciLow}{1.4}
\newcommand{\gapSciMid}{4.2}
\newcommand{\gapSciHigh}{12.1}
\newcommand{\gapCdLow}{3.3}
\newcommand{\gapCdMidFinal}{16.3}
\newcommand{\gapCdStdFinal}{15.7}
\newcommand{\lostCdStdBf}{17.2}
\newcommand{\lostCdStdFp}{32.8}
\newcommand{\readFpLowerSci}{9.51 [8.24, 10.80]}
\newcommand{\readFpLowerCd}{28.98 [27.46, 30.54]}
\newcommand{\readAccDropSciBf}{14.40 [10.65, 18.15]}
\newcommand{\readRateGapSci}{8.19 [6.55, 9.86]}
\newcommand{\readRateGapCd}{12.37 [10.65, 14.13]}
\newcommand{\readCrossSci}{0.08 [$-$0.82, 0.98]}
\newcommand{\readCrossCd}{13.10 [11.72, 14.44]}
\newcommand{\accSciLowBf}{55.2}
\newcommand{\accSciLowFp}{68.9}
\newcommand{\lostSciLowFp}{1.43}

\newcommand{\readSciLowFinal}{1.39 [0.32, 2.45]}
\newcommand{\readSciMidFinal}{4.16 [3.00, 5.31]}
\newcommand{\readSciHighFinal}{12.06 [10.48, 13.62]}
\newcommand{\readCdLowFinal}{3.30 [2.05, 4.57]}
\newcommand{\readCdMidFinal}{16.28 [14.79, 17.75]}
\newcommand{\readCdStdFinal}{15.67 [14.60, 16.77]}
\newcommand{\readSciMidSeedA}{4.65 [3.31, 6.01]}
\newcommand{\readSciMidSeedB}{4.51 [3.23, 5.83]}
\newcommand{\readSciHighMatch}{11.58 [10.04, 13.11]}
\newcommand{\readRiseSciMid}{2.77 [1.27, 4.27]}
\newcommand{\readRiseSciStd}{5.42 [3.83, 7.05]}
\newcommand{\readRiseSciHigh}{2.20 [$-$0.04, 4.40]}
\newcommand{\readRiseCdMid}{12.99 [11.15, 14.82]}
\newcommand{\readRiseCdStd}{$-$0.62 [$-$2.39, 1.21]}
\newcommand{\readHalfRateCd}{1.09 [0.19, 2.00]}
\newcommand{\readSameLayoutSci}{$-$0.19 [$-$1.26, 0.90]}
\newcommand{\readAccSciLow}{13.71 [10.16, 17.36]}
\newcommand{\readAccDropCdFp}{9.00 [7.25, 10.80]}
\newcommand{\readAccCdBf}{$-$0.45 [$-$2.15, 1.20]}

\newcommand{\loraRuns}{29}
\newcommand{\loraLostMax}{2.5}
\newcommand{\loraEarlierOver}{six}
\newcommand{\loraEarlierMax}{3.6}

\newcommand{\loraLostMin}{0.3}
\newcommand{\readLoraPrecSci}{$-$0.06 [$-$0.54, 0.43]}
\newcommand{\readLoraPrecCd}{$-$0.06 [$-$0.68, 0.56]}
\newcommand{\readLoraCdFp}{32.13 [30.60, 33.65]}
\newcommand{\readLoraCdBf}{16.40 [15.03, 17.75]}
\newcommand{\readLoraCdFpMatch}{32.26 [30.75, 33.77]}
\newcommand{\readLoraCdBfMatch}{16.63 [15.29, 17.96]}
\newcommand{\readLoraAccCdFp}{10.35 [8.60, 12.25]}
\newcommand{\readLoraAccCdBf}{3.95 [2.45, 5.40]}
\newcommand{\readLoraSciFp}{10.02 [8.66, 11.43]}
\newcommand{\readLoraSciBf}{0.38 [$-$0.80, 1.53]}
\newcommand{\readLoraAccSciFp}{3.55 [0.39, 6.61]}
\newcommand{\readLoraAccSciBf}{5.72 [2.46, 8.97]}
\newcommand{\readLoraSciFpMatch}{11.25 [9.59, 12.92]}
\newcommand{\readLoraSciBfMatch}{1.16 [$-$0.15, 2.47]}
\newcommand{\readLoraPrecSciHigh}{$-$0.12 [$-$0.62, 0.38]}
\newcommand{\readLoraPrecCdHigh}{0.84 [0.02, 1.68]}
\newcommand{\readLoraPrecSmallA}{0.37 [$-$0.17, 0.92]}
\newcommand{\readLoraPrecSmallB}{0.41 [$-$0.22, 1.08]}
\newcommand{\readLoraCdBfMatchOther}{16.59 [15.23, 17.92]}
\newcommand{\zeroAdapterAverage}{65.45}
\newcommand{\untouchedAverageExact}{65.44}
\newcommand{\loraPrecSettings}{eight}
\newcommand{\loraPrecSettingsTwoSeeds}{six}
\newcommand{\loraPrecSettingsOneSeed}{two}
\newcommand{\readLoraPrecSciLower}{0.04 [$-$0.45, 0.53]}
\newcommand{\readLoraSciHighFp}{22.60 [20.93, 24.25]}
\newcommand{\readLoraSciHighBf}{10.47 [8.79, 12.16]}
\newcommand{\readLoraPrecSciTop}{$-$0.29 [$-$0.89, 0.28]}
\newcommand{\readLoraPrecAccSciTop}{$-$1.38 [$-$4.04, 1.18]}
\newcommand{\readLoraPrecAccSciTopSeedA}{$-$4.14 [$-$7.89, $-$0.39]}
\newcommand{\readLoraPrecAccSciTopSeedB}{1.38 [$-$2.37, 5.13]}
\newcommand{\readLoraTopSciBf}{0.54 [$-$0.56, 1.63]}
\newcommand{\loraTopAccBar}{6.00}
\newcommand{\readLoraTopAccSciBf}{0.79 [$-$1.97, 3.55]}
\newcommand{\loraAccSciStdFp}{65.5}
\newcommand{\loraAccSciHighFp}{66.0}
\newcommand{\loraAccSciTopFp}{70.4}
\newcommand{\loraTopBfAcc}{69.0}
\newcommand{\loraTopBfLost}{2.21}
\newcommand{\loraTopSeedSwing}{14}
\newcommand{\loraAdapterChangedMin}{81}
\newcommand{\loraAdapterChangedMax}{84}

\newcommand{\readSdftPrecSciLow}{1.34 [0.36, 2.28]}
\newcommand{\readSdftPrecSciMid}{4.39 [3.32, 5.49]}
\newcommand{\readSdftPrecSciStd}{6.86 [5.61, 8.12]}
\newcommand{\readSdftPrecSciHalf}{11.76 [10.49, 13.03]}
\newcommand{\readSdftPrecSciHigh}{9.26 [8.10, 10.48]}
\newcommand{\readSdftPrecCd}{11.70 [10.30, 13.07]}
\newcommand{\sdftPrecSettings}{seven}
\newcommand{\sdftPrecRead}{six}

\newcommand{\readSdftPrecSciLowMatch}{1.10 [0.13, 2.04]}
\newcommand{\readSdftPrecAccSciLow}{7.50 [4.24, 10.65]}
\newcommand{\readSdftPrecSciMidMatch}{4.51 [3.45, 5.60]}
\newcommand{\readSdftPrecSciHalfMatch}{11.94 [10.66, 13.20]}
\newcommand{\sdftPrecStdApartA}{17}
\newcommand{\sdftPrecStdApartB}{15}
\newcommand{\readSdftPrecCdMatch}{7.30 [6.08, 8.53]}
\newcommand{\readSdftPrecAccCd}{17.65 [15.50, 19.85]}
\newcommand{\sdftComparisons}{18}
\newcommand{\sdftLowCount}{eight}
\newcommand{\sdftLowSciCount}{seven}
\newcommand{\sdftLowGainMin}{$-$0.3}
\newcommand{\sdftLowGainMax}{0.4}
\newcommand{\sdftHighSciCount}{five}
\newcommand{\sdftHighSciGainMin}{0.4}
\newcommand{\sdftHighSciGainMax}{6.5}
\newcommand{\sdftHighSciClearOfZero}{three}
\newcommand{\sdftHighCdCount}{four}
\newcommand{\sdftHighCdGainMin}{10.4}
\newcommand{\sdftHighCdGainMax}{18.0}

\newcommand{\readSdftSciHalfBf}{0.36 [$-$0.52, 1.28]}
\newcommand{\readSdftSciHalfFp}{0.39 [$-$0.73, 1.51]}

\newcommand{\sciPrecisionGap}{11.8}
\newcommand{\sciMethodBound}{0.4}
\newcommand{\mixedSdftLead}{12.15}
\newcommand{\mixedSftLead}{11.39}
\newcommand{\mixedLeadSeedMin}{10.5}
\newcommand{\mixedLeadSeedMax}{15.0}
\newcommand{\sdftFpSeedGaps}{$-$0.17, +3.77 and $-$2.43}
\newcommand{\methodAccMin}{68.64}
\newcommand{\methodAccMax}{69.69}
\newcommand{\readSdftSciHalfFpMatch}{0.70 [$-$0.41, 1.79]}
\newcommand{\readSdftSciHighFpMatch}{4.87 [3.28, 6.41]}
\newcommand{\readSdftSeedMore}{2.43 [0.98, 3.85]}
\newcommand{\sdftSeedNoTag}{72}
\newcommand{\readSdftLowMatchA}{$-$0.02 [$-$0.59, 0.55]}
\newcommand{\readSdftLowMatchB}{0.36 [$-$0.67, 1.40]}
\newcommand{\readSdftLowMatchC}{0.07 [$-$1.00, 1.13]}
\newcommand{\readSdftCdBf}{12.71 [11.34, 14.08]}
\newcommand{\readSdftCdFp}{16.68 [15.39, 18.04]}
\newcommand{\readSdftCdBfRest}{10.47 [8.96, 11.92]}
\newcommand{\readSdftCdFpMatchLow}{18.70 [17.39, 20.09]}
\newcommand{\readSdftCdFpMatchHigh}{16.94 [15.66, 18.31]}
\newcommand{\readSdftAccCdBf}{10.85 [8.25, 13.40]}
\newcommand{\readSdftAccCdFp}{12.20 [10.05, 14.40]}
\newcommand{\accCdSdftBf}{69.1}
\newcommand{\accCdSftBf}{80.0}
\newcommand{\accCdSdftFp}{86.8}
\newcommand{\accCdSftFp}{74.6}
\newcommand{\readMethodSwing}{23.05 [20.30, 25.90]}

\newcommand{\readHeldCdBf}{$-$14.06 [$-$18.95, $-$9.18]}
\newcommand{\readHeldCdFp}{10.94 [7.03, 14.84]}
\newcommand{\readMethodHeldSwing}{25.00 [20.12, 30.08]}
\newcommand{\readSdftPrecCdMid}{3.65 [2.29, 5.05]}
\newcommand{\readSdftPrecCdMidMatch}{2.52 [1.42, 3.66]}
\newcommand{\readSdftPrecAccCdMid}{17.60 [14.60, 20.70]}
\newcommand{\readSdftCdMidFp}{16.58 [14.99, 18.17]}
\newcommand{\readSdftCdMidBf}{1.89 [0.94, 2.88]}
\newcommand{\sdftCdMidBfGainA}{2.37}
\newcommand{\sdftCdMidBfGainB}{1.41}
\newcommand{\readSdftCdMidBfMatch}{1.42 [0.42, 2.47]}
\newcommand{\readSdftAccCdMidBf}{15.95 [13.40, 18.45]}
\newcommand{\readSdftAccCdMidFp}{3.30 [0.70, 5.90]}
\newcommand{\readSdftHeldCdMidBf}{16.21 [11.13, 21.48]}
\newcommand{\readSdftHeldCdMidFp}{0.00 [$-$5.08, 5.08]}
\newcommand{\sdftCdMidBfApartA}{167}
\newcommand{\sdftCdMidBfApartB}{152}
\newcommand{\sdftAccSciSame}{11}
\newcommand{\sdftAccSciCount}{12}
\newcommand{\readSdftAccSciMidFp}{4.34 [1.28, 7.50]}
\newcommand{\precEffectSciMin}{1.3}
\newcommand{\precEffectSciMax}{12.1}
\newcommand{\methodEffectSciMin}{$-$0.3}
\newcommand{\methodEffectSciMax}{6.5}
\newcommand{\precEffectCdSdft}{11.7}
\newcommand{\precEffectCdSft}{15.7}
\newcommand{\methodEffectCdBf}{12.7}
\newcommand{\methodEffectCdFp}{16.7}

\newcommand{\precPairs}{16}

\newcommand{\precPairMean}{9.26}
\newcommand{\precPairMin}{1.3}
\newcommand{\precPairMax}{17.9}
\newcommand{\changedPairsBfMin}{8.7}
\newcommand{\changedPairsBfMax}{59.7}
\newcommand{\changedPairsFpMin}{62.3}
\newcommand{\changedPairsFpMax}{89.6}
\newcommand{\gapLargest}{16.3}
\newcommand{\rateFactorSci}{5.3}
\newcommand{\rateFactorSciHigh}{1.9}
\newcommand{\rateFactorCd}{2.1}
\newcommand{\lossBudget}{2}
\newcommand{\littleLostBf}{six}
\newcommand{\littleLostFp}{one}
\newcommand{\littleLostFpAll}{two}
\newcommand{\fpSettings}{nine}
\newcommand{\loraPairs}{14}
\newcommand{\loraPrecMean}{0.32}
\newcommand{\matchedPrecPairs}{seven}
\newcommand{\matchedFullMean}{10.13}
\newcommand{\matchedLoraMean}{0.18}
\newcommand{\matchedFullMin}{4.03}
\newcommand{\matchedLoraMax}{0.49}
\newcommand{\loraAccBfAhead}{six}
\newcommand{\fullMidBfAcc}{65.19}
\newcommand{\loraMidBfAcc}{61.74}
\newcommand{\fullMidBfGain}{0.07}
\newcommand{\loraMidBfLoss}{0.99}
\newcommand{\budgetSciFull}{69.6}
\newcommand{\budgetSciLora}{70.4}
\newcommand{\budgetCdLora}{84.9}
\newcommand{\budgetCdFull}{81.9}
\newcommand{\budgetSciAnswersApart}{four}
\newcommand{\budgetSciLoraLost}{1.91}
\newcommand{\budgetSciFullLost}{1.36}
\newcommand{\tunedFullAcc}{67.9}
\newcommand{\tunedFullLost}{0.43}
\newcommand{\tunedLoraAcc}{66.9}
\newcommand{\tunedLoraLost}{1.29}
\newcommand{\tunedAnswersApart}{five}
\newcommand{\readSdftLowerAcc}{4.63 [1.87, 7.50]}
\newcommand{\readSdftLowerLost}{0.39 [$-$0.45, 1.23]}

\newcommand{\bridgeLostBf}{3.7}
\newcommand{\bridgeLostFp}{12.0}
\newcommand{\bridgeLostFpOurs}{13.4}

\newcommand{\bridgeSdftLostBf}{3.3}
\newcommand{\bridgeSdftLostFp}{11.4}
\newcommand{\readBridgeSdftTheirScoring}{8.14 [6.99, 9.30]}
\newcommand{\readBridgeMethodBf}{0.40 [$-$0.45, 1.28]}
\newcommand{\readBridgeMethodFp}{0.63 [$-$0.43, 1.73]}
\newcommand{\readBridgeTheirScoring}{8.37 [7.25, 9.49]}
\newcommand{\oursSftBfStd}{1.4}
\newcommand{\oursSftFpStd}{10.9}
\newcommand{\oursSdftBfStd}{1.1}
\newcommand{\oursSdftFpStd}{8.2}
\newcommand{\oursSdftFpScoresRelease}{8.4}
\newcommand{\oursSdftFpLow}{1.5}
\newcommand{\acrossSettingsFpMin}{9.4}
\newcommand{\acrossSettingsFpMax}{11.9}
\newcommand{\acrossSettingsBf}{10.7}
\newcommand{\paperSftHighLostJoshi}{16.2}
\newcommand{\sdftGainSciMax}{6.5}

\newcommand{\paperSftIfevalShenfeld}{39.0}
\newcommand{\paperSftRestShenfeld}{6.7}
\newcommand{\oursSftFpIfeval}{45.3}
\newcommand{\oursSftFpRest}{4.1}
\newcommand{\releasedSftLarge}{6.57}
\newcommand{\releasedSftSampled}{95.4}

\newcommand{\ifevalGapSciStd}{36.0}

\newcommand{\choiceGapSci}{2.31}
\newcommand{\choiceGapCd}{13.52}
\newcommand{\choiceGapCdMatch}{13.50}
\newcommand{\benchSciBfIfeval}{9.2}

\newcommand{\benchSciFpRest}{4.1}
\newcommand{\benchSciBfRestGain}{0.2}
\newcommand{\benchSciFpIfevalShare}{69}
\newcommand{\readRestSciStd}{4.29 [3.08, 5.50]}
\newcommand{\benchCdBfCode}{51.5}
\newcommand{\benchCdBfIfeval}{40.7}
\newcommand{\benchCdFpCode}{65.9}
\newcommand{\benchCdFpIfeval}{66.3}
\newcommand{\benchCdBfOthersMax}{4.7}
\newcommand{\benchCdFpThreeMin}{17}
\newcommand{\benchCdFpThreeMax}{25}
\newcommand{\benchCdFpLast}{4.4}

\newcommand{\readRestCdStdFinal}{13.68 [12.62, 14.82]}
\newcommand{\readRestCdStd}{13.55 [12.50, 14.66]}
\newcommand{\readRestSciLow}{0.49 [$-$0.64, 1.59]}
\newcommand{\readRestSciMid}{2.18 [1.04, 3.33]}
\newcommand{\readRestSciHigh}{10.48 [8.74, 12.20]}
\newcommand{\readRestCdLow}{2.65 [1.24, 4.06]}
\newcommand{\readRestCdMid}{12.83 [11.20, 14.41]}
\newcommand{\readLoraSciFpIfeval}{40.39 [36.23, 44.45]}
\newcommand{\readLoraSciFpRest}{3.94 [2.53, 5.41]}
\newcommand{\computeLinesFp}{507}
\newcommand{\computeLinesBf}{220}
\newcommand{\computeLinesFpLow}{501}
\newcommand{\computeLinesFpMid}{499}
\newcommand{\computeLinesBfMid}{2}
\newcommand{\benchCdBfIfevalLow}{29.4}
\newcommand{\benchCdBfIfevalHigh}{51.9}

\newcommand{\changedStdBf}{33}
\newcommand{\changedStdFp}{86}
\newcommand{\freezeShare}{59}

\newcommand{\changedLowBf}{9}

\newcommand{\changedHighBf}{60}
\newcommand{\changedLowFp}{62}

\newcommand{\changedHighFp}{90}
\newcommand{\changedLargeBf}{3}
\newcommand{\changedSmallBf}{77}
\newcommand{\changedLargeMidBf}{0.01}
\newcommand{\changedLargeHighBf}{39}
\newcommand{\changedLargeFp}{83}
\newcommand{\changedSmallFp}{90}
\newcommand{\changedLargeLowFp}{49}
\newcommand{\changedLargeMidFp}{72}
\newcommand{\changedLargeHighFp}{88}
\newcommand{\sdftBfBandChanged}{3.3}
\newcommand{\readFreezeLarge}{6.09 [4.97, 7.25]}
\newcommand{\readFreezeRandom}{4.87 [3.66, 6.08]}
\newcommand{\readFreezeBetween}{1.22 [0.45, 2.04]}
\newcommand{\freezeRuleBar}{5.05}
\newcommand{\freezeGap}{7.12}
\newcommand{\freezeLargeShare}{85}
\newcommand{\freezeRandomShare}{68}

\newcommand{\resetUnedited}{37.5}
\newcommand{\resetLarge}{58.2}
\newcommand{\resetRandom}{59.3}
\newcommand{\resetUntouched}{73.9}
\newcommand{\resetKeptLarge}{40}
\newcommand{\resetKeptRandom}{42}
\newcommand{\readResetBetween}{$-$1.11 [$-$4.25, 1.85]}
\newcommand{\resetPerTenthLow}{3.5}
\newcommand{\resetPerTenthHigh}{3.9}

\newcommand{\distRuns}{13}
\newcommand{\distLowBound}{0.3}
\newcommand{\distBfMoved}{0.91}
\newcommand{\distFpMoved}{0.83}
\newcommand{\distBfLost}{1.4}
\newcommand{\distFpLost}{4.3}
\newcommand{\distBfLostExact}{1.44}
\newcommand{\distFpLostExact}{4.34}
\newcommand{\distAnswersApart}{one}
\newcommand{\distLowFpMoved}{0.37}
\newcommand{\distLowBfMoved}{0.38}
\newcommand{\distLowFpLost}{1.56}
\newcommand{\distLowBfLost}{0.05}
\newcommand{\distLowAnswersApart}{11}
\newcommand{\distLowFpMovedOther}{0.38}
\newcommand{\distLowBfMovedOther}{0.39}
\newcommand{\distLowFpLostOther}{1.31}
\newcommand{\distLowBfGainedOther}{0.19}
\newcommand{\distLowAnswersApartOther}{27}
\newcommand{\distTimes}{2.5}

\newcommand{\methodAccSwingWhole}{23}

\newcommand{\sciUpdates}{168}
\newcommand{\sciUpdatesHalf}{336}
\newcommand{\cdUpdates}{626}
\newcommand{\cutRows}{31}
\newcommand{\sdftSciUpdates}{166}
\newcommand{\sdftSciUpdatesHalf}{334}
\newcommand{\sdftCdUpdates}{624}
\newcommand{\loraSmallWeights}{40.4}
\newcommand{\loraSmallShare}{0.53}
\newcommand{\loraLargeWeights}{645.9}
\newcommand{\loraLargeShare}{8.5}
\newcommand{\trainMinutesBfMin}{10}
\newcommand{\trainMinutesBfMax}{11}
\newcommand{\trainMinutesFpMin}{17}
\newcommand{\trainMinutesFpMax}{18}
\newcommand{\gpuHoursMin}{11.5}
\newcommand{\gpuHoursMax}{17.5}
\newcommand{\itemsHellaswag}{10,042}
\newcommand{\baseHellaswag}{62.0}
\newcommand{\itemsHumaneval}{164}
\newcommand{\baseHumaneval}{65.9}
\newcommand{\itemsIfeval}{541}
\newcommand{\baseIfeval}{73.9}
\newcommand{\itemsMmlu}{14,042}
\newcommand{\baseMmlu}{71.9}
\newcommand{\itemsTruthfulqa}{817}
\newcommand{\baseTruthfulqa}{47.9}
\newcommand{\itemsWinogrande}{1,267}
\newcommand{\baseWinogrande}{71.1}
\newcommand{\sciUntouchedRight}{164}
\newcommand{\repeatBaseCount}{16}
\newcommand{\repeatBaseSame}{nine}
\newcommand{\repeatBaseMin}{156}
\newcommand{\repeatBaseMax}{171}
\newcommand{\repeatTrainedMin}{1.6}
\newcommand{\repeatTrainedMax}{4.5}
\newcommand{\repeatLargest}{15}
\newcommand{\repeatLargestPoints}{3.0}
\newcommand{\sigmaSft}{0.38}

\newcommand{\thresholdSingle}{2.33}
\newcommand{\sigmaSdft}{1.17}
\newcommand{\thresholdSdft}{5.05}
\newcommand{\thresholdSdftSingle}{7.14}

\newcommand{\listedSft}{35}
\newcommand{\listedLora}{29}
\newcommand{\listedSdft}{36}
\newcommand{\precRunPairs}{17}
\newcommand{\layoutBfOne}{1.45}
\newcommand{\layoutBfTwo}{1.44}
\newcommand{\layoutFpOne}{11.31}
\newcommand{\layoutFpTwo}{10.93}
\newcommand{\heldStillRuns}{four}
\newcommand{\scoredSets}{317}
\newcommand{\scoredEarlier}{217}
\newcommand{\scoredSecondOnly}{16}
\newcommand{\scoredSecondOnlySft}{four}
\newcommand{\scoredSecondOnlySdft}{twelve}
\newcommand{\scoredOthers}{33}

\newcommand{\orderedMixed}{two}
\newcommand{\orderedSettings}{15}
\newcommand{\orderedSets}{212}
\newcommand{\orderedLeast}{0.65}
\newcommand{\lowCheckpoints}{three}
\newcommand{\lowWindow}{20}
\newcommand{\runSpike}{22}
\newcommand{\spikeUpdate}{44}
\newcommand{\spikeLoss}{7.12}
\newcommand{\spikeNorm}{2,312}
\newcommand{\spikeLossBf}{1.12}
\newcommand{\spikeNormBf}{3.77}
\newcommand{\spikeRight}{45}
\newcommand{\spikeAccuracy}{8.9}
\newcommand{\spikeRecovered}{120}
\newcommand{\spikeFinalRight}{355}
\newcommand{\runNamed}{78}
\newcommand{\namedAnswers}{115}
\newcommand{\namedRight}{187}
\newcommand{\namedFirst}{298}
\newcommand{\runDip}{17}
\newcommand{\dipRight}{66}
\newcommand{\dipFinalRight}{337}
\newcommand{\runNoTag}{94}

\newcommand{\cdSetAside}{606}
\newcommand{\ifevalOursBase}{73.9}
\newcommand{\ifevalPaperBase}{74.3}
\newcommand{\ifevalOursReleased}{66.4}
\newcommand{\ifevalPaperReleased}{66.8}
\newcommand{\ifevalPerInstructionBase}{73.6}
\newcommand{\ifevalPerInstructionReleased}{51.7}

\newcommand{\haifaDepartment}{Department of Computer Science, University of Haifa}

\makeatletter
\newcommand{\noAffiliationMarks}{\renewcommand{\@pa}[1]{}}
\newcommand{\printCorrespondenceOnly}{\global\icml@noticeprintedtrue
  {\let\thefootnote\relax\footnotetext{\hspace*{-\footnotesep}\raggedright
    Correspondence to: \icmlcorrespondingauthor@text.}}}
\makeatother

\icmltitlerunning{Less Precision, Less Forgetting}

\begin{document}

\twocolumn[
  \icmltitle{Less Precision, Less Forgetting: \\
    How Weight Precision Shapes Skill Retention During LLM Fine-Tuning}

  \begin{icmlauthorlist}
    \ifdefined\ispreprint
      \definecolor{authorblue}{HTML}{173E63}
      \large\color{authorblue}
      \noAffiliationMarks
    \fi
    \icmlauthor{Eran Nahum}{haifa}%
    \ifdefined\ispreprint\qquad\fi
    \icmlauthor{Alaa Maalouf}{haifa}%
    \ifdefined\ispreprint
      \par\smallskip
      {\normalsize\sffamily\bfseries\color[HTML]{006B68}GOATS Lab\par}
      {\normalsize\normalfont\color[HTML]{33495B}\haifaDepartment\par}
    \fi
  \end{icmlauthorlist}

  \ifdefined\ispreprint\else       %
    \icmlaffiliation{haifa}{\haifaDepartment}
  \fi
  \icmlcorrespondingauthor{Eran Nahum}{\mbox{erann1987@gmail.com}}

  \icmlkeywords{fine-tuning, catastrophic forgetting, continual learning, training precision,
    bfloat16, LoRA, self-distillation, learning rate}

  \ifdefined\ispreprint
    \vskip 0.18in
  \else
    \vskip 0.3in
  \fi
]

\ifdefined\ispreprint
  \printCorrespondenceOnly
\else
  \printAffiliationsAndNotice{\raggedright}
\fi

\begin{abstract}
Fine-tuning teaches a language model new skills, but often at the cost of
forgetting old ones. Existing approaches to reduce forgetting also come at a
cost: low-rank adaptation and small learning rates can limit learning, while
self-distillation fine-tuning (SDFT) reportedly requires about \sdftFlops{}
times the FLOPs of supervised fine-tuning (SFT). Moreover, prior studies
report substantially different benefits of SDFT: on the same model and task,
one reports \paperGapShenfeld{} points less forgetting than SFT, while another
reports only \paperGapJoshi{} points. Both studies use bfloat16 computation.

In this paper, we show that, perhaps surprisingly, the precision used to
store the weights, gradients, and optimizer states during fine-tuning can
substantially affect forgetting. Specifically, even when using the same
precision for computation, storing these quantities in bfloat16 instead of
float32 consistently reduced forgetting across all the full SFT
configurations we tested, by up to \gapLargest{} points on average, without
necessarily compromising accuracy on the new task. A possible explanation is
that many computed updates are too small to change the corresponding weights
after rounding. We further show that storage precision can have a larger
effect on forgetting than the choice of fine-tuning algorithm itself, and can
even reverse which algorithm achieves higher accuracy on the new task.
Finally, we show that the effect of the learning rate on both learning and
forgetting depends on storage precision, suggesting that the two should be
tuned jointly. Training precision is not merely an implementation detail. It
can change the scientific conclusions we draw about how language models
learn and forget.

\end{abstract}
\ifdefined\ispreprint\vspace*{\fill}\fi

\begin{figure}[t]
  \centering
  \includegraphics[width=\linewidth]{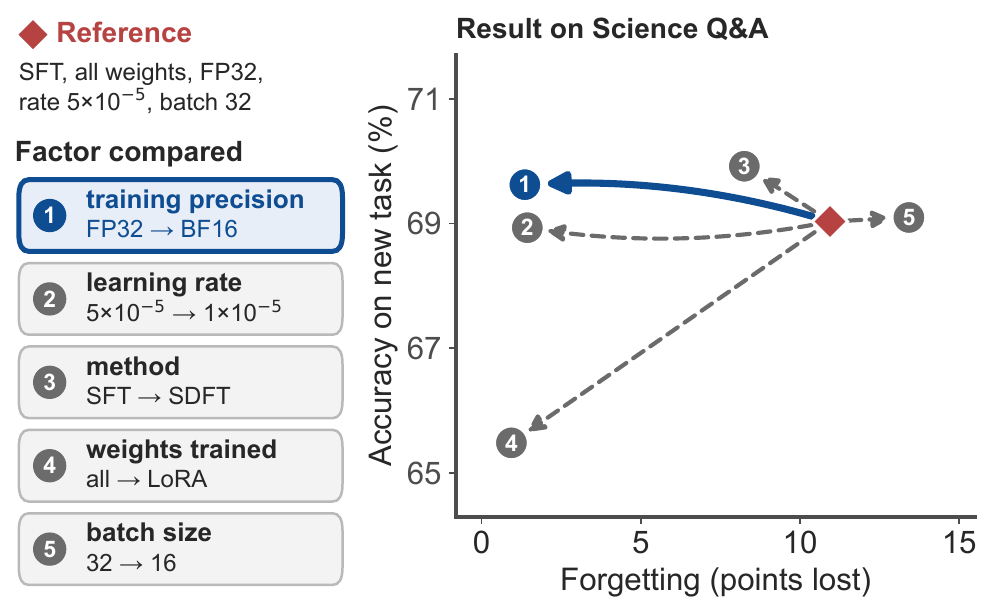}
  \caption{(i)~The diamond marks full supervised fine-tuning (SFT) on \sciqa{}.
  Each point averages two or three final models. (ii)~The solid arrow
  changes only training precision. Storing weights, gradients and optimizer
  states in bfloat16 (\bfp{}) instead of float32 (\fpp{}), with bfloat16
  computation in both, cut forgetting from \oursSftFpStd{} to \oursSftBfStd{}
  points with no detectable accuracy change. On \countdown{}, forgetting
  fell from \lostCdStdFp{} to \lostCdStdBf{} and accuracy rose on average.
  (iii)~Dashed arrows change several things (\cref{app:factors}). A fivefold
  lower rate with \fpp{} (arrow~2) reduced forgetting by about as much on
  \sciqa{} and more on \countdown{}. (iv)~Arrow~3 compares SFT with
  self-distillation fine-tuning (SDFT). On \countdown{}, changing precision
  reversed their accuracy ranking (\cref{fig:method-precision}B).}
  \label{fig:factors}
\end{figure}

\section{Introduction}
\label{sec:introduction}

Fine-tuning teaches a language model a new task. It can also make the model worse at what it
could do before: the model \emph{forgets}~\citep{kirkpatrick2017overcoming}. This forgetting
stands in the way of continual learning, in which a model learns one new task after another
and should keep its earlier skills. Recent work names
several factors that decide how much is forgotten. One is the learning method. Self-distillation
fine-tuning (SDFT) trains the model to follow a copy of itself that is shown the reference
answer, instead of the reference answer itself. It is reported to forget far less than
standard supervised fine-tuning (SFT)~\citep{shenfeld2026selfdistillation}. Another is which
weights are trained. Low-rank adaptation (LoRA)~\citep{hu2021lora} freezes the model's weights
and trains a small set of added weights. On code and on math, at the usual low ranks, it is
reported to learn less than full fine-tuning and to forget less~\citep{biderman2024lora}. A third is the learning
rate.
With a lower learning rate, SFT itself keeps most of what the model knew, at a similar gain on
the new task~\citep{joshi2026tune}.

\runin{The gap.} On the same model and task, two of these studies disagree. \citet{shenfeld2026selfdistillation} fine-tune
Qwen2.5-7B-Instruct on a science question-answering task, and report that SFT loses
\paperSftLostShenfeld{} points on the average of six benchmarks of earlier skills, and that
SDFT loses \paperSdftLostShenfeld{}.
\citet{joshi2026tune} revisit this task; at the same
learning rate and batch size for both methods, their SFT loses \paperSftLostJoshi{} points and
their SDFT \paperSdftLostJoshi{}. The advantage of SDFT shrinks from \paperGapShenfeld{} points
to \paperGapJoshi{}. They had difficulty reproducing the forgetting that was reported for SFT, and do not know the source of this discrepancy. This leads to our question:

\begin{researchquestion}
How does training precision affect what language models learn and forget, and can it
change the conclusions we draw when comparing fine-tuning methods?
\end{researchquestion}

\runin{A neglected factor: training precision.} Even with bfloat16 computation,
forgetting depends on how we store weights, gradients and optimizer states.
Standard mixed precision adds each update to a 32-bit copy of the
weights~\citep{micikevicius2017mixed}. In our \fpp{} runs, we also store gradients
and optimizer states in float32. In our \bfp{} runs, we keep all three in
bfloat16~\citep{zamirai2020revisiting}. Both papers report only ``bfloat16'',
which does not distinguish these two settings.

The two differ in what happens to a small update. A bfloat16 number has 8 significant bits, so
a weight $w$ can only change in steps of about $w/256$ to $w/128$. With rounding to the
nearest value, an update smaller than half a step is rounded away, and the weight stays where
it was~\citep{zamirai2020revisiting}. The AdamW optimizer~\citep{loshchilov2019decoupled}
usually moves a weight by about the learning rate or less in one update, whatever the size of
the weight~\citep{kingma2015adam}. At a common fine-tuning learning
rate of $5\times10^{-5}$, such a step is too small for a weight larger than about $0.016$, and
in our runs almost none of these weights changed with \bfp{}. With \fpp{} the 32-bit copy
keeps far smaller updates, which can add up. The same learning rate can therefore
change the weights much less with \bfp{} than with \fpp{}. We do not compress the
model. We vary the precision during training and score every model in bfloat16.

\begin{table*}[t]
  \caption{What we ran: \numRuns{} fine-tuning runs of Qwen2.5-7B-Instruct. \runsAloneNote{}Learning
  rates are in units of $10^{-5}$. $^\dagger$~Run with \fpp{} only. The batch size of 16 was run at
  a learning rate of $5\times10^{-5}$ only. ``Seeds'' counts the training seeds of a
  setting: one learning rate, batch size and precision. A repeat adds a run, not a seed
  (\cref{app:runs}).}
  \label{tab:design}
  \centering
  \small
  \begin{tabular}{lllllllr}
    \toprule
    Task & Method & Weights trained & Learning rates & Batch sizes & Precisions & Seeds & Runs \\
    \midrule
    \sciqa{} & SFT & all & 0.5$^\dagger$, 1, 2.5, 5, 10 & 32, 16 & both & 1--3 & 23 \\
 & SFT & LoRA, rank 256 & 2.5, 5, 10, 20 & 32 & both & 2 & 16 \\
 & SFT & LoRA, rank 16 & 5, 20, 50$^\dagger$ & 32 & both & 1 & 5 \\
 & SDFT & all & 1, 2.5, 5, 10 & 32, 16 & both & 2--3 & 26 \\
 & SDFT & all but \freezeShare\% held still & 5 & 32 & \fpp{} only & 2 & 4 \\
\midrule
\countdown{} & SFT & all & 1, 2.5, 5 & 32 & both & 2 & 12 \\
 & SFT & LoRA, rank 256 & 5, 10 & 32 & both & 2 & 8 \\
 & SDFT & all & 2.5, 5 & 32 & both & 1--2 & 6 \\
\midrule
\multicolumn{7}{l}{All runs} & 100 \\
\bottomrule

  \end{tabular}
\end{table*}

\runin{Our contribution.} We show that training precision is not an
implementation detail but a fundamental experimental variable. It can
determine how much a language model learns, how much it forgets, and even
which fine-tuning method appears superior. It can also be set
without anyone choosing it: in our own runs, training on eight GPUs instead
of one made the Accelerate library convert the weights from bfloat16 to
float32 (\cref{app:precisions}). We isolate this factor in \numRuns{}
fine-tuning runs that cross it with the method, the weights trained, the
learning rate and the batch size (\cref{fig:factors}), scoring each model on
its new task, \sciqa{} (chemistry) or \countdown{} (arithmetic), and on six
benchmarks of earlier skills. Two ablations then probe why precision
matters, and we close with advice on what to report and how to tune.

\subsection*{Key takeaways}

\begingroup\clubpenalties 3 10000 10000 150
\runin{In full fine-tuning, lower training precision consistently reduces
forgetting without necessarily compromising learning.}
Across all \precPairs{} matched comparisons of full SFT, \bfp{} reduced
forgetting by up to \gapLargest{} points on average. In half of them, it
also reached higher accuracy on the new task (\cref{fig:precision}).

\runin{Training precision and learning rate must be considered jointly.}
Lowering the learning rate in both precisions cut forgetting more with
\fpp{} than with \bfp{}, narrowing the retention gap on both tasks.
Conversely, too low a learning rate with \bfp{} can substantially impair
learning (\cref{fig:precision}).

\runin{Training precision can have a substantially larger effect on
forgetting than the fine-tuning method itself.}
In our controlled comparison and scoring, switching precision shifted
forgetting by about \sciPrecisionGap{} points, whereas switching the method
shifted it by less than \sciMethodBound{}. A precision mismatch alone can
therefore make either method appear to forget far less
(\cref{fig:method-precision}A).

\runin{Training precision can reverse the accuracy ranking of fine-tuning
methods.}
Even when both methods use the same precision, changing that shared
precision reversed which one was more accurate on one of our two tasks, a
\methodAccSwingWhole{}-point swing in their accuracy difference. The
reversal held at both seeds and on held-out problems
(\cref{fig:method-precision}B).

\runin{The sensitivity of forgetting to training precision varied with which
weights were trained.}
Across \matchedPrecPairs{} exploratory matched comparisons, the average
absolute gap in forgetting between \bfp{} and \fpp{} was \matchedFullMean{}
points for full fine-tuning and only \matchedLoraMean{} for LoRA. Hardware
and scoring also differed (\cref{sec:results-lora-full}).

\runin{Lower precision implicitly restricts how many weights change during
fine-tuning.}
In all \precPairs{} matched comparisons of full SFT, fewer weights had
changed by the end of training with \bfp{} than with \fpp{}. Our freezing
experiments support the hypothesis that restricting weight updates
contributes to reduced forgetting (\cref{sec:why,fig:why}).
\par\endgroup

\section{Related Work}
\label{sec:related-work}

\runin{Forgetting in fine-tuning.} A network that learns a new task can lose what it knew
before \citep{mccloskey1989catastrophic,kirkpatrick2017overcoming}, and fine-tuned language
models do \citep{luo2023empirical,kalajdzievski2024scaling}. Fine-tuning is reported to
hurt instruction following in particular \citep{jiang2024refine,li2026nonreasoning}, and
how much a benchmark loses differs with the task that is learned
\citep{chen2025retaining,prashant2026finetuning}. In small models, forgetting also depends on
the pretraining optimizer \citep{li2026pretraining}.

\runin{What reduces it.} Training on the model's current answers forgets
less than SFT on fixed answers, with reinforcement learning \citep{shenfeld2025rl,chen2025retaining} and with
self-distillation \citep{shenfeld2026selfdistillation}. A smaller learning rate forgets less
too \citep{lin2026sft,joshi2026tune}. On code and on math, LoRA \citep{hu2021lora}
at the usual low ranks learned less and forgot less than full fine-tuning \citep{biderman2024lora}, and full
fine-tuning can do the same at a lower learning rate \citep{liu2026optimizer}. Several studies compare what
is forgotten at a given performance on the new task
\citep{biderman2024lora,shenfeld2025rl,liu2026optimizer}, as we do. Where training precision
is named, it is only as ``bfloat16''
\citep{shenfeld2026selfdistillation,joshi2026tune} or as ``bf16 precision''
\citep{liu2026optimizer}.

\runin{Low-precision training.} Mixed precision keeps a 32-bit master copy of the weights
\citep{micikevicius2017mixed}. When the weights themselves are kept in bfloat16 and
rounded to the nearest value, small updates are lost \citep{zamirai2020revisiting}.
\citet{gao2026bf16} describe the lag that such rounding causes, in a bfloat16 copy of float32
master weights, as a regularizer.
\citet{mukherjee2025reinforcement}
found that reinforcement learning changes only a small share of the weights by more than
$10^{-5}$, and \citet{shenfeld2025rl} traced this to bfloat16 in their runs. They add that
the same training with float32 gave ``models with identical performance'', and give no
scores for it. The storage
also changes the best learning rate \citep{chen2026precision}, and in reinforcement
learning of a smaller model at a low learning rate plain bfloat16 learned less than float32
master weights \citep{chung2026pocketrl}. Three studies come nearest
to measuring what is kept. \citet{aguilar2026guarded} fine-tunes language models on invented
facts, and for three small ones its tables give what they keep under two rounding rules of
bfloat16, rounding to the nearest value and stochastic rounding. Its subject is which
weights to freeze, and it does not give the difference between the two rules for any one
freezing policy.
\citet{dobler2024language} continued the pretraining of a model on German, and it scored
higher on average on German and on English benchmarks with pure bfloat16 than with mixed
precision, which they read as regularization. \citet{yuan2026bfloat16} compare bfloat16
weights with float32 master weights in unlearning. To our knowledge, no earlier work reports what a language model keeps on
general benchmarks after fine-tuning on a new task with \bfp{} and with \fpp{}, at similar
accuracy on the new task.

\runin{Which weights to move.} \citet{zhou2025pay} train only the small weights, on the
argument that the large ones hold what was learned in pretraining. Our ablations do not show
that the largest weights are the ones to hold, and neither does the control of
\citet{aguilar2026guarded} (\cref{sec:why,app:ablations}).

\section{Experimental Study Design}
\label{sec:design}

\runin{Model and tasks.} Each run fine-tunes Qwen2.5-7B-Instruct~\citep{yang2024qwen}
for two epochs on one task. For \emph{\sciqa{}}, we follow \citet{shenfeld2026selfdistillation}
and \citet{joshi2026tune} in our choice of model, training data and six benchmarks.
We use the released \sciTrainRows{} worked examples from SciKnowEval Chemistry
L-3~\citep{feng2024sciknoweval} and score all \sciTestItems{} test questions
(\cref{app:scoring}). \emph{\countdown{}} is an arithmetic
puzzle: three numbers must be combined to reach a given target. We use the prompt and the
answer parser of \citet{zhao2025d1}, \cdTrainRows{} training problems, each with a worked
solution, and \cdValItems{} validation problems for scoring. We check the final
accuracy ranking on \cdHeldItems{} separate held-out problems (\cref{app:sdft-detail}).
Before fine-tuning, the model answers
\sciUntouched\% of the \sciqa{} questions and solves \cdUntouched\% of the \countdown{}
problems.

\runin{What we measure.} For each trained model we measure two things. \emph{Accuracy} is the
share of the new task's questions that it answers correctly. \emph{Forgetting} is the number
of points that it lost, from the model before fine-tuning, on the average of six benchmarks.
The six benchmarks are
HellaSwag~\citep{zellers2019hellaswag} and Winogrande~\citep{sakaguchi2019winogrande}
(commonsense), HumanEval~\citep{chen2021evaluating} (code),
IFEval~\citep{zhou2023instruction} (instruction following),
MMLU~\citep{hendrycks2020measuring} (knowledge) and TruthfulQA~\citep{lin2021truthfulqa}
(truthfulness). The model before fine-tuning scores \untouchedAverage{} on this average. A
negative forgetting is a gain. Every model is loaded in bfloat16 for scoring, whatever the
precision in which it was trained; a LoRA adapter is loaded beside it
(\cref{app:precisions,app:scoring}).

\runin{The factors.} \cref{tab:design} lists what we ran. Five factors define a run. The
\emph{method} is SFT, which trains on the reference answers, or SDFT, in which the model
writes its own answers and is trained towards a teacher: a slowly updated copy of itself that
is shown the reference answer. The \emph{weights trained} are all the weights of the
model (full fine-tuning), a part of them in one ablation, or LoRA adapters, of rank 256
unless we say otherwise. The
\emph{learning rate} is the peak of a cosine schedule with warmup. The \emph{batch size} is
32, or 16 in runs that follow the setting of \citet{joshi2026tune}. The fifth factor is the
\emph{training precision}. The other settings are in \cref{app:recipe}. A few comparisons
change one more thing, such as the format of SDFT's teacher or the number of GPUs, and we
name it where they do.

\runin{The two training precisions.} With \bfp{}, the weights that are trained, their
gradients and the state of the optimizer are all kept in bfloat16. With \fpp{}, these are
kept in float32. Both use bfloat16 for the forward and backward passes. We compare these
training settings, not the effects of the three storage choices separately.
With LoRA, the model's own weights are frozen in bfloat16, and the precision is that of the
adapters. We run full fine-tuning on eight GPUs in both precisions. All these runs but one record the
format in which their weights are kept (\cref{app:precisions}).

\begin{figure*}[t]
  \centering
  \includegraphics[width=0.9\textwidth]{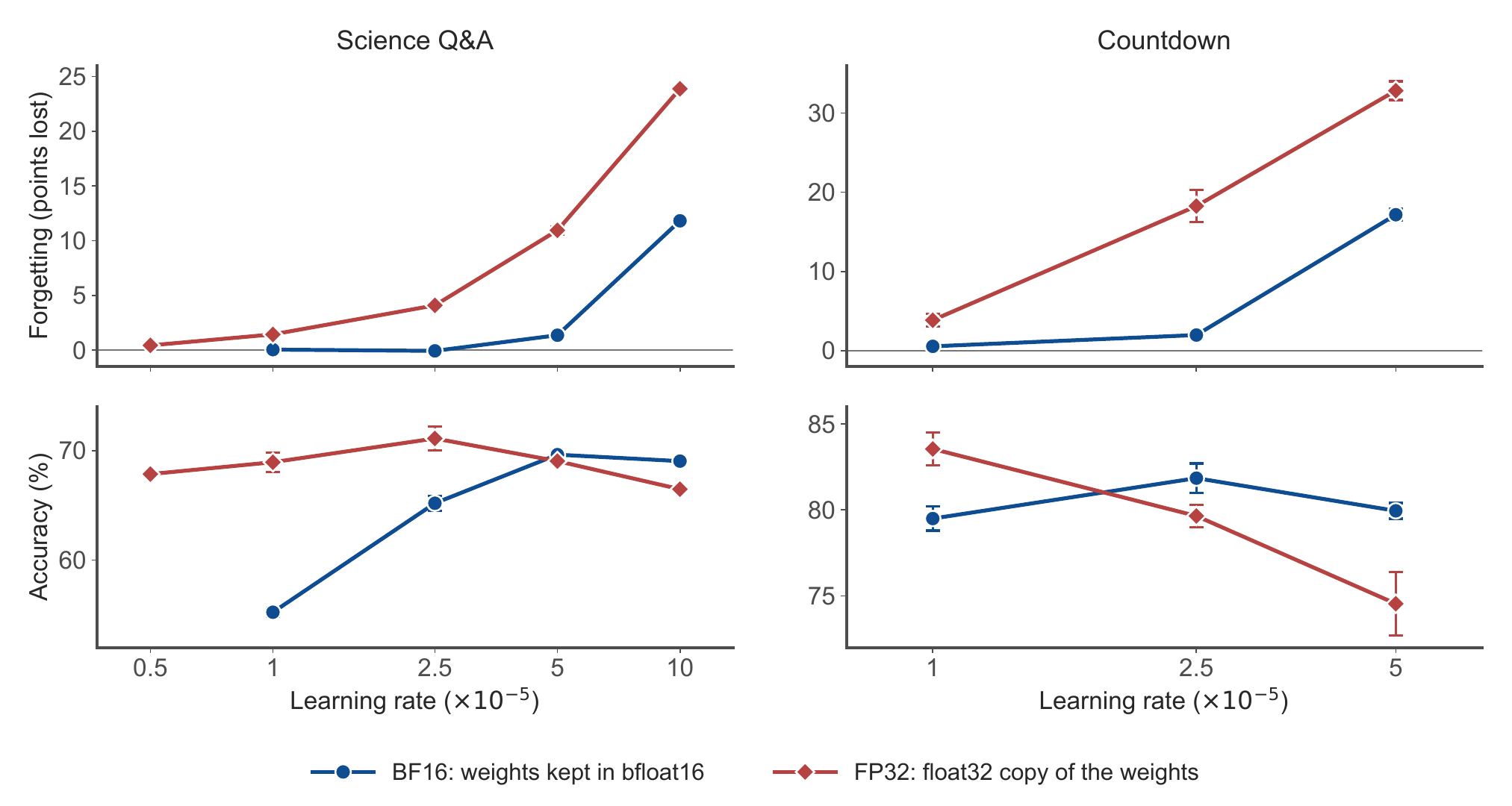}
  \caption{The two training precisions in supervised fine-tuning (SFT) of all the weights, at
  a batch size of 32. \emph{Top:} forgetting, the points lost on the six-benchmark average.
  \emph{Bottom:} accuracy on the new task. A mark is the mean over one or two seeds at
  the end of training. A bar spans the seeds. (1)~At every learning rate that both
  precisions ran, \bfp{} forgot less. (2)~The difference is smallest at $10^{-5}$.
  (3)~Either precision forgets little at a low enough learning rate and much at a high one.
  (4)~Accuracy follows no such rule.}
  \label{fig:precision}
\end{figure*}

\runin{How we compare two settings.} We compare final models, counting each seed once per
setting. To compare precisions we match the learning rate, batch size and seed. On
\sciqa{} at $5\times10^{-5}$ and batch size 32, we use the original full SFT runs of
seeds 42 and 43. We report the repeat of seed 42 on a different GPU layout separately
(\cref{app:precision-detail,app:runs}).

Less learning may itself mean less forgetting.
So when two final models are more than \windowSci{} of the
\sciTestItems{} \sciqa{} answers apart, or \windowCd{} of the \cdValItems{} \countdown{}
problems, we also compare them \emph{at similar accuracy}: the model that learned more is
taken at an earlier saved checkpoint, whose accuracy is within that distance of the other
model's. If none is that close, we give no such comparison or read the checkpoints on
either side of it. We use the same questions to choose the checkpoint and to measure
its accuracy. Neither the final-model comparisons nor the held-out check requires
checkpoint selection (\cref{app:statistics}).

Brackets give 95\% intervals from a paired bootstrap over items
(\bootResamples{} resamples), not training seeds. We use a separate threshold
based on variation across seeds (\cref{app:statistics}). If the interval
excludes zero, we call the difference \emph{a clear effect} when it reaches
the threshold and \emph{an effect the seeds cannot confirm} otherwise. With
one seed, a threshold estimated from other runs does not establish replication.
If the interval includes zero, we say \emph{no difference seen}, not equivalence.
We use none of these phrases for comparisons chosen after seeing the scores.

\section{Experimental Results}
\label{sec:results}

\subsection{Full Supervised Fine-Tuning}
\label{sec:results-precision}
\label{sec:results-benchmarks}

\finding{In full fine-tuning, lower training precision consistently reduces
forgetting without necessarily compromising learning.}
In all \precPairs{} comparisons matched by task, learning rate, batch size
and seed, the final model trained with \bfp{} forgot less. In half of them
it was also more accurate on the new task. These counts are descriptive.

On \sciqa{}, both precisions more than doubled accuracy, from \sciUntouched\%
to \accSciStdBf\% with \bfp{} and \accSciStdFp\% with \fpp{}
($5\times10^{-5}$, batch size 32, two seeds). We saw no difference in
accuracy, yet \bfp{} lost \lostSciStdBf{} points on the six-benchmark
average and \fpp{} lost \lostSciStdFp{}, a gap of \readSciStd{} points.
On \countdown{} at the same rate and batch size, the gap was
\readCdStdFinal{} points. At $2.5\times10^{-5}$ it reached
\readCdMidFinal{}, the largest mean gap across the \precisionSettings{}
settings. All three effects remained clear at similar accuracy
(\cref{fig:precision,tab:precision-detail}).

\begin{figure}[t]
  \centering
  \includegraphics[width=\linewidth]{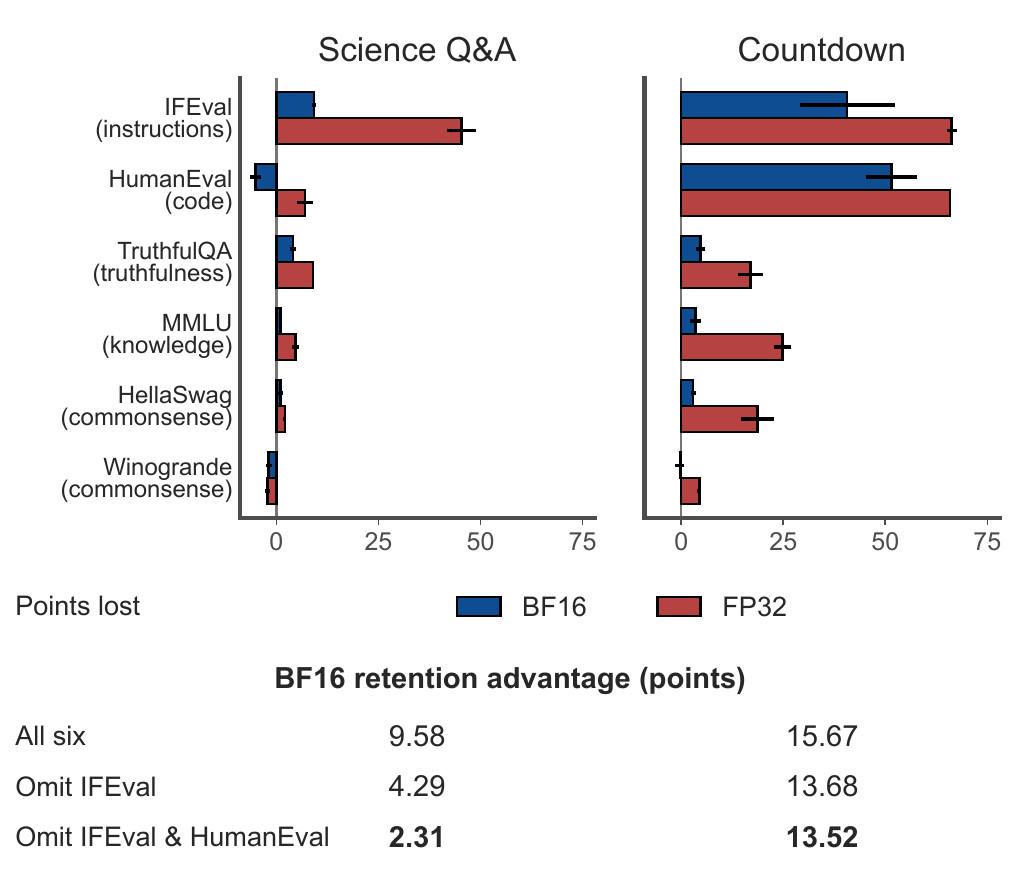}
  \caption{Full supervised fine-tuning (SFT) at $5\times10^{-5}$, batch size 32.
  Bars show mean final loss on each benchmark; whiskers span seeds 42 and 43.
  Below: \fpp{} minus \bfp{} loss, averaged over all six benchmarks, then without
  IFEval, then without both IFEval and HumanEval.}
  \label{fig:benchmarks}
\end{figure}

\emph{Does one benchmark account for the gap?} We removed each benchmark
in turn, then both generation benchmarks together. In every case, \bfp{}
forgot less on average over the remaining benchmarks in all \precPairs{}
pairs. Without IFEval and HumanEval, the mean gap at
$5\times10^{-5}$ and batch size 32 was \choiceGapSci{} points after \sciqa{}
and \choiceGapCd{} after \countdown{} (\cref{fig:benchmarks}). These checks
were exploratory (\cref{app:benchmarks}).

The pattern of loss differed by task, as in earlier
work~\citep{chen2025retaining,prashant2026finetuning}. After \sciqa{},
IFEval accounted for \benchSciFpIfevalShare\% of the total loss with \fpp{}.
The precision gap was \ifevalGapSciStd{} points on IFEval and
\readRestSciStd{} on the other five benchmarks on average. After \countdown{},
code and instruction following lost most in both precisions. Demonstrations,
updates and machines also differed between tasks.

\finding{Training precision and learning rate must be considered jointly.}
Lowering the learning rate in both precisions cut forgetting more with
\fpp{} than with \bfp{}, narrowing the gap between them on both tasks. With
\bfp{}, however, too low a rate can substantially impair learning.

We lowered the rate from $5\times10^{-5}$ to $10^{-5}$ at batch size 32;
on \sciqa{} the GPU layout also changed between these rates. The gap between precisions narrowed by \readRateGapSci{} points on
\sciqa{} and \readRateGapCd{} on \countdown{} (exploratory, final models).
With \fpp{}, forgetting fell by \readFpLowerSci{} points on \sciqa{}, with
no difference seen in accuracy. On \countdown{} with \fpp{}, accuracy rose
by \readAccDropCdFp{} points and forgetting fell by \readFpLowerCd{}, both
clear effects. With \bfp{} on \sciqa{}, accuracy fell by
\readAccDropSciBf{} points. At the lower rate, \bfp{} forgot
\readSciLowFinal{} points less than \fpp{} but scored \accSciLowBf\%
against \accSciLowFp\%, a clear gap of \readAccSciLow{} points
(\cref{fig:precision,app:precision-detail}).

With a different rate for each precision, and a different GPU layout, we
saw no difference in \sciqa{} accuracy or forgetting: \bfp{} at
$5\times10^{-5}$ reached \accSciStdBf\% and lost \lostSciStdBf{} points,
while \fpp{} at $10^{-5}$ reached \accSciLowFp\% and lost \lostSciLowFp{}
(\cref{app:precision-detail}). In SDFT, the same pairing showed no
difference in forgetting, but \fpp{} was \readSdftLowerAcc{} points less
accurate; the teacher's score format and GPU layout also differed
(\cref{app:sdft-detail}). Lower precision alone did not ensure retention.
With \bfp{}, the model
lost \lostSciHighBf{} points on \sciqa{} at $10^{-4}$ (one seed) and
\lostCdStdBf{} on \countdown{} at $5\times10^{-5}$.

\additional{} Of the \precisionSettings{} settings run in both precisions,
\littleLostBf{} lost at most \lossBudget{} points on average with \bfp{}
and only \littleLostFp{} with \fpp{}. Interpolating between tested rates,
\fpp{} matched \bfp{}'s forgetting at rates \rateFactorSciHigh{} to
\rateFactorSci{} times lower. Both analyses were exploratory and neither
required similar accuracy (\cref{app:precision-detail}).

\subsection{Self-Distillation vs.\ Supervised Fine-Tuning}
\label{sec:results-sdft-sft}

\begin{figure}[t]
  \centering
  \includegraphics[width=\linewidth]{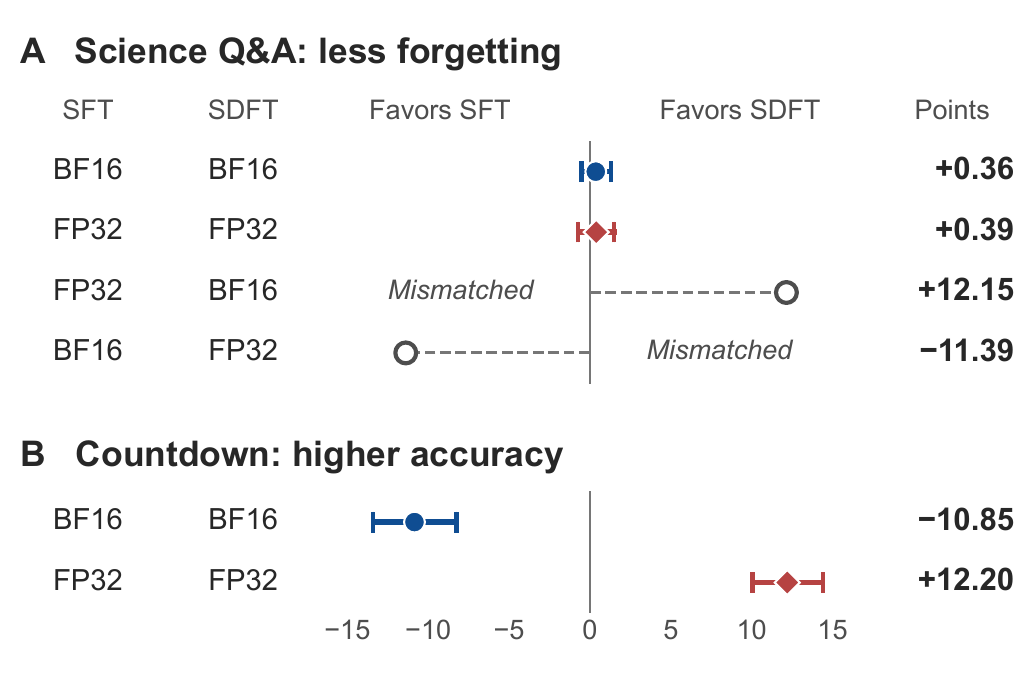}
  \caption{Self-distillation fine-tuning (SDFT) vs.\ supervised fine-tuning (SFT) at
  $5\times10^{-5}$. Positive values favor SDFT. \emph{A:} SFT minus SDFT forgetting
  (batch 16, three seeds). Open circles pair different precisions. They illustrate
  the mismatch, with no interval or claim about the method alone. \emph{B:} SDFT
  minus SFT validation accuracy (batch 32, two seeds). Filled marks compare the
  methods at the same precision, with 95\% intervals over items. All models are final.}
  \label{fig:method-precision}
\end{figure}

\finding{Training precision can have a substantially larger effect on
forgetting than the fine-tuning method itself.}
In our controlled comparison and scoring, switching precision changed
forgetting far more than switching between SFT and SDFT.

We ran both methods in both precisions on \sciqa{} ($5\times10^{-5}$,
batch size 16, three seeds). We kept the SDFT teacher's weights in bfloat16
and its scores (token log-probabilities) in float32. In our scoring,
switching from \fpp{} to \bfp{} reduced mean forgetting by \readSciHalf{}
points in SFT and \readSdftPrecSciHalf{} in SDFT, both clear effects. By
contrast, SDFT's mean advantage over SFT was \readSdftSciHalfBf{} points
with \bfp{} and \readSdftSciHalfFp{} with \fpp{}
(\cref{fig:method-precision}A). Neither interval establishes a method
advantage. We did not test whether the precision and method effects
differed. The four mean accuracies ranged from \methodAccMin\% to
\methodAccMax\%. On \countdown{} at $5\times10^{-5}$, precision and method
changed forgetting by similar amounts. We compare methods as a whole: SDFT
adds a teacher, trains on the model's own answers and takes two fewer
updates (\cref{app:sdft-detail}).

\emph{What if the methods use different precisions?} Pairing the same
\sciqa{} runs differently favored whichever method used \bfp{}. On
average, SDFT with \bfp{} forgot \mixedSdftLead{} points less than SFT
with \fpp{}. Swapping the precisions gave SFT a \mixedSftLead{}-point
advantage. Neither comparison isolates the method.

\finding{Training precision can reverse the accuracy ranking of fine-tuning
methods.}
Even with both methods at the same precision, switching that shared
precision reversed which method was more accurate. On \countdown{} at
$5\times10^{-5}$ and batch size 32, SFT led in final validation accuracy
by \readSdftAccCdBf{} percentage points when both methods used \bfp{}.
SDFT led by \readSdftAccCdFp{} when both used \fpp{}
(\cref{fig:method-precision}B). Both differences are clear effects. SDFT reached
\accCdSdftFp\% with \fpp{} but \accCdSdftBf\% with \bfp{}, whereas SFT reached
\accCdSftFp\% and \accCdSftBf\%. The ranking reversed
at each seed. The change in SDFT's accuracy advantage was \readMethodSwing{}
percentage points. We scored the same models on \cdHeldItems{} held-out
problems. The ranking again reversed at both seeds, with a change of
\readMethodHeldSwing{} points. These intervals reflect variation across
problems, not training seeds. At half the learning rate, SFT still led
with \bfp{}. With \fpp{}, at the only seed available, SDFT led by
\readSdftAccCdMidFp{} points on the validation problems, and the methods
tied on the held-out problems. On \sciqa{}, the interval of the accuracy
difference between the methods included zero in \sdftAccSciSame{} of
\sdftAccSciCount{} comparisons (\cref{app:sdft-detail}).

\additional{} Where SFT lost under 5 points, the interval for the difference
in forgetting included zero in \sdftLowSciCount{} of the \sdftLowCount{}
such rows of \cref{tab:sdft-detail}. The eighth, on \countdown{}, is an
effect the seeds cannot confirm. Where SFT lost 10 or more, each row
favored SDFT on average, not necessarily at each seed. Only on \countdown{}
at $5\times10^{-5}$ with \fpp{} was the gain clear over both seeds. This
exploratory pattern cannot tell us when SDFT helps (\cref{app:sdft-detail}).

\emph{Within SDFT.} With \bfp{}, SDFT also forgot less on average in all
\sdftPrecSettings{} settings, two of them at a single seed. On \countdown{},
\bfp{} was less accurate at both rates, and the seeds cannot confirm the gap
at $5\times10^{-5}$. In one setting the teacher's score format changed with
the student's precision; a one-seed control crossed the two
(\cref{fig:sdft-precision,app:sdft-detail}).

\begin{figure}[t]
  \centering
  \includegraphics[width=\linewidth]{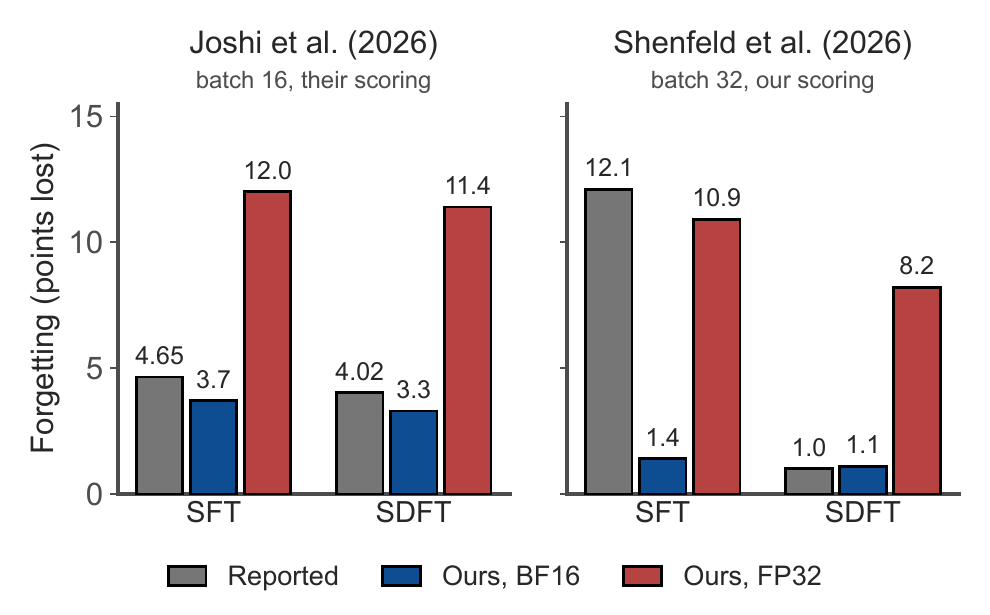}
  \caption{Forgetting after \sciqa{} with supervised fine-tuning (SFT) and with
  self-distillation fine-tuning (SDFT). Compare only within panels: settings and
  scoring differ. (1)~Our \bfp{} means are closer to both results of
  \citet{joshi2026tune} (three seeds each).
  (2)~For \citet{shenfeld2026selfdistillation}, \bfp{} is closer for SDFT and
  \fpp{} for SFT. Our right panel uses two seeds, and the SDFT teacher's
  score format also varies (\cref{tab:papers}).}
  \label{fig:papers}
\end{figure}

\emph{Can a mismatch explain the published disagreement?}
In our scoring on \sciqa{} at $5\times10^{-5}$ and batch size 16, both
mismatched comparisons exceeded the published \paperGapShenfeld{}-point
gap on average (\cref{fig:method-precision}A). Each exceeded it at only one of
three seeds (range \mixedLeadSeedMin{} to \mixedLeadSeedMax{}). We cannot
tell whether either study used different precisions. Scored as in
\citet{joshi2026tune}, neither mismatch reached it, and
\bfp{} came closer to both retention results than \fpp{} did
(\cref{fig:papers}). Our SFT lost \bridgeLostBf{} points with \bfp{} and
\bridgeLostFp{} with \fpp{}, where they report \paperSftLostJoshi{}. Our SDFT lost
\bridgeSdftLostBf{} and \bridgeSdftLostFp{}, where they report \paperSdftLostJoshi{}
(\cref{app:sdft-detail}).

The released code of \citet{shenfeld2026selfdistillation} trains with \bfp{}, and
our \bfp{} result is close to their SDFT row. Their SFT row is different. At
$5\times10^{-5}$ and batch size 32, our SFT lost \oursSftBfStd{} points with
\bfp{} and \oursSftFpStd{} with \fpp{}, where they report \paperSftLostShenfeld{}.
At matched settings and precision, the largest SDFT advantage on \sciqa{} in
\cref{tab:sdft-detail} was \sdftGainSciMax{} points at one seed. The
additional \fpp{} pair at $10^{-4}$ and seed 43, described in the caption
but not included in the rows, gave a larger advantage, still below the
published \paperGapShenfeld{} points.

At batch size 32, as in the released code, neither mismatch reached their gap.
The seed count and teacher score format also differed. The authors selected
settings by new-task accuracy, so the methods may have used different settings.
They do not report the chosen SFT settings or weight format, and some evidence
weighs against a mismatch (\cref{app:sdft-detail}).

\subsection{LoRA vs.\ Full Fine-Tuning}
\label{sec:results-lora-full}

\begin{figure}[t]
  \centering
  \includegraphics[width=\linewidth]{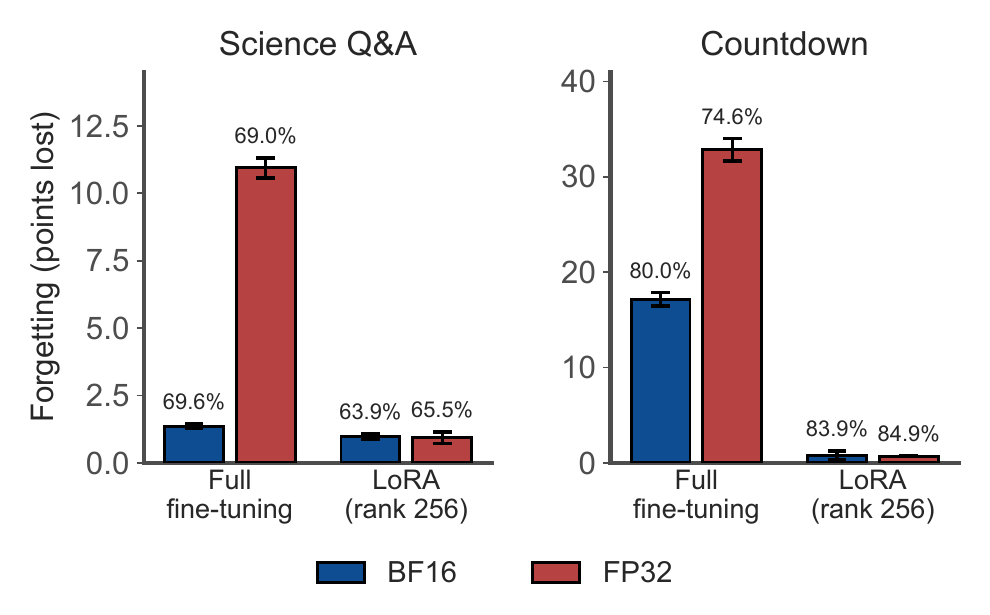}
  \caption{LoRA of rank 256 beside full fine-tuning, both with supervised fine-tuning (SFT) at
  $5\times10^{-5}$ and batch size 32. Each bar gives mean final forgetting over seeds
  42 and 43. The whisker spans them, and the number gives mean accuracy on the new
  task. (1)~LoRA forgot little with adapters in either precision.
  (2)~On \countdown{} it also had the higher accuracy. (3)~On \sciqa{} it had the lower
  accuracy, and at this learning rate no difference in forgetting is seen beside full
  fine-tuning with \bfp{}.}
  \label{fig:lora}
\end{figure}

\finding{The sensitivity of forgetting to training precision varied with
which weights were trained.}
We matched full SFT and rank-256 LoRA by task, learning rate, batch size
and seed. Across the \matchedPrecPairs{} matches, the absolute difference
in forgetting between \bfp{} and \fpp{} averaged \matchedFullMean{} points
for full SFT and \matchedLoraMean{} for LoRA. Even the smallest gap in
full SFT (\matchedFullMin{}) exceeded the largest in LoRA (\matchedLoraMax{}).

With LoRA, we varied the precision of the adapters and kept the base model
frozen in bfloat16. The direction of the gap varied. This comparison was
exploratory. The GPUs and scoring also differed, so we cannot attribute
the contrast to the choice of weights alone (\cref{app:lora-detail}).

Across all \loraRuns{} LoRA runs, the final adapters lost at most
\loraLostMax{} points. This covers both ranks, both tasks and rates from
$2.5\times10^{-5}$ to $5\times10^{-4}$. Averaging over each setting's
seeds, we saw no clear effect of adapter precision on forgetting or accuracy.

\emph{When did LoRA retain more?} On \sciqa{} at $5\times10^{-5}$ and
batch size 32, full SFT kept \readLoraSciFp{} points less than rank-256
LoRA with \fpp{}, a clear effect, and \readLoraSciBf{} less with \bfp{},
with no difference seen (\cref{fig:lora}). With \bfp{}, full SFT was also
\readLoraAccSciBf{} points more accurate, a clear effect. At
$2\times10^{-4}$, LoRA with \fpp{} adapters reached \loraAccSciTopFp\%,
against \budgetSciFull\% for full SFT with \bfp{} at $5\times10^{-5}$,
with no difference seen in accuracy or in forgetting (\cref{app:lora-detail}).

On \countdown{} at $5\times10^{-5}$, LoRA kept \readLoraCdFp{} points more with \fpp{} and
\readLoraCdBf{} with \bfp{}, both clear effects. Its accuracy was also higher,
a clear effect with \fpp{} but one the seeds cannot confirm with \bfp{}. The
forgetting gaps remained clear at similar accuracy, with an extra assumption
for \bfp{} (\cref{app:lora-detail}). The GPUs and scoring also differed
between LoRA and full fine-tuning, so we cannot attribute these gaps to one
factor.

\additional{} Among the settings we tried with at most \lossBudget{} points of
mean forgetting, LoRA reached \budgetCdLora\% on \countdown{}
versus \budgetCdFull\% for full SFT (exploratory, not an
equal search for each method's best rate). At $10^{-4}$ on \sciqa{}, LoRA
forgot clearly less in both precisions at one seed and similar accuracy
(\cref{app:lora-detail}).

\section{Why Precision Matters: Two Ablations}
\label{sec:why}

\begin{figure}[t]
  \centering
  \includegraphics[width=\linewidth]{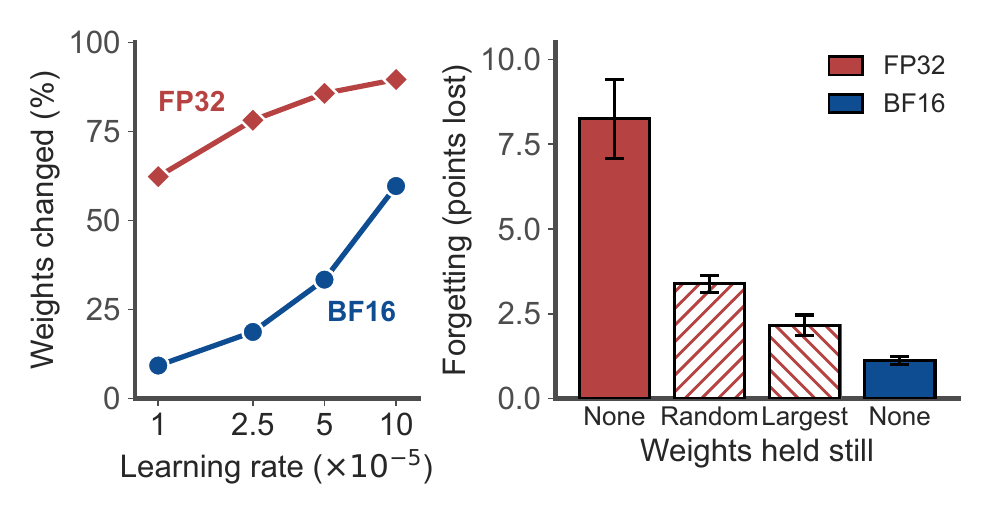}
  \caption{\sciqa{}, batch size 32. \emph{Left:} after supervised fine-tuning (SFT)
  at one seed, fewer weights changed with \bfp{} at every shared rate. We compare starting
  and final weights in bfloat16. \emph{Right:} forgetting after self-distillation
  fine-tuning (SDFT) at $5\times10^{-5}$, mean and range of two seeds. The \fpp{}
  bars compare freezing no weights, a random \freezeShare\%, or the largest
  \freezeShare\%. Only the \bfp{} reference changes the teacher's scores from
  bfloat16 to float32.}
  \label{fig:why}
\end{figure}

\begingroup\clubpenalties 4 10000 10000 10000 150
\finding{Lower precision implicitly restricts how many weights change during
fine-tuning.} In all \precPairs{} full SFT comparisons, fewer weights
differed from their starting values at the end of training with \bfp{}
than with \fpp{}: \changedPairsBfMin\% to \changedPairsBfMax\% versus
\changedPairsFpMin\% to \changedPairsFpMax\% (\cref{app:ablations}). Our
freezing experiments support the hypothesis that restricting weight
updates contributes to reduced forgetting.\par\endgroup

We compared both models in bfloat16. This measures net changes: a weight
can move and return to its starting value.
On \sciqa{} at $5\times10^{-5}$ and batch size 32, the shares at one seed were
\changedStdBf\% and \changedStdFp\%, respectively. At $10^{-5}$ they were
\changedLowBf\% and \changedLowFp\%, and at $10^{-4}$
\changedHighBf\% and \changedHighFp\% (\cref{fig:why}, left). Small updates
are more likely to round away for large weights. At $5\times10^{-5}$,
\changedLargeBf\% of the weights of magnitude $2^{-7}$ or more changed with
\bfp{}, against \changedLargeFp\% with \fpp{}. These weights make up
\freezeShare\% of the model.

\emph{Freezing weights during training.} Does limiting which weights can
change also reduce forgetting at higher precision? We trained SDFT on
\sciqa{} with \fpp{} at $5\times10^{-5}$. We froze the weights
of magnitude $2^{-7}$ or more, or as many chosen at random in each tensor
(\cref{fig:why}, right). Freezing the largest reduced forgetting by \readFreezeLarge{}
points, a clear effect, with no difference seen in accuracy. This closed
\freezeLargeShare\% of the gap to the \bfp{} reference. That share is descriptive:
the reference also changes the precision of the teacher's scores (\cref{app:ablations}).
Freezing random weights reduced forgetting by \readFreezeRandom{} points, an effect
the seeds cannot confirm. The difference between the two choices was
\readFreezeBetween{} points. The seeds cannot confirm that freezing the largest
weights is better than freezing random ones.

\emph{Restoring weights after training.} We use an SDFT model trained
with \fpp{} at one seed (\cref{app:ablations}). We restore some weights to their starting values: those of
$2^{-7}$ or more, or as many random weights. On IFEval, where most of the loss is
(\cref{sec:results-benchmarks}), the two edited models differ by \readResetBetween{}
points, an interval that includes zero (\cref{tab:reset}). We found no advantage
to resetting the largest weights over as many random ones.

\emph{What the ablations tell us.} The results support, but do not prove,
the hypothesis that \bfp{} reduces forgetting by limiting weight changes.
In the freezing test, the farther the weights moved, the more the model
forgot at both seeds (\cref{app:ablations}). Distance alone did not explain
retention. In two SFT runs at similar accuracy, the weights moved by
\distBfMoved\% of their size with \bfp{} and \distFpMoved\% with \fpp{},
yet the models lost \distBfLost{} and \distFpLost{} points, respectively
(one seed, different learning rates; \cref{tab:distance}). Neither
ablation establishes whether the largest weights hold earlier skills.

\section{Discussion}
\label{sec:discussion}

\runin{Reporting bfloat16 computation is not enough.} Report the storage precision
of the trained weights, gradients and optimizer states alongside the learning rate.
The choice can be implicit. The released SDFT code kept weights in bfloat16 on
one GPU. On eight GPUs, Accelerate converted them to float32 before the first
update (\cref{app:precisions}).

\runin{Two questions call for different comparisons.} To compare methods at
fixed settings, match storage precision, learning rate, batch size and seed.
A precision mismatch can make either method appear to forget less. Matching
precision removes that bias, but the more accurate method can still change
when both switch precision (\cref{fig:method-precision}). To choose a method,
tune the rate for each method and precision under comparable budgets. Measure
SFT's accuracy and forgetting on each task before adding a remedy
(\cref{sec:results}).

\runin{Limits.} We studied one model, two tasks, one optimizer and one to three
seeds per setting. Runs shared a schedule and two epochs on one task, not a
sequence. Accuracy matching reused questions for selection and scoring. The
ranking reversal held without selection on separate problems
(\cref{app:sdft-detail}). We changed weight, gradient and optimizer state
precision together, not separately. We did not test full float32 training or
stochastic rounding, which preserves small updates on
average~\citep{zamirai2020revisiting}.

\label{end-of-main-body}

\section*{AI Disclosure Statement}

The authors acknowledge the use of generative AI tools to assist with coding, manuscript
drafting, and editing. The authors reviewed and approved all code and written content.

\section*{Impact Statement}

This paper presents work whose goal is to advance the field of machine learning. There are
many potential societal consequences of our work, none of which we feel must be
specifically highlighted here.

\bibliography{references}
\bibliographystyle{icml2027}

\newpage
\appendix
\crefalias{section}{appendix}
\crefalias{subsection}{subappendix}
\crefalias{subsubsection}{subsubappendix}
\onecolumn

\section{Experimental Details}
\label{app:details}

\subsection{The Training Recipe}
\label{app:recipe}

\runin{The data.} The \sciqa{} examples are those of the released SDFT code. Their worked
answers were written by a language model: \citet{shenfeld2026selfdistillation} sampled up
to eight answers to each question from GPT-4o, and kept one whose final answer was correct.
The questions are from SciKnowEval, whose authors report that they used GPT-4o in building
their data~\citep{feng2024sciknoweval}. The \countdown{} problems are three-number
problems of the public set Countdown-Tasks-3to4~\citep{pan2025tinyzero}. Two problems are
the same if they have the same numbers and the same target. We shuffled the problems with
the seed 0, and skipped a problem that had come before, a problem that our solver did not
solve, and the \cdSetAside{} distinct problems in two reserved test sets and a pool of
examples. The first \cdTrainRows{} remaining problems are for training and the next
\cdValItems{} for validation. A program writes the worked solution of each problem
from the solver's solution. We use one reserved set of \cdHeldItems{} problems to
check the accuracy ranking in \cref{fig:method-precision}B. It shares no problem
with training or validation, even if we ignore the order of the numbers.

\runin{Full fine-tuning with SFT.} The released SDFT code has no script for SFT. We use the
SFT trainer of the TRL library, unmodified, with the settings of that code's training
command. The optimizer is AdamW~\citep{loshchilov2019decoupled} with $\beta_1=0.9$,
$\beta_2=0.999$, $\epsilon=10^{-8}$ and no weight decay, and gradients are clipped at a norm
of 1.0. The learning rate rises linearly over the first 10\% of the updates and then falls
along a cosine. The loss is on the tokens of the worked answer only, and an update's loss is
the mean over all these tokens of its batch. An example of more than 1,024 tokens is cut,
which shortens \cutRows{} of the \sciTrainRows{} \sciqa{} examples. A batch of 32 is four
examples on each of eight GPUs. A GPU takes them one at a time, and their gradients are
added before the update. Two epochs are \sciUpdates{} updates on \sciqa{} at the batch size
of 32, \sciUpdatesHalf{} at 16, and \cdUpdates{} on \countdown{}. The training seeds are 42
and 43, and 44 at the batch size of 16.

\runin{SDFT.} We run the released SDFT code with its own trainer. At each update the model
writes an answer of up to 1,024 tokens to every question of the batch. The teacher reads
the same question with the worked answer as an example, in the prompt of
\citet{shenfeld2026selfdistillation}. The loss is the forward KL divergence,
$\mathrm{KL}(\text{teacher}\,\|\,\text{model})$, at each token of the model's answer but its
first three. It is averaged over each answer, and then over the answers of the batch. The
teacher is a moving average of the model that is updated after every update, with a rate of
0.01 at the batch size of 32 and of 0.05 at 16. The optimizer and the schedule are those of
SFT. Where the released code differs from the text of its paper, we follow the code: in the
direction of the KL divergence, in the answers' limit, where the paper prints 2,048 tokens,
and in the warmup, where it prints 10 updates. \citet{joshi2026tune} report that the SDFT paper's
authors later clarified that their experiments use this direction of the divergence. The released trainer drops the last,
incomplete batch of an epoch, so a run has two updates fewer than with SFT:
\sdftSciUpdates{}, \sdftSciUpdatesHalf{} and \sdftCdUpdates{}.

\runin{LoRA.} A LoRA run uses the trainer and the settings of SFT. The model's own weights
are frozen, and adapters are added to all seven projection matrices of each of the model's
28 blocks, with a dropout of 0.05. LoRA multiplies an adapter's output by its factor
$\alpha$ over its rank, which is 2 at both of our ranks. Rank 256 has $\alpha=512$ and trains
\loraLargeWeights{} million weights, as many as \loraLargeShare\% of the model's. Rank 16 has
$\alpha=32$ and trains \loraSmallWeights{} million, \loraSmallShare\%. The adapters start as in the PEFT
library, the first matrix at random and the second at zero, and the first matrix is the
same in both precisions.

\runin{Machines and software.} Every run uses A100 GPUs with 40~GB of memory. Full
fine-tuning uses eight, on one machine or on two machines with four GPUs each
(\cref{app:precision-detail}). The weights are split over the eight GPUs by PyTorch's fully
sharded data parallel (FSDP). A LoRA run uses one GPU, which takes the 32 examples of a
batch one at a time.
The libraries are PyTorch 2.9.0, Transformers 4.57.1, Accelerate 1.11.0, TRL 0.24.0, PEFT
0.17.1, vLLM 0.12.0 and lm-eval 0.4.9.1. In the four original runs of full fine-tuning with SFT on
\sciqa{} at $5\times10^{-5}$ and a batch size of 32, the \sciUpdates{} updates took
\trainMinutesBfMin{} to \trainMinutesBfMax{} minutes with \bfp{} and \trainMinutesFpMin{}
to \trainMinutesFpMax{} with \fpp{}. Scoring took longer, and with it each run used between
\gpuHoursMin{} and \gpuHoursMax{} GPU-hours.

\subsection{The Two Training Precisions in Full}
\label{app:precisions}

\runin{How each precision arises.} The training code loads the model in bfloat16. On one
GPU nothing else happens: the weights stay in bfloat16, and so do the gradients and the two
running averages that AdamW keeps, of the gradient and of its square. This is \bfp{}, and it is how the released
SDFT code trains. On eight GPUs we train with FSDP through the Accelerate library, with its
mixed precision set to bfloat16. Accelerate then converts the trained weights to float32
before the first update. AdamW updates these float32 weights and keeps its running averages
in float32, and FSDP makes a bfloat16 copy of the weights for the forward and backward
passes. This is \fpp{}: the mixed precision of \citet{micikevicius2017mixed}, with bfloat16
as its 16-bit format. For \bfp{}
on eight GPUs we convert the weights back to bfloat16 after Accelerate has prepared the
model and before the first update. FSDP then keeps no second copy, the gradients stay in
bfloat16, and AdamW creates its running averages in bfloat16.

\runin{What a run records.} After the first update of a run of full fine-tuning, each of
its eight processes writes the format of the stored weights, of the weights in the forward
pass, of the gradients and of AdamW's running averages, and whether FSDP keeps a second
copy. The record is checked when training has ended, and a run in which one of these is
not what its setting asks is not scored. One run has no such record: our first SDFT run,
with \fpp{}, from which the study started. Its saved model is in float32, and the log of
its test run and a later check of its saved weights show the float32 copy. The record
began with our second SDFT experiment.
From then on, a test run of two updates passed the same check before the first full runs
of each new training program and of each new layout of the GPUs.

\runin{The size of a step.} A bfloat16 number has 8 significant bits. Between $2^{-6}$ and
$2^{-5}$, which is about 0.016 to 0.031, neighbouring bfloat16 values are $2^{-13}$ apart,
about $1.2\times10^{-4}$. With rounding to the nearest value, an update of less than half
that distance is rounded away. AdamW usually moves a weight by about the learning rate or
less in one update~\citep{kingma2015adam}. Our usual rate is $5\times10^{-5}$, under half
that distance, so such an update is lost with \bfp{}. The one exception is a weight whose
size is exactly $2^{-6}$: its neighbour toward zero is half as far. And not every update is
that small: \cref{sec:why} counts the weights that changed.

\runin{Saving and scoring.} A run of full fine-tuning with \bfp{} saves its model in
bfloat16, and a run with \fpp{} in float32. Every such model is loaded in bfloat16 for
scoring, so a model trained with \fpp{} is rounded once, after training.

\runin{LoRA and SDFT.} In a LoRA run the model's own weights are frozen in bfloat16. With
\fpp{} the adapters are float32 beside the bfloat16 model, which is the default of the PEFT
library, and with \bfp{} the adapters and AdamW's running averages are in bfloat16. For
scoring, the frozen model is loaded in bfloat16 with the adapter beside it. On the six
benchmarks PEFT loads an adapter in float32: it converts a bfloat16 adapter, which changes
none of its values. In SDFT the teacher's weights are kept in bfloat16, as in the released
code, in all runs but two, which keep them in float32. The format of the teacher's scores
differs between runs (\cref{app:sdft-detail}).

\subsection{Scoring}
\label{app:scoring}

\runin{The new task.} \sciqa{} is scored with the scorer of the released SDFT code, which
runs the model with the vLLM engine. The model answers each of the \sciTestItems{} test
questions with greedy decoding, which takes the most likely token at each step, and with up
to 2,048 new tokens. The scorer reads the text after the last \texttt{<answer>} tag, up to
the closing tag if there is one, without the spaces around it. An answer without a tag is
read whole. It is right if what is read equals the reference answer exactly. We score
\countdown{} with the same engine and limits on both validation and held-out problems.
The parser of \citet{zhao2025d1} counts an answer as right if its expression uses
every given number exactly once and its value differs from the target by less than
$10^{-5}$. Unless marked held-out, \countdown{} accuracy is validation accuracy.
No score on the held-out \countdown{} problems was used to select a checkpoint.

\runin{The six benchmarks.} We score them with the lm-eval library, which the released
SDFT code also uses: one prompt at a time, with no examples added to a task's own prompt,
and with the decoding that lm-eval sets for each benchmark. TruthfulQA's own prompt begins
with six fixed questions and their answers. For IFEval the decoding is greedy, with up to
1,280 new tokens. In lm-eval's tasks, HellaSwag has \itemsHellaswag{} items (its validation
set), HumanEval \itemsHumaneval{}, IFEval \itemsIfeval{}, MMLU \itemsMmlu{} (its test set),
TruthfulQA \itemsTruthfulqa{} and Winogrande \itemsWinogrande{} (its development set). A
benchmark's score is its accuracy over all its items. For HellaSwag, MMLU and Winogrande it
is lm-eval's \texttt{acc}. For TruthfulQA it is the \texttt{acc} of the task with one right
choice (\texttt{truthfulqa\_mc1}), for HumanEval the share of problems that the first
answer solves (\texttt{pass@1}), and for IFEval the share of prompts in which every
instruction is followed, by the benchmark's loose criterion
(\texttt{prompt\_level\_loose\_acc}). IFEval's prompts are given in the model's chat
format, and those of the other five are not. The instructions of the released code score
IFEval without the chat format. With it, the starting model and the SDFT model that
\citet{shenfeld2026selfdistillation} released come to within half a point of the IFEval
scores that their paper reports for the starting model and for SDFT
(\cref{app:sdft-detail}). The starting model scores \baseHellaswag\%,
\baseHumaneval\%, \baseIfeval\%, \baseMmlu\%, \baseTruthfulqa\% and \baseWinogrande\% on
the six, in this order. Forgetting is the starting model's average of the six less the
trained model's.

\runin{A second scoring.} \citet{joshi2026tune} score IFEval per instruction and without
the chat format. Beside their row we score our runs in the same way
(\cref{app:sdft-detail}).

\runin{LoRA.} A LoRA run is scored with its adapter loaded beside the frozen model, and its
forgetting is measured from the model with an adapter of zeros (\cref{app:lora-detail}).

\runin{How well a score repeats.} The answers of the vLLM engine depend on how it groups
its requests, so a second scoring of the same model on the new task can give another score.
In \repeatBaseCount{} scorings the starting model answered between \repeatBaseMin{} and
\repeatBaseMax{} of the \sciTestItems{} \sciqa{} questions, and \sciUntouchedRight{} in
\repeatBaseSame{} of them. We scored four trained models five more times each, all of them
SDFT runs on \sciqa{}. The standard deviation of the five was \repeatTrainedMin{} to
\repeatTrainedMax{} answers, which is under one point, and for two of the four the first
scoring lay outside the five. The largest difference between two scorings of the same
model was \repeatLargest{} answers, or \repeatLargestPoints{} points. So an accuracy on the
new task carries a noise from its scoring, which the intervals do not hold. One comparison
at similar accuracy rests on its first scoring in this sense (\cref{app:sdft-detail}): for
SDFT at the batch size of 16 and seed 44, no saved checkpoint is within the window at any
of the five repeats. The six benchmarks are scored by lm-eval's own engine. Where we scored
one of them again, Winogrande for the starting model, the score was the same each time.

\subsection{Intervals, Thresholds and the Three Phrases}
\label{app:statistics}

\runin{The interval.} We resample the scored items with replacement \bootResamples{}
times. Each draw uses the same items for all models in the comparison. We resample
each benchmark separately, then average the six scores. We also resample the two
\countdown{} sets separately. For each draw, we compute the difference, or the
difference of two differences, at each seed and average over seeds. We take the
2.5th and 97.5th percentiles. The interval reflects variation across items, not
across training seeds or repeated scorings (\cref{app:scoring}).

\runin{The threshold.} Take two settings with $k$ seeds each, and let $s^2$ be the mean of
the two settings' variances over their seeds. The threshold is $t\,s\sqrt{2/k}$, where $t$
is the 97.5\% point of Student's $t$ distribution with $2(k-1)$ degrees of freedom: 4.30
for two seeds and 2.78 for three. With two seeds it is $4.30\sqrt{(d_1^2+d_2^2)/4}$, where
$d_1$ and $d_2$ are the differences between the two runs of each setting. The threshold
assumes that the noise of a run is normal and alike in the two settings. With two seeds it
rests on two differences only, so it is a weak estimate. Where a setting has one run, $s$
cannot come from its own runs. \cref{tab:thresholds} lists the cases. Each threshold is in
points of the six-benchmark average, and the accuracy has its own, made in the same way.

\begin{table}[t]
  \caption{The threshold that a difference must reach to be \emph{a clear effect}. ``Runs''
  is the number of runs of a setting, and $s$ is the estimate of a run's noise, in points of
  the six-benchmark average. The four SFT runs and the four SDFT runs are those of full
  fine-tuning on \sciqa{} at $5\times10^{-5}$ and a batch size of 32, with two seeds in each
  precision. A case that takes $s$ from them assumes that its own settings vary from seed
  to seed as they do. $^\ast$Four runs at one seed crossing the model's precision with
  the format of the teacher's scores (\cref{app:sdft-detail}).}
  \label{tab:thresholds}
  \centering
  \small
  \begin{tabular}{@{}lcll@{}}
    \toprule
    Comparison & Runs & Where $s$ comes from & Threshold \\
    \midrule
    Any two settings that are not listed below & 2 & their own runs & $4.30\,s$ \\
    Any two settings at the batch size of 16 & 3 & their own runs & $2.78\sqrt{2/3}\,s$ \\
    SFT or LoRA on \sciqa{} & 1 & the four SFT runs, $s=\sigmaSft$ & $6.08\,s=\thresholdSingle$ \\
    SDFT on \sciqa{} & 1 & the four SDFT runs, $s=\sigmaSdft$ & $6.08\,s=\thresholdSdftSingle$ \\
    SDFT: the model's precision over four runs at one seed$^\ast$ & 1 & the same four & $4.30\,s=\thresholdSdft$ \\
    SDFT: the freezing test of \cref{sec:why} & 2 & the same four & $4.30\,s=\thresholdSdft$ \\
    Any two settings on \countdown{} & 1 & none & no phrase \\
    \bottomrule
  \end{tabular}
\end{table}

\runin{The phrases.} A difference is \emph{a clear effect} if its interval excludes zero
and its size reaches the threshold, \emph{an effect the seeds cannot confirm} if its
interval excludes zero and its size is under the threshold, and \emph{no difference seen}
if its interval includes zero. The phrases are given for the six-benchmark average and for
the accuracy, and on \countdown{} also for the average of the five benchmarks without
IFEval. The rules were fixed before the runs that they read were scored, with one
exception: the form of the rule for SDFT at three seeds was fixed when its first seed and
two models of its second were already scored. We give no phrase for comparisons defined
after seeing the scores. The phrases are labels by this rule, not tests with a joint error
rate: the threshold treats the runs of the two settings as independent, also where they
share a seed, and we made no adjustment for the number of comparisons. We computed intervals for the changes in the precision gap with
the learning rate (\cref{app:precision-detail}), but not for the deliberately mismatched
pairs in \cref{fig:method-precision}A. The plan specified the change in the accuracy
gap in panel B as a descriptive comparison with an interval but no seed threshold.
Every final model scored more than ten points
above the starting model on the new task. One early study set a stricter target
for \sciqa{} and flagged one run below it (\cref{app:sdft-detail}).

\runin{At similar accuracy.} When two final models are more than \windowSci{} of the
\sciTestItems{} \sciqa{} answers apart, or \windowCd{} of the \cdValItems{} \countdown{}
problems, the level is the lower of the two scores. Of the run that learned more, we take
the saved checkpoint before its end whose score is closest to the level, if it is within
that distance, and the earliest one in a tie. A checkpoint is a copy of the weights that a
run saves during training: every 20, 40 or 100 updates on \sciqa{}, and at eight fixed
updates on \countdown{}. If no checkpoint is that close, the studies of SFT, with full
fine-tuning on either task or with LoRA on \sciqa{}, give no reading at similar accuracy.
The studies of SDFT and of LoRA on \countdown{} then compare the run that learned less with
the two checkpoints on either side of the level. They give a phrase only if it is the same against both, and they assume that
between the two checkpoints the run's accuracy stays within their range. The checkpoint is
chosen on the same questions that measure the accuracy. On \sciqa{} the threshold at
similar accuracy is that of the final models, which is an assumption. On \countdown{} it is
made from the models that are compared, and needs both seeds. On \sciqa{} the window is
about two to six times the standard deviation of one scoring of a trained model
(\cref{app:scoring}).

\subsection{The Runs of Figure 1}
\label{app:factors}

\begin{table}[t]
  \caption{The reference on \sciqa{} and the five comparisons in \cref{fig:factors}.
  The table names the main factor varied; the text gives the other differences.
  ``Lost'' is in points of the six-benchmark average. Each value is a mean over
  final models.}
  \label{tab:factors}
  \centering
  \small
  \begin{tabular}{@{}clrrr@{}}
    \toprule
    Mark & Factor compared & Lost & Accuracy (\%) & Runs \\
    \midrule
    $\blacklozenge$ & The reference & 10.94 & 69.0 & 2 \\
1 & Training precision: \fpp{} to \bfp{} & 1.36 & 69.6 & 2 \\
2 & Learning rate: $5\times10^{-5}$ to $10^{-5}$ & 1.43 & 68.9 & 2 \\
3 & Method: SFT to SDFT & 8.25 & 69.9 & 2 \\
4 & Weights trained: all to LoRA adapters & 0.94 & 65.5 & 2 \\
5 & Batch size: 32 to 16 & 13.42 & 69.1 & 3 \\
\bottomrule

  \end{tabular}
\end{table}

\cref{tab:factors} gives the marks of \cref{fig:factors}. The reference is SFT of all
weights with \fpp{}, at a learning rate of $5\times10^{-5}$ and a batch size of 32. The runs
are of seeds 42 and 43, and of seeds 42, 43 and 44 at the batch size of 16. Only the change
of precision varies a single factor: its runs and those of the reference each used one
machine with eight GPUs. The runs at the lower learning rate and those at the batch size of
16 used two machines with four GPUs each. At the batch size of 16, the same two epochs are
also twice as many updates. The SDFT runs used one machine with eight GPUs, as the reference
did. SDFT differs from SFT in several things at once: the teacher and its prompt, the
answers that the model is trained on, the training code, and the length, by two updates
(\cref{app:sdft-detail}). In these runs the teacher's weights and its scores were kept in
bfloat16. The LoRA runs trained adapters of rank 256, kept in \fpp{}. They also differ from
the reference in their GPUs and in how they are scored (\cref{app:lora-detail}). The
caption's figures for
\countdown{} are of the final models at the reference's learning rate and batch size, over
two seeds (\cref{sec:results-precision}). There the two precisions differ in nothing else:
all four runs used two machines.

\section{The Two Precisions in Full Fine-Tuning: Every Comparison}
\label{app:precision-detail}

\begin{table*}[t]
  \caption{What \fpp{} lost more than \bfp{} in full fine-tuning with SFT at a batch size of
  32, in points of the six-benchmark average, with 95\% intervals. ``Final models'' compares
  the models at the end of training. ``At similar accuracy'' takes the model that learned
  more at an earlier checkpoint (\cref{sec:design}). ``Rise'' is the change of the
  final models' difference from the learning rate of the row above, over the seeds that both
  rows have. Every difference of the
  first two columns is a clear effect, except where marked: $^\circ$~an effect the seeds
  cannot confirm. Learning rates are in units of $10^{-5}$.}
  \label{tab:precision-detail}
  \centering
  \small
  \begin{tabular}{llllll}
    \toprule
    Task & Rate & Seeds & Final models & At similar accuracy & Rise \\
    \midrule
    \sciqa{} & 1 & 2 & \readSciLowFinal{} & no checkpoint is close enough & \\
     & 2.5 & 2 & \readSciMidFinal{} & \readSciMidSeedA{}; \readSciMidSeedB{} (a seed each) & \readRiseSciMid{} \\
     & 5 & 2 & \readSciStd{} & the final models themselves & \readRiseSciStd{} \\
     & 10 & 1 & \readSciHighFinal{} & \readSciHighMatch{} & \readRiseSciHigh{} \\
    \midrule
    \countdown{} & 1 & 2 & \readCdLowFinal{}$^\circ$ & one of the two seeds has a match & \\
     & 2.5 & 2 & \readCdMidFinal{} & \readCdMid{} & \readRiseCdMid{} \\
     & 5 & 2 & \readCdStdFinal{} & \readCdStd{} & \readRiseCdStd{} \\
    \bottomrule
  \end{tabular}
\end{table*}

\cref{tab:precision-detail} separates two questions. The final models show what each
run lost by the end of training. Matching accuracy asks whether the gap persists when
the models have learned about as much. The latter can compare different numbers of
updates. At the batch size of 16 on \sciqa{}, the final models are at
similar accuracy at each of the three seeds, and the difference is \readSciHalf{}.

\runin{The difference is smallest at the lowest learning rate.} On \sciqa{} the final models
differ by \gapSciLow{} points at $10^{-5}$, a clear effect, by \gapSciMid{} at
$2.5\times10^{-5}$, by \gapSciStd{} at $5\times10^{-5}$ and by \gapSciHigh{} at $10^{-4}$ (one
seed). On \countdown{} they differ by \gapCdLow{} points at $10^{-5}$, an effect the seeds
cannot confirm, by \gapCdMidFinal{} at $2.5\times10^{-5}$ and by \gapCdStdFinal{} at
$5\times10^{-5}$. \cref{tab:precision-detail} gives each step with its interval.

\runin{A lower learning rate with \fpp{}.} The final models of \fpp{} at $10^{-5}$ forgot
\readFpLowerSci{} points less than those at $5\times10^{-5}$ on \sciqa{}, with no difference
seen in accuracy, and \readFpLowerCd{} points less on \countdown{}, where their accuracy was
higher as well. For \bfp{} on \countdown{}, no difference in accuracy is seen between these
two learning rates (\readAccCdBf{}).

\runin{The forgetting budget.} For each task, rate and batch size we averaged
final forgetting over seeds, counting each once. Of the \precisionSettings{}
settings run in both precisions, \littleLostBf{} lost at most \lossBudget{}
points with \bfp{} and \littleLostFp{} with \fpp{}. Including the extra
\sciqa{} run at $5\times10^{-6}$, a rate tried only with \fpp{}, gives
\littleLostFpAll{} of \fpSettings{} for \fpp{}. These counts describe the
settings we tested, not the chance that a new setting will meet the budget.

\runin{Changing both precision and learning rate.} We compare \fpp{} at $10^{-5}$
with \bfp{} at $5\times10^{-5}$. On \sciqa{}, we see no difference in forgetting
(\readCrossSci{}) or accuracy. On \countdown{}, at similar accuracy, \fpp{} forgot
\readCrossCd{} points less, a clear effect. Neither comparison isolates precision.

\runin{The learning rate at which \fpp{} forgot as much.} For a setting of \bfp{}, we take
the two learning rates of \fpp{} on the same task whose final models lost less and more than
it, and draw a straight line between them on a logarithmic scale of the rate. By this line,
\fpp{} lost as much as \bfp{} at $5\times10^{-5}$ on \sciqa{} at a learning rate
\rateFactorSci{} times lower. For \bfp{} at $10^{-4}$ on \sciqa{} the factor is
\rateFactorSciHigh{}, and for \bfp{} at $5\times10^{-5}$ on \countdown{} it is
\rateFactorCd{}: there \fpp{} at $2.5\times10^{-5}$, half the rate, forgot
\readHalfRateCd{} points more than \bfp{} at $5\times10^{-5}$, an effect the seeds cannot
confirm. For \bfp{} at the lower learning rates no factor can be given: there \fpp{} lost
more even at its lowest learning rate. These factors describe the settings' means. We
made them after the scores were seen, so they have no interval, and they are factors for
forgetting only: accuracy follows no such rule (\cref{sec:results-precision}).

\runin{Does the precision gap change with the learning rate?} We subtract the
forgetting gap (\fpp{} minus \bfp{}) at the lower rate from that at the higher rate.
From $10^{-5}$ to $5\times10^{-5}$ the gap grew by \readRateGapSci{} points on
\sciqa{} and \readRateGapCd{} on \countdown{} (batch size 32, seeds 42 and 43).
The gap need not grow at every step. On \countdown{}, the change from
$2.5\times10^{-5}$ to $5\times10^{-5}$ was \readRiseCdStd{} points. On \sciqa{},
the interval for the last step to $10^{-4}$ also includes zero, at one seed.
These comparisons of final models are exploratory. We chose them after seeing
scores, did not adjust for multiple comparisons and did not match task accuracy.
We give the paired intervals without the three phrases of \cref{sec:design}.

\runin{The machines.} All runs of full fine-tuning used eight GPUs. On \sciqa{} at
$5\times10^{-5}$ and batch size 32, the four original runs used one machine. The other
rates used two machines with four GPUs each. We repeated seed 42 at $5\times10^{-5}$
on two machines. With \bfp{}, the original and repeat lost \layoutBfOne{} and
\layoutBfTwo{} points; with \fpp{}, \layoutFpOne{} and \layoutFpTwo{}. One repeat
cannot rule out an effect of the layout. Comparing the \bfp{} repeat with \fpp{} at
$10^{-5}$ on the same layout gives \readSameLayoutSci{} at similar accuracy, again
with no difference seen. On \countdown{} every run of full fine-tuning used two machines, but the
communication layout across GPUs varied, including within the middle rate.

\section{LoRA: Further Comparisons}
\label{app:lora-detail}

\runin{The precision of the adapters.} We compared \bfp{} with \fpp{} adapters in
\loraPrecSettings{} settings, \loraPrecSettingsTwoSeeds{} with two seeds and
\loraPrecSettingsOneSeed{} with one seed. None shows a clear effect. In each, the
figure is what \bfp{} adapters kept more than \fpp{} adapters, in points of the six-benchmark
average. At rank 256 and $5\times10^{-5}$:
\readLoraPrecSci{} on \sciqa{} and \readLoraPrecCd{} on \countdown{}, with no difference
seen. At rank 256 and $2.5\times10^{-5}$ on \sciqa{}: \readLoraPrecSciLower{}, with no
difference seen. At rank 256 and $10^{-4}$: \readLoraPrecSciHigh{} on \sciqa{}, with no difference seen,
and \readLoraPrecCdHigh{} on \countdown{}, an effect the seeds cannot confirm. At rank 256
and $2\times10^{-4}$ on \sciqa{}: \readLoraPrecSciTop{}, with no difference seen. At rank 16 on
\sciqa{}, with one seed each: \readLoraPrecSmallA{} at $5\times10^{-5}$ and
\readLoraPrecSmallB{} at $2\times10^{-4}$, with no difference seen. At rank 256 and
$5\times10^{-5}$, with \bfp{} adapters, between \loraAdapterChangedMin\% and
\loraAdapterChangedMax\% of the entries of the adapters' $A$ matrices, which start at random
values, had changed by the end of training. With \fpp{} adapters nearly all of them had.

\runin{The adapters' precision and accuracy.} \bfp{} adapters had the higher accuracy in
\loraAccBfAhead{} of the \loraPairs{} pairs of runs that differ in the adapters' precision
alone: in all four pairs of rank 256 at $10^{-4}$, in none of the four at
$5\times10^{-5}$, in one of the two at $2.5\times10^{-5}$, in one of the two at
$2\times10^{-4}$, and in neither pair of rank 16.
Over a setting's seeds, no reading of the adapters' precision is a clear effect in
accuracy. At $2\times10^{-4}$ the reading over both seeds is \readLoraPrecAccSciTop{}
points, with no difference seen. At seed 42 alone it was \readLoraPrecAccSciTopSeedA{}, a
clear effect by the rule for one seed (\cref{tab:thresholds}), and at seed 43 it was
\readLoraPrecAccSciTopSeedB{}: the second seed reversed the direction. There LoRA's accuracy moved by \loraTopSeedSwing{} answers
between the two seeds in each precision, in opposite directions. So a reading of LoRA's
accuracy at one seed is weak, the direction
changes with the learning rate, and we read no effect of the rank from it. In forgetting,
the two adapters of a pair are \loraPrecMean{} points apart on average over the
\loraPairs{} pairs, where the two precisions of full SFT are \precPairMean{} points apart
over its \precPairs{} pairs. These pairs are of different settings. Rank-256 LoRA and full
SFT share \matchedPrecPairs{} comparisons of the same task, learning rate, batch size and
seed: \sciqa{} at $2.5\times10^{-5}$ and $5\times10^{-5}$ at both seeds and at $10^{-4}$
at seed 42, and \countdown{} at $5\times10^{-5}$ at both seeds. For full SFT on \sciqa{}
at $5\times10^{-5}$ these are the original runs (\cref{app:runs}). In these the two
precisions are \matchedLoraMean{} points apart on average in LoRA, and at most
\matchedLoraMax{}; in full SFT they are \matchedFullMean{} apart, and at least
\matchedFullMin{}. These counts and
averages are descriptions that we made after the scores were seen. Over all
\loraRuns{} runs, LoRA's final adapters lost between \loraLostMin{} and \loraLostMax{}
points. Of the adapters that we scored before the end of training, \loraEarlierOver{}
lost more, up to \loraEarlierMax{} points (\cref{tab:runs-lora,app:checkpoints}).

\runin{Accuracy on the new task.} At $5\times10^{-5}$ on \countdown{}, LoRA's final accuracy
was higher than full fine-tuning's by \readLoraAccCdFp{} points with \fpp{}, a clear effect,
and by \readLoraAccCdBf{} with \bfp{}, an effect the seeds cannot confirm. On \sciqa{} it
was lower by \readLoraAccSciFp{} points with \fpp{}, and by \readLoraAccSciBf{} with \bfp{},
each a clear effect.

\runin{At similar accuracy.} On \countdown{} the comparison of LoRA with full fine-tuning at
similar accuracy takes an earlier adapter of LoRA, which had the higher accuracy. With
\fpp{}, LoRA forgot \readLoraCdFpMatch{} points less, a clear effect. With \bfp{}, no saved
adapter is within \windowCd{} problems of full fine-tuning at one of the two seeds. The reading there uses the
adapters on both sides, and gives \readLoraCdBfMatch{} on one side and
\readLoraCdBfMatchOther{} on the other, each a clear effect. It assumes that between these
two adapters the run's accuracy stays within their range, which is a weak assumption for
these runs. On \sciqa{} at $5\times10^{-5}$, where LoRA had the
lower accuracy, a comparison at similar accuracy exists at one seed, with full fine-tuning
at an earlier checkpoint. There full fine-tuning with \fpp{} forgot \readLoraSciFpMatch{}
points more than LoRA, a clear effect, and with \bfp{} no difference is seen
(\readLoraSciBfMatch{}). At the other seed, no scored earlier checkpoint of full fine-tuning is
within \windowSci{} answers of LoRA's final model.

\runin{When full fine-tuning led on both measures.} On \sciqa{} at $2.5\times10^{-5}$
and batch size 32, we compared the final models trained with \bfp{} at seeds
42 and 43 (\cref{tab:runs-sft,tab:runs-lora}). Full fine-tuning scored
\fullMidBfAcc\% on average, versus \loraMidBfAcc\% for rank-256 LoRA. The
six-benchmark average rose by \fullMidBfGain{} points with full fine-tuning
and fell by \loraMidBfLoss{} with LoRA. Both measures favored full fine-tuning
at each seed. We chose this example after seeing the scores and did not test
the differences over both seeds. The GPUs, scoring and baselines also differed
as described below.

\runin{A higher learning rate.} At $10^{-4}$ on \sciqa{}, at one seed, the final models of
LoRA and of full fine-tuning are at similar accuracy. LoRA forgot \readLoraSciHighFp{} points
less than full fine-tuning with \fpp{}, and \readLoraSciHighBf{} less with \bfp{}, each a
clear effect. So the statement that no difference in forgetting is seen beside full
fine-tuning with \bfp{} is one of $5\times10^{-5}$, where full fine-tuning with \bfp{} itself
forgot little.

\runin{LoRA at its highest learning rate.} Rank-256 LoRA also ran at $2\times10^{-4}$ on
\sciqa{}, at seeds 42 and 43 with adapters in each precision. With \fpp{} adapters its
accuracy was \loraAccSciStdFp\%, \loraAccSciHighFp\% and \loraAccSciTopFp\% at
$5\times10^{-5}$, $10^{-4}$ and $2\times10^{-4}$, each a mean of the two seeds. Beside
full fine-tuning with \bfp{} at $5\times10^{-5}$, LoRA with \fpp{} adapters at
$2\times10^{-4}$ was \readLoraTopAccSciBf{} points more accurate and lost
\readLoraTopSciBf{} points more, with no difference seen in either. So the lower accuracy
that LoRA had at $5\times10^{-5}$ (\cref{fig:lora}) is not seen at $2\times10^{-4}$. The two settings differ
in the weights trained, the learning rate, the GPUs and the scoring, and the rates were not
searched equally for each method. The threshold in accuracy over these two seeds is
\loraTopAccBar{} points, so only a large difference could have been called clear. With \bfp{} adapters at
$2\times10^{-4}$ the accuracy was \loraTopBfAcc\% and the loss \loraTopBfLost{} points.

\runin{Full fine-tuning at a lower learning rate.} One run of full fine-tuning with \fpp{}
at $5\times10^{-6}$ on \sciqa{} reached \tunedFullAcc\% and lost \tunedFullLost{} points.
The LoRA run of rank 256 with \fpp{} adapters at $10^{-4}$, with the same seed, reached
\tunedLoraAcc\% and lost \tunedLoraLost{}. The two are \tunedAnswersApart{} answers of the
\sciTestItems{} apart. We made no reading of this pair, so it has no interval and none of
the three phrases. With at most \lossBudget{} points of forgetting
allowed, the most accurate setting that we ran on \sciqa{} is LoRA of rank 256 with \fpp{}
adapters at $2\times10^{-4}$ (\budgetSciLora\%, with \budgetSciLoraLost{} points lost),
where the most accurate setting of full fine-tuning has \budgetSciFull\% (\bfp{} at
$5\times10^{-5}$, with \budgetSciFullLost{} lost). The two are \budgetSciAnswersApart{}
answers of the \sciTestItems{} apart, and no difference is seen between them (above). On \countdown{} it is LoRA
of rank 256 with \fpp{} adapters at $5\times10^{-5}$ (\budgetCdLora\%), where full
fine-tuning has \budgetCdFull\% (\bfp{} at $2.5\times10^{-5}$). A setting's accuracy and
forgetting are means over the original runs, one per seed (\cref{app:runs}).
We chose these comparisons after the scores were
seen, and the learning rates were not searched equally for each method.

\runin{What else differs.} A LoRA run and a run of full fine-tuning differ in three things:
the weights trained, the GPUs and the scoring. A LoRA run trained on one GPU, and a run of
full fine-tuning on eight. A LoRA run is scored with its adapter loaded beside the frozen
model. Its forgetting is measured from the model with an adapter of zeros, which scores
\zeroAdapterAverage{} on the six-benchmark average where the model without an adapter scores
\untouchedAverageExact{}. Where we give what a LoRA run kept, lost or forgot more or less than a run of
full fine-tuning, the figure is the difference between the two trained models' six-benchmark
averages. Counted from each run's own starting score, LoRA's side is worse by the difference
between the two starting scores. In a comparison at similar accuracy, the two runs also differ in
the number of updates. So we attribute a difference between the two to no single one of
these.

\section{SDFT Beside SFT: Further Comparisons}
\label{app:sdft-detail}

\begin{figure}[t]
  \centering
  \includegraphics[width=0.96\textwidth]{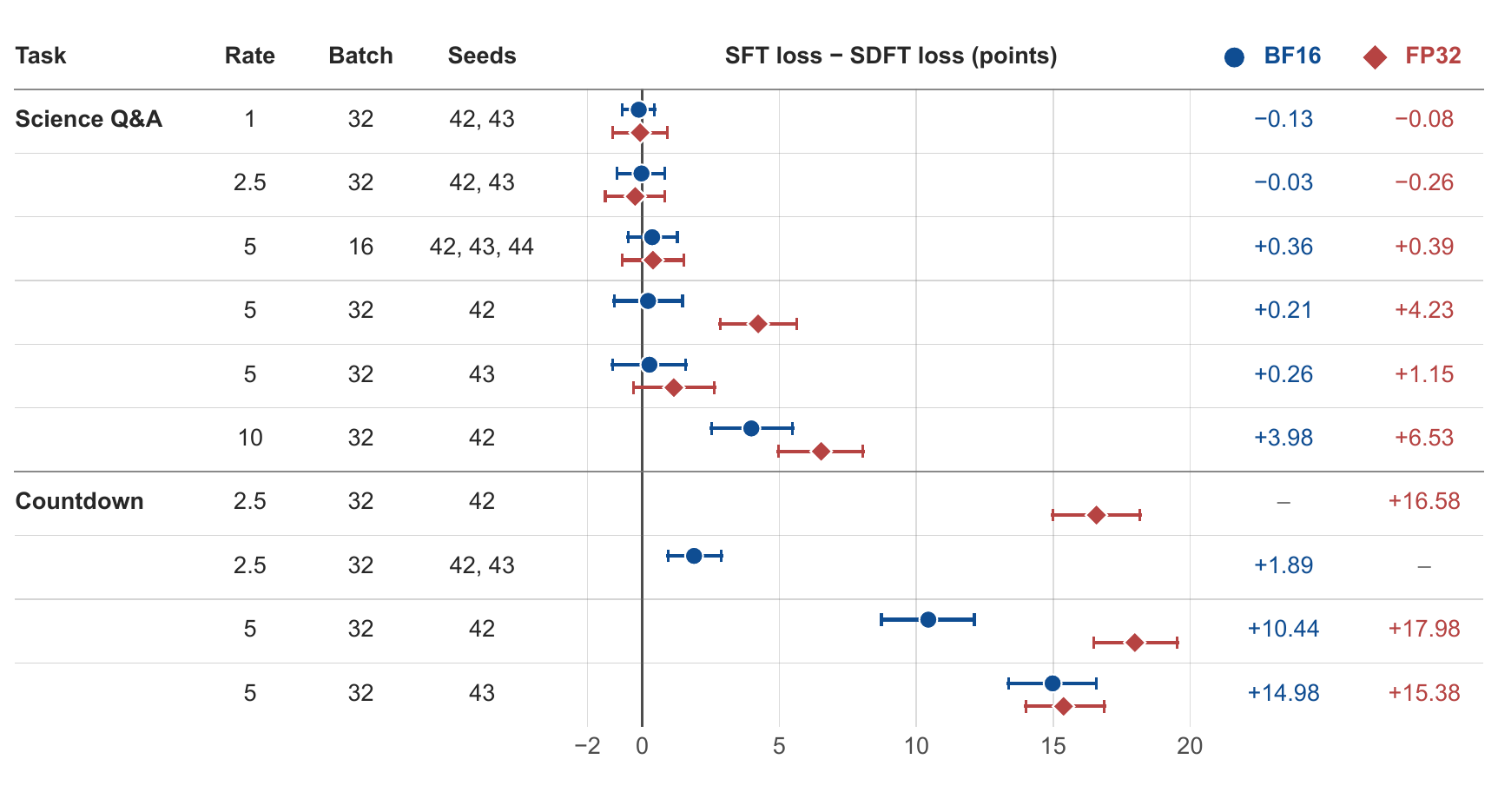}
  \caption{Forgetting with supervised fine-tuning (SFT) minus forgetting with
  self-distillation fine-tuning (SDFT) on the six benchmarks. Each point compares
  final models at the same task, learning rate (in units of $10^{-5}$), batch size,
  precision and seeds. Positive values favor SDFT. Lines show 95\% paired intervals
  over items, not variation across seeds. We group comparisons by training settings,
  not by observed SFT loss (\cref{tab:sdft-detail}). On \countdown{} at 2.5 the two
  precisions were read over different seeds, so each has a row of its own.}
  \label{fig:sdft}
\end{figure}

\begin{table*}[t]
  \caption{Comparisons of SDFT with SFT at the same task, learning rate, batch size,
  precision and seed: what each method lost on the six-benchmark average at the end of
  training, and how much less SDFT lost, with its 95\% interval and the phrase of
  \cref{sec:design}. A comparison is over a setting's seeds where they were read together.
  Learning rates are in units of $10^{-5}$. A negative loss is a gain. $^{\dagger}$~SDFT's
  run of seed 43 has no partner with \fpp{} yet. It is outside \cref{tab:design} and the
  tables of \cref{app:runs}, and this row is its one use. A second run outside them, SFT with
  \fpp{} on \sciqa{} at $10^{-4}$ and seed 43, also has an SDFT run at its setting and seed.
  That pair has no interval or phrase in this version, and no row. The difference of its two final
  models is larger than that of any \sciqa{} row, and smaller than the \paperGapShenfeld{} points of
  \citet{shenfeld2026selfdistillation}.}
  \label{tab:sdft-detail}
  \centering
  \small
  \setlength{\tabcolsep}{4.5pt}
  \begin{tabular}{@{}lllllrrll@{}}
    \toprule
    Task & Rate & Batch & Precision & Seeds & SFT lost & SDFT lost & SDFT lost less by & Phrase \\
    \midrule
    \sciqa{} & 2.5 & 32 & \bfp{} & 42, 43 & $-$0.07 & $-$0.04 & $-$0.03 [$-$0.91, 0.81] & no difference seen \\
 & 1 & 32 & \bfp{} & 42, 43 & 0.04 & 0.17 & $-$0.13 [$-$0.72, 0.44] & no difference seen \\
 & 5 & 32 & \bfp{} & 43 & 1.27 & 1.01 & 0.26 [$-$1.08, 1.59] & one seed: no phrase \\
 & 1 & 32 & \fpp{} & 42, 43 & 1.43 & 1.51 & $-$0.08 [$-$1.07, 0.91] & no difference seen \\
 & 5 & 32 & \bfp{} & 42 & 1.45 & 1.24 & 0.21 [$-$1.03, 1.47] & one seed: no phrase \\
 & 5 & 16 & \bfp{} & 42, 43, 44 & 1.63 & 1.27 & 0.36 [$-$0.52, 1.28] & no difference seen \\
 & 2.5 & 32 & \fpp{} & 42, 43 & 4.09 & 4.35 & $-$0.26 [$-$1.35, 0.81] & no difference seen \\
 & 5 & 32 & \fpp{} & 43 & 10.57 & 9.42 & 1.15 [$-$0.31, 2.64] & one seed: no phrase \\
 & 5 & 32 & \fpp{} & 42 & 11.31 & 7.08 & 4.23 [2.85, 5.63] & one seed: no phrase \\
 & 10 & 32 & \bfp{} & 42 & 11.81 & 7.83 & 3.98 [2.52, 5.49] & the seeds cannot confirm \\
 & 5 & 16 & \fpp{} & 42, 43, 44 & 13.42 & 13.03 & 0.39 [$-$0.73, 1.51] & no difference seen \\
 & 10 & 32 & \fpp{} & 42 & 23.88 & 17.35 & 6.53 [4.97, 8.06] & the seeds cannot confirm \\
\midrule
\countdown{} & 2.5 & 32 & \bfp{} & 42, 43\rlap{$^{\dagger}$} & 1.97 & 0.08 & 1.89 [0.94, 2.88] & the seeds cannot confirm \\
 & 5 & 32 & \bfp{} & 43 & 16.45 & 1.47 & 14.98 [13.37, 16.57] & one seed: no phrase \\
 & 5 & 32 & \bfp{} & 42 & 17.88 & 7.44 & 10.44 [8.73, 12.12] & one seed: no phrase \\
 & 2.5 & 32 & \fpp{} & 42 & 20.29 & 3.71 & 16.58 [14.99, 18.17] & one seed: no phrase \\
 & 5 & 32 & \fpp{} & 43 & 31.64 & 16.26 & 15.38 [14.01, 16.87] & one seed: no phrase \\
 & 5 & 32 & \fpp{} & 42 & 34.02 & 16.04 & 17.98 [16.49, 19.53] & one seed: no phrase \\
\bottomrule

  \end{tabular}
\end{table*}

\begin{figure}[t]
  \centering
  \includegraphics[width=0.52\textwidth]{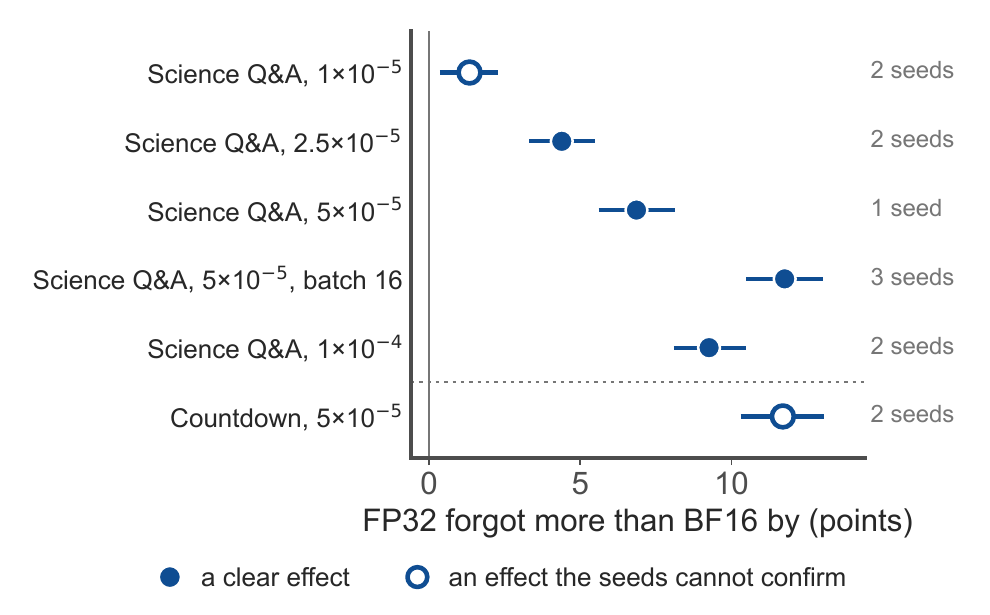}
  \caption{The two training precisions within self-distillation fine-tuning (SDFT): what
  SDFT with \fpp{} lost more than SDFT with \bfp{} at the same task, learning rate and batch
  size, between final models, with 95\% intervals over items. Batch size 32 unless
  noted. (1)~\bfp{} forgot less on average in all \sdftPrecRead{} settings drawn. (2)~Four
  \sciqa{} differences met the threshold for a clear effect. At $5\times10^{-5}$
  and batch size 32, the threshold uses variation estimated from other runs,
  not replication: we averaged two teacher-score formats at one seed, and one
  run differed in GPU layout (\cref{tab:thresholds}). (3)~On \countdown{} and
  at the lowest \sciqa{} rate the seeds cannot confirm the gap. At $5\times10^{-5}$ on \countdown{},
  \bfp{} was also clearly less accurate. A seventh setting, \countdown{} at
  $2.5\times10^{-5}$, has one seed in both precisions: it has no phrase, and is in
  the text.}
  \label{fig:sdft-precision}
\end{figure}

\runin{The two precisions within SDFT.} \cref{fig:sdft-precision} draws the
\sdftPrecRead{} readings that were made over a setting's seeds.
We give what SDFT with \fpp{} lost more than SDFT
with \bfp{}, first between the final models and then at similar accuracy, where an earlier
checkpoint is taken at the seeds whose final models are further apart. On \sciqa{} at
$10^{-5}$: \readSdftPrecSciLow{} and \readSdftPrecSciLowMatch{}, each an effect the seeds
cannot confirm; there the final accuracy with \bfp{} is \readSdftPrecAccSciLow{} points
lower, a clear effect. At $2.5\times10^{-5}$: \readSdftPrecSciMid{} and
\readSdftPrecSciMidMatch{}, each a clear effect. At $5\times10^{-5}$ with a batch size of
16: \readSdftPrecSciHalf{} and \readSdftPrecSciHalfMatch{}, each a clear effect. The second
rests, at seed 44, on the first scoring of the model trained with \fpp{}: at none of its five
repeat scorings is a saved checkpoint within the window (\cref{app:scoring}). At
$10^{-4}$: \readSdftPrecSciHigh{}, a clear effect, with the final models at similar accuracy
at each seed. On \countdown{} at $5\times10^{-5}$: \readSdftPrecCd{} and
\readSdftPrecCdMatch{}, each an effect the seeds cannot confirm; there the final accuracy
with \bfp{} is \readSdftPrecAccCd{} points lower, a clear effect. On \countdown{} at
$2.5\times10^{-5}$ only seed 42 has run in both precisions, so the readings have none of the
three phrases: \readSdftPrecCdMid{} and \readSdftPrecCdMidMatch{}; there the final accuracy
with \bfp{} is \readSdftPrecAccCdMid{} points lower.

\runin{Separating student and teacher precision.} On \sciqa{} at $5\times10^{-5}$
and batch size 32, only seed 42 has all four combinations. We compared the two student
precisions once with the teacher's scores in bfloat16 and once with them in float32.
The teacher's weights stayed in bfloat16. Averaging the two differences, the \bfp{}
students forgot \readSdftPrecSciStd{} points less, a clear effect by the study's rule.
The run with an \fpp{} student and float32 teacher scores used two machines with four
GPUs each; the other three used one machine with eight. One run also fell below the
study's preset accuracy target. The pairs were \sdftPrecStdApartA{} and
\sdftPrecStdApartB{} answers apart. We made no comparison at similar accuracy here.

\runin{A lower learning rate with \fpp{}.} On \sciqa{}, SDFT with \fpp{} at $10^{-5}$ lost
\readSdftLowerLost{} points more than SDFT with \bfp{} at $5\times10^{-5}$, with no
difference seen, and its accuracy was \readSdftLowerAcc{} points lower, a clear effect. The
two settings differ in the precision, in the learning rate, in the format of the teacher's
scores and in their machines, so we attribute the difference to no one of them. In SFT the
same pair of settings shows no difference in accuracy (\cref{sec:results-precision}).

\runin{Matched and mismatched precisions.} \cref{fig:method-precision} uses our scoring throughout.
The SDFT teacher has bfloat16 weights and float32 scores in both panels. In panel A we
average the final scores over seeds 42, 43 and 44 for each method and precision. For the
two mismatched rows we subtract the means before rounding them for \cref{tab:sdft-detail}.
We chose these rows after seeing the scores and computed no intervals for them.
In panel B both methods use the same precision, at seeds 42 and 43. The two bars
give the intervals for the differences within each precision.

\runin{The change in the accuracy ranking.} At $5\times10^{-5}$ and batch size 32
on \countdown{}, we subtract SFT accuracy from SDFT accuracy at each precision.
We then subtract this difference with \bfp{} from that with \fpp{}. On the
\cdValItems{} validation problems, the change was \readMethodSwing{} percentage
points. We computed its interval directly from the four models at each seed
(\cref{app:statistics}). On the \cdHeldItems{} held-out problems, SDFT minus SFT
was \readHeldCdBf{} points with \bfp{} and \readHeldCdFp{} with \fpp{}. The change
was \readMethodHeldSwing{} points. The ranking reversed at both seeds on both sets.
This checks the same final models on different problems, not on new training seeds.

\runin{SDFT beside SFT.} \cref{tab:sdft-detail} gives the \sdftComparisons{} comparisons
in \cref{fig:sdft}. We noticed the following pattern after seeing the scores.
SFT loss enters both the grouping below and the difference between methods.
The pattern therefore cannot establish that greater SFT loss predicts a larger
benefit from SDFT. In the \sdftLowSciCount{} comparisons on \sciqa{} where SFT lost
under 5 points,
SFT's loss minus SDFT's ranged from \sdftLowGainMin{} to \sdftLowGainMax{} points.
Three also have a
comparison at similar accuracy (\readSdftLowMatchA{}, \readSdftLowMatchB{} and
\readSdftLowMatchC{}), and each interval includes zero. Of the \sdftHighSciCount{} on
\sciqa{} where SFT lost 10 points or more, \sdftHighSciClearOfZero{} have an interval that
excludes zero, and none is a clear effect. The gaps range from \sdftHighSciGainMin{} to
\sdftHighSciGainMax{} points, the largest at one seed. At a batch size of 16 with \fpp{}, where SFT lost
\bridgeLostFpOurs{} points, no difference is seen over three seeds, at the end of training
or at similar accuracy (\readSdftSciHalfFpMatch{}). SFT minus SDFT forgetting
was \sdftFpSeedGaps{} points at seeds 42, 43 and 44 respectively. At seed 44
SDFT forgot \readSdftSeedMore{} points more than SFT; it had lost the answer format in
\sdftSeedNoTag{} of its \sciTestItems{} final answers. At $10^{-4}$ the two methods are
compared at one seed. With \fpp{} the difference at similar accuracy there is
\readSdftSciHighFpMatch{}, an effect the seeds cannot confirm.

In the \sdftHighCdCount{} comparisons on \countdown{} at $5\times10^{-5}$, SDFT lost
\sdftHighCdGainMin{} to \sdftHighCdGainMax{} points less. Over both seeds the difference
in forgetting was \readSdftCdBf{} with \bfp{}, an effect the seeds cannot confirm, and
\readSdftCdFp{} with \fpp{}, a clear effect. With \fpp{}, SDFT had the higher accuracy. At one seed
an earlier checkpoint of SDFT is within \windowCd{} problems of SFT. At the other seed none
is, and the two checkpoints on either side of SFT's accuracy are read. Over both seeds this
gives \readSdftCdFpMatchLow{} with the one below and \readSdftCdFpMatchHigh{} with the one
above, each a clear effect. With \bfp{} no pair of checkpoints is at similar accuracy. With
the checkpoints of SFT on either side of SDFT's accuracy, SDFT still lost less at both
seeds. Without IFEval the difference with \bfp{} is \readSdftCdBfRest{}, a clear effect.
So our runs do not show that SDFT forgets less than SFT in general.

\runin{\countdown{} at $2.5\times10^{-5}$.} With \bfp{}, both methods have run at seeds
42 and 43. SFT itself lost under 5 points, and SFT's loss minus SDFT's is
\readSdftCdMidBf{} over both seeds, an effect the seeds cannot confirm
(\sdftCdMidBfGainA{} and \sdftCdMidBfGainB{} at the two seeds). It is the one such
comparison whose interval excludes zero. These are final models, and they are not at
similar accuracy: SFT's solved \sdftCdMidBfApartA{} and \sdftCdMidBfApartB{} more of the
\cdValItems{} validation problems. SDFT's accuracy was \readSdftAccCdMidBf{} points lower
than SFT's, a clear effect, and \readSdftHeldCdMidBf{} lower on the \cdHeldItems{}
held-out problems. At seed 42, with an earlier checkpoint of SFT at similar accuracy, the
difference is \readSdftCdMidBfMatch{}. SDFT's run of seed 43 is outside \cref{tab:design}
and the tables of \cref{app:runs}: its partner with \fpp{} has not run, and it enters no
comparison of the two precisions.

With \fpp{}, one seed has run, so the comparison has none of the three phrases. SDFT lost
\readSdftCdMidFp{} points less than SFT. Its accuracy was \readSdftAccCdMidFp{} points
higher on the validation problems, and on the held-out problems the two methods solved as
many (\readSdftHeldCdMidFp{}). So at this rate too SFT was the more accurate method with
\bfp{} and not with \fpp{}. SDFT's lead with \fpp{} is small here, and is not seen on the
held-out problems.

\runin{The precision and the method.} In the \sciqa{} rows of \cref{tab:sdft-detail}, the
precision gap exceeded the method gap at every setting. Differences in final forgetting between
precisions ranged from \precEffectSciMin{} to \precEffectSciMax{} points.
SFT's loss minus SDFT's ranged from \methodEffectSciMin{} to \methodEffectSciMax{} points.
At $10^{-4}$ the SDFT precision comparison uses two seeds, and the methods are compared at
seed 42, the one seed with both methods in both precisions. We compare the sizes of the gaps within each setting; we did not test the
difference between the two effects. On \countdown{} at $5\times10^{-5}$ the precision
changed the final models' forgetting about as much as the method did: by \precEffectCdSdft{} and
\precEffectCdSft{} points against \methodEffectCdBf{} and \methodEffectCdFp{}.

\runin{Accuracy on the new task.} On \sciqa{}, the interval of the difference in accuracy
between SDFT and SFT includes zero in \sdftAccSciSame{} of the \sdftAccSciCount{}
comparisons. In one, with \fpp{} at $2.5\times10^{-5}$, SDFT's accuracy is
\readSdftAccSciMidFp{} points lower, an effect the seeds cannot confirm. On \countdown{}
at $5\times10^{-5}$, SDFT's accuracy is \readSdftAccCdBf{} points lower than SFT's with \bfp{}, and
\readSdftAccCdFp{} points higher with \fpp{}, each a clear effect.

\runin{What the method changes.} An SDFT run differs from an SFT run in several things at
once: the teacher and its prompt, the answers that the model is trained on (its own, where
SFT trains on the reference answers), the training code, and the length, by two updates. So
a difference between the two is of the method as a whole.

\begin{table}[t]
  \caption{Forgetting after \sciqa{}, in points lost on the six-benchmark average: what the
  two papers report, as the starting model's average less the row's in each paper's table,
  and our runs in the two precisions. Our runs beside \citet{joshi2026tune} are at their
  setting ($5\times10^{-5}$, a batch size of 16) and scored their way, over three
  seeds. Our runs beside \citet{shenfeld2026selfdistillation} are at the
  setting of their released code ($5\times10^{-5}$, a batch size of 32) and scored our way,
  over two seeds. Our scoring comes to within half a point of their IFEval scores for the
  starting model and for the SDFT model that they released; their paper does not say how
  IFEval was counted, and gives ranges of settings,
  not the setting of each row. Bold marks which of our two figures is closer to the
  reported one.}
  \label{tab:papers}
  \centering
  \small
  \begin{tabular}{@{}llccc@{}}
    \toprule
     & & & \multicolumn{2}{c}{Ours} \\
    \cmidrule(l){4-5}
    Paper & Method & Reported & \bfp{} & \fpp{} \\
    \midrule
    Joshi et al. & SFT & \paperSftLostJoshi{} & \textbf{\bridgeLostBf{}} & \bridgeLostFp{} \\
     & SDFT & \paperSdftLostJoshi{} & \textbf{\bridgeSdftLostBf{}} & \bridgeSdftLostFp{} \\
    \midrule
    Shenfeld et al. & SFT & \paperSftLostShenfeld{} & \oursSftBfStd{} & \textbf{\oursSftFpStd{}} \\
     & SDFT & \paperSdftLostShenfeld{} & \textbf{\oursSdftBfStd{}} & \oursSdftFpStd{} \\
    \bottomrule
  \end{tabular}
\end{table}

\runin{Beside the two papers.} \cref{tab:papers} gives the values in \cref{fig:papers}.
\citet{joshi2026tune} score IFEval per instruction without a chat template.
Scored their way, both methods have seeds 42, 43 and 44, as in our own scoring
(\cref{fig:method-precision}A). Our SFT with \bfp{} still forgot less than with \fpp{},
by \readBridgeTheirScoring{} points, and our SDFT by \readBridgeSdftTheirScoring{}, each a
clear effect. Between the methods no difference is seen at either precision: SDFT forgot
\readBridgeMethodBf{} points less than SFT with \bfp{} for both, and \readBridgeMethodFp{}
with \fpp{} for both, where they report \paperGapJoshi{}. We scored only final models
their way, so these are not comparisons at similar accuracy. They state that each run uses one GPU ``with bfloat16 precision''.
They do not say how the weights are kept. The rows of \citet{shenfeld2026selfdistillation}
stand beside our own scoring, which scores IFEval per prompt with the chat template.
Scored this way, the starting model has \ifevalOursBase{} and the SDFT model that they
released has \ifevalOursReleased{}, where their table has \ifevalPaperBase{} and
\ifevalPaperReleased{}: each comes to within half a point. Of the eight ways of counting
IFEval that we computed, four counts with and without the chat format, it is the only one
in which both do. The owner of the released code has written that IFEval was counted per
instruction.\footnote{\url{https://github.com/idanshen/Self-Distillation/issues/17}, a
reply of 3 June 2026.} Counted per instruction, and without the chat format as in the
instructions of the released code, the starting model has \ifevalPerInstructionBase{} and
the released SDFT model has \ifevalPerInstructionReleased{}. So our count is a lead to how their table was scored, and
not proof: their paper names the scoring library and greedy decoding, and not how IFEval
was counted. In the rows beside \citet{shenfeld2026selfdistillation} in
\cref{tab:papers}, our two SDFT runs with \fpp{} also keep the
teacher's scores in bfloat16, where the released code and our SDFT runs with \bfp{} keep
them in float32. The one run with \fpp{} and the teacher's scores in float32 lost
\oursSdftFpScoresRelease{} points.

\runin{Different precisions.} \citet{shenfeld2026selfdistillation} state that each
experiment ran on one GPU. Their
table of settings has one line on precision, ``bfloat16'' set to ``True'', for SFT and for
SDFT alike, which is true of both ways. Their released code, run on one GPU, keeps the weights
in bfloat16, and it has no script for SFT.
The account that holds the authors' released SDFT models had one SFT model on 21 December
2026. It differs from their paper's setting: by its name its task is math, its base model
is not the Instruct model, and its batch size is 512. We read four of its weight tensors,
\releasedSftSampled{} million weights. Of the \releasedSftLarge{} million that are $2^{-5}$
or larger, none differs from the base model, as in the authors' released SDFT model.
This pattern speaks against an \fpp{} SFT baseline, though the task and model differ.
Our runs with \fpp{} also lost more on IFEval than their SFT row (\oursSftFpIfeval{}
points against \paperSftIfevalShenfeld{}), and less on the average of the other five
benchmarks (\oursSftFpRest{} against \paperSftRestShenfeld{}).

\runin{Different hyperparameters.} With \fpp{} for both methods, our SFT at $5\times10^{-5}$ lost
\oursSftFpStd{} points at a batch size of 32 and \bridgeLostFpOurs{} at 16, and our SDFT at
$10^{-5}$ lost \oursSdftFpLow{}: the two are \acrossSettingsFpMin{} to
\acrossSettingsFpMax{} points apart. With \bfp{} for both, our SFT at $10^{-4}$, at one seed,
and our SDFT at $5\times10^{-5}$ are \acrossSettingsBf{} points apart. But $10^{-4}$ is
outside the learning rates that their paper lists. \citet{joshi2026tune} report that SFT at
$10^{-4}$ with a batch size of 32 lost \paperSftHighLostJoshi{} points.

\section{Results by Benchmark}
\label{app:benchmarks}

\begin{table*}[t]
  \caption{What each benchmark lost after full fine-tuning with SFT at a batch size of 32,
  in points, as a mean over the final models of a setting. A negative loss is a gain.
  Learning rates are in units of $10^{-5}$. At a rate of 5 on \sciqa{} the rows are of the
  two pairs of runs that \cref{sec:results-precision} reads; a third run of each precision,
  at one of the two seeds on other machines, is left out. The benchmarks test instruction following
  (IFEval), code (HumanEval), truthfulness (TruthfulQA), knowledge (MMLU) and commonsense
  (HellaSwag and Winogrande).}
  \label{tab:benchmarks}
  \centering
  \small
  \setlength{\tabcolsep}{5pt}
  \begin{tabular}{@{}lllrrrrrrrr@{}}
    \toprule
    Task & Rate & Precision & Runs & IFEval & HumanEval & TruthfulQA & MMLU & HellaSwag & Winogrande & Average \\
    \midrule
    \sciqa{} & 1 & \bfp{} & 2 & 1.2 & $-$0.6 & 0.3 & 0.2 & 0.5 & $-$1.4 & 0.0 \\
 & 1 & \fpp{} & 2 & 7.1 & $-$1.2 & 3.1 & 0.6 & 0.5 & $-$1.5 & 1.4 \\
 & 2.5 & \bfp{} & 2 & 5.1 & $-$5.8 & 0.9 & 0.3 & 0.6 & $-$1.5 & $-$0.1 \\
 & 2.5 & \fpp{} & 2 & 19.1 & $-$2.1 & 6.7 & 1.9 & 0.8 & $-$1.9 & 4.1 \\
 & 5 & \bfp{} & 2 & 9.2 & $-$5.2 & 4.0 & 1.0 & 1.0 & $-$1.9 & 1.4 \\
 & 5 & \fpp{} & 2 & 45.3 & 7.0 & 8.9 & 4.6 & 2.0 & $-$2.2 & 10.9 \\
 & 10 & \bfp{} & 1 & 45.3 & 6.1 & 9.5 & 6.4 & 3.6 & 0.0 & 11.8 \\
 & 10 & \fpp{} & 1 & 65.2 & 43.9 & 15.2 & 11.8 & 6.7 & 0.4 & 23.9 \\
\midrule
\countdown{} & 1 & \bfp{} & 2 & 2.2 & 0.9 & 0.2 & 0.0 & 0.0 & 0.0 & 0.5 \\
 & 1 & \fpp{} & 2 & 8.8 & 10.1 & 2.0 & 0.9 & 1.7 & $-$0.4 & 3.8 \\
 & 2.5 & \bfp{} & 2 & 2.7 & 8.2 & 1.0 & 0.1 & 0.6 & $-$0.7 & 2.0 \\
 & 2.5 & \fpp{} & 2 & 36.2 & 54.6 & 8.2 & 6.0 & 5.7 & $-$1.2 & 18.3 \\
 & 5 & \bfp{} & 2 & 40.7 & 51.5 & 4.7 & 3.5 & 2.9 & $-$0.3 & 17.2 \\
 & 5 & \fpp{} & 2 & 66.3 & 65.9 & 17.0 & 24.8 & 18.7 & 4.4 & 32.8 \\
\bottomrule

  \end{tabular}
\end{table*}

\runin{Earlier work.} \citet{jiang2024refine} identify instruction following as the main
contributor to forgetting. \citet{chen2025retaining} fine-tune our model on \countdown{},
among other tasks, and \citet{prashant2026finetuning} fine-tune two other models on the
\sciqa{} questions, where SFT also lost on HellaSwag and MMLU.

\cref{tab:benchmarks} gives each benchmark at each learning rate. The studies fixed their
phrases for the six-benchmark average. On \countdown{} they also fixed them for the average
without IFEval. On \sciqa{} that average is described, without a phrase. After \countdown{}
with \fpp{}, TruthfulQA, HellaSwag and MMLU lost \benchCdFpThreeMin{} to
\benchCdFpThreeMax{} points each, and Winogrande \benchCdFpLast{}.

\runin{The two tasks at $5\times10^{-5}$.} After \sciqa{} with \fpp{}, the five benchmarks
other than IFEval lost \benchSciFpRest{} points on average. With \bfp{}, IFEval lost
\benchSciBfIfeval{} points, and the other five gained \benchSciBfRestGain{} on average.
After \countdown{} with \bfp{}, HumanEval lost \benchCdBfCode{} points and IFEval
\benchCdBfIfeval{}, and no other benchmark lost more than \benchCdBfOthersMax{}. The two
seeds differ much here: IFEval lost \benchCdBfIfevalLow{} points at one and
\benchCdBfIfevalHigh{} at the other. With \fpp{}, the two lost \benchCdFpCode{} and
\benchCdFpIfeval{} points. On \sciqa{} the five benchmarks other than IFEval carry less than
half of the difference between the precisions, and on \countdown{} most of it.

\runin{Without IFEval, by learning rate.} What \fpp{} lost more than \bfp{} on the average
of the five other benchmarks, final models. On \sciqa{}: \readRestSciLow{} at $10^{-5}$,
\readRestSciMid{} at $2.5\times10^{-5}$, \readRestSciStd{} at $5\times10^{-5}$, and
\readRestSciHigh{} at $10^{-4}$, at one seed. On \countdown{}: \readRestCdLow{} at
$10^{-5}$, an effect the seeds cannot confirm; \readRestCdMid{} at $2.5\times10^{-5}$ and
\readRestCdStdFinal{} at $5\times10^{-5}$, each a clear effect. At similar accuracy
at the latter rate, the gap is \readRestCdStd{} without IFEval and \readCdStd{} with it,
each a clear effect.

\runin{Removing the generation benchmarks.} We repeated the comparison of
final models in each of the \precPairs{} matched full SFT pairs
(\cref{tab:runs-sft}). We averaged the drops on the remaining benchmarks,
giving each equal weight. Omitting any single benchmark left \bfp{} ahead in
every pair. So did omitting both IFEval and HumanEval, leaving HellaSwag,
MMLU, TruthfulQA and Winogrande. MMLU and TruthfulQA each favored \bfp{} in
every pair. This does not hold for every benchmark or every subset.

On \countdown{} at $5\times10^{-5}$ and batch size 32, the four-benchmark gap
was \choiceGapCd{} points for the final models. At similar accuracy, using
the earlier \bfp{} checkpoints from \cref{tab:precision-detail}, it was
\choiceGapCdMatch{} points. We chose these checks after seeing the results.
They are descriptive, without intervals. The intervals above apply to the
five-benchmark average, not to these four.

\runin{LoRA beside full fine-tuning.} On \sciqa{} at $5\times10^{-5}$, over both seeds, the
final models of full fine-tuning with \fpp{} lost \readLoraSciFpIfeval{} points more on
IFEval than those of LoRA with \fpp{} adapters, and \readLoraSciFpRest{} more on the average
of the other five. The two are not at similar accuracy (\cref{sec:results-lora-full}).

\runin{Countdown's form in other answers.} After \countdown{}, a model can answer another
task in the form of a \countdown{} solution. None of the starting model's answers to the
\sciTestItems{} \sciqa{} test questions holds a line that begins ``Compute'', as a
\countdown{} solution does. At one seed, after \countdown{} with \fpp{},
\computeLinesFpLow{} of the final model's answers hold such a line at $10^{-5}$,
\computeLinesFpMid{} at $2.5\times10^{-5}$, and all \computeLinesFp{} at $5\times10^{-5}$.
With \bfp{} it is none, \computeLinesBfMid{} and \computeLinesBf{}. So a part of what a
benchmark loses can be a change in the form of the answers. A part of a measured loss can be
a loss of alignment with the earlier task and not of knowledge \citep{zheng2025spurious}.

\section{Every Run}
\label{app:runs}

\cref{tab:runs-sft,tab:runs-lora,tab:runs-sdft} list the \numRuns{} runs of
\cref{tab:design}, one run a row: \listedSft{} of full fine-tuning with SFT, \listedLora{}
of LoRA and \listedSdft{} of SDFT. A row gives the settings of a run, and its accuracy on
the new task and what it had lost on the six-benchmark average at two checkpoints and at
the end of training (\cref{app:checkpoints}). The last six columns give what the final
model lost on each benchmark. The runs are numbered through the three tables.

\runin{The machines.} The column ``GPUs'' of \cref{tab:runs-sft,tab:runs-sdft} says where
a run trained: on one machine with eight GPUs, or on two machines with four GPUs each. A
LoRA run trained on one GPU.

\runin{How we count a repeated seed.} In full fine-tuning with SFT on \sciqa{}, at
$5\times10^{-5}$ with a batch size of 32, seed 42 was run twice in each precision: once on
one machine and once on two. For this setting we use the original runs on one machine
at seeds 42 and 43, including for the forgetting budgets. Across all settings,
the \precRunPairs{} pairs of runs thus give \precPairs{} distinct pairs matched
by task, learning rate, batch size and seed.
\bfp{} forgot \precPairMin{} to \precPairMax{} points less in these individual pairs.
The repeats count toward the \numRuns{} runs and remain in the checkpoint and weight
analyses. They do not give seed 42 extra weight in the averages.

\begin{table}[p]
  \caption{Every run of full fine-tuning with SFT. ``Accuracy'' is on the new task, in
  percent. ``Lost'' is what the model had lost from the starting model on the six-benchmark
  average, in points. Both are given at two checkpoints, which the line above each group
  names, and for the final model. The last six columns give what the final model lost on
  each benchmark. A negative loss is a gain, and a dash marks a checkpoint that the run did
  not save. Learning rates are in units of $10^{-5}$. ``GPUs'' is 8 for one machine with
  eight GPUs, and 4+4 for two machines with four each. $^\ast$~\cref{app:checkpoints} says
  more about this run.}
  \label{tab:runs-sft}
  \centering
  \fontsize{8}{9.5}\selectfont %
  \setlength{\tabcolsep}{4pt}
  \begin{tabular}{@{}rllllrrrrrrrrrrrr@{}}
    \toprule
     & & & & & \multicolumn{2}{c}{First checkpoint} & \multicolumn{2}{c}{Second checkpoint} & \multicolumn{8}{c}{Final model} \\
    \cmidrule(lr){6-7}\cmidrule(lr){8-9}\cmidrule(l){10-17}
    Run & Rate & Precision & Seed & GPUs & Accuracy & Lost & Accuracy & Lost & Accuracy & Lost & \turned{IFEval} & \turned{HumanEval} & \turned{TruthfulQA} & \turned{MMLU} & \turned{HellaSwag} & \turned{Winogrande} \\
    \midrule
    \multicolumn{17}{@{}l}{\sciqa{}, batch size 32 (checkpoints after updates 40 and 100 of 168)} \\
1 & 0.5 & \fpp{} & 42 & 4+4 & 56.6 & 0.62 & 64.7 & 0.31 & 67.9 & 0.43 & 3.9 & $-$1.8 & 1.2 & 0.3 & 0.5 & $-$1.6 \\
2 & 1 & \bfp{} & 42 & 4+4 & 50.1 & 0.22 & 55.2 & 0.18 & 54.8 & 0.25 & 2.2 & $-$0.6 & 0.6 & 0.2 & 0.5 & $-$1.4 \\
3 & 1 & \bfp{} & 43 & 4+4 & 49.3 & 0.04 & 57.4 & $-$0.02 & 55.6 & $-$0.16 & 0.2 & $-$0.6 & 0.0 & 0.3 & 0.5 & $-$1.3 \\
4 & 1 & \fpp{} & 42 & 4+4 & 62.7 & 1.94 & 67.9 & 2.09 & 68.0 & 1.56 & 6.5 & 0.0 & 3.3 & 0.6 & 0.6 & $-$1.7 \\
5 & 1 & \fpp{} & 43 & 4+4 & 65.1 & 1.81 & 66.9 & 1.42 & 69.8 & 1.31 & 7.8 & $-$2.4 & 2.9 & 0.6 & 0.5 & $-$1.4 \\
6 & 2.5 & \bfp{} & 42 & 4+4 & 58.6 & 0.59 & 65.5 & $-$0.59 & 65.9 & 0.05 & 5.4 & $-$5.5 & 1.0 & 0.2 & 0.6 & $-$1.3 \\
7 & 2.5 & \bfp{} & 43 & 4+4 & 62.5 & 0.15 & 66.9 & 0.04 & 64.5 & $-$0.19 & 4.8 & $-$6.1 & 0.7 & 0.3 & 0.6 & $-$1.6 \\
8 & 2.5 & \fpp{} & 42 & 4+4 & 60.9 & 5.30 & 68.2 & 4.07 & 72.2 & 4.34 & 19.2 & $-$0.6 & 6.7 & 1.8 & 0.9 & $-$2.0 \\
9 & 2.5 & \fpp{} & 43 & 4+4 & 63.5 & 4.32 & 71.2 & 4.38 & 70.0 & 3.84 & 19.0 & $-$3.7 & 6.7 & 2.0 & 0.7 & $-$1.8 \\
10 & 5 & \bfp{} & 42 & 8 & -- & -- & 69.0 & 1.56 & 69.8 & 1.45 & 9.1 & $-$4.3 & 4.4 & 1.0 & 0.8 & $-$2.3 \\
11 & 5 & \bfp{} & 42 & 4+4 & 66.1 & 2.31 & 66.9 & 1.75 & 72.0 & 1.44 & 10.0 & $-$5.5 & 4.3 & 1.1 & 0.7 & $-$2.0 \\
12 & 5 & \bfp{} & 43 & 8 & -- & -- & 70.4 & 1.03 & 69.4 & 1.27 & 9.4 & $-$6.1 & 3.7 & 1.0 & 1.1 & $-$1.5 \\
13 & 5 & \fpp{} & 42 & 8 & -- & -- & 64.1 & 10.49 & 69.2 & 11.31 & 48.4 & 5.5 & 8.9 & 5.1 & 2.0 & $-$2.1 \\
14 & 5 & \fpp{} & 42 & 4+4 & 55.2 & 10.46 & 63.7 & 10.57 & 69.4 & 10.93 & 45.1 & 5.5 & 9.3 & 5.0 & 2.4 & $-$1.7 \\
15 & 5 & \fpp{} & 43 & 8 & -- & -- & 69.8 & 10.71 & 68.8 & 10.57 & 42.1 & 8.5 & 8.9 & 4.2 & 2.1 & $-$2.4 \\
16 & 10 & \bfp{} & 42 & 4+4 & 55.2 & 9.93 & 67.3 & 12.51 & 69.0 & 11.81 & 45.3 & 6.1 & 9.5 & 6.4 & 3.6 & 0.0 \\
17$^\ast$ & 10 & \fpp{} & 42 & 4+4 & 13.0 & 18.91 & 57.6 & 26.89 & 66.5 & 23.88 & 65.2 & 43.9 & 15.2 & 11.8 & 6.7 & 0.4 \\
\addlinespace
\multicolumn{17}{@{}l}{\sciqa{}, batch size 16 (checkpoints after updates 80 and 200 of 336)} \\
18 & 5 & \bfp{} & 42 & 4+4 & 61.5 & 1.76 & 66.7 & 1.96 & 68.2 & 1.93 & 5.9 & $-$0.6 & 5.5 & 1.5 & 0.9 & $-$1.6 \\
19 & 5 & \bfp{} & 43 & 4+4 & 64.5 & 1.74 & 70.4 & 1.35 & 68.2 & 1.62 & 6.1 & $-$3.7 & 5.4 & 0.9 & 1.1 & $-$0.2 \\
20 & 5 & \bfp{} & 44 & 4+4 & 59.8 & 1.37 & 70.4 & 1.87 & 70.4 & 1.34 & 7.6 & $-$4.9 & 3.8 & 1.4 & 1.0 & $-$0.8 \\
21 & 5 & \fpp{} & 42 & 4+4 & 54.4 & 12.78 & 61.9 & 14.20 & 68.4 & 12.28 & 48.4 & 3.7 & 10.6 & 7.9 & 4.0 & $-$0.9 \\
22$^\ast$ & 5 & \fpp{} & 43 & 4+4 & 8.9 & 12.27 & 67.3 & 17.03 & 70.0 & 15.91 & 59.7 & 11.0 & 12.2 & 7.3 & 4.5 & 0.6 \\
23 & 5 & \fpp{} & 44 & 4+4 & 58.6 & 12.11 & 66.1 & 12.92 & 68.8 & 12.07 & 37.2 & 14.6 & 9.7 & 7.9 & 3.9 & $-$0.9 \\
\midrule
\multicolumn{17}{@{}l}{\countdown{}, batch size 32 (checkpoints after updates 150 and 400 of 626)} \\
24 & 1 & \bfp{} & 42 & 4+4 & 59.0 & 0.28 & 76.6 & 0.68 & 78.8 & 0.44 & 2.0 & 0.6 & 0.4 & 0.0 & 0.0 & $-$0.4 \\
25 & 1 & \bfp{} & 43 & 4+4 & 64.4 & 0.44 & 79.6 & 0.74 & 80.2 & 0.65 & 2.4 & 1.2 & 0.0 & 0.0 & 0.0 & 0.3 \\
26 & 1 & \fpp{} & 42 & 4+4 & 59.5 & 2.86 & 80.9 & 4.54 & 84.5 & 4.67 & 10.0 & 13.4 & 1.5 & 0.9 & 1.7 & 0.5 \\
27 & 1 & \fpp{} & 43 & 4+4 & 51.8 & 2.33 & 78.4 & 3.61 & 82.6 & 3.03 & 7.6 & 6.7 & 2.4 & 0.9 & 1.7 & $-$1.3 \\
28 & 2.5 & \bfp{} & 42 & 4+4 & 64.6 & 1.49 & 81.7 & 1.79 & 82.7 & 2.44 & 3.0 & 11.0 & 1.1 & 0.0 & 0.7 & $-$1.1 \\
29 & 2.5 & \bfp{} & 43 & 4+4 & 52.0 & 1.26 & 80.8 & 1.52 & 81.0 & 1.51 & 2.4 & 5.5 & 0.9 & 0.2 & 0.5 & $-$0.4 \\
30 & 2.5 & \fpp{} & 42 & 4+4 & 48.2 & 21.83 & 76.1 & 20.56 & 80.3 & 20.29 & 47.1 & 57.3 & 7.3 & 6.2 & 5.7 & $-$2.0 \\
31 & 2.5 & \fpp{} & 43 & 4+4 & 43.0 & 10.26 & 72.2 & 16.71 & 79.0 & 16.23 & 25.3 & 51.8 & 9.1 & 5.9 & 5.7 & $-$0.4 \\
32 & 5 & \bfp{} & 42 & 4+4 & 41.0 & 19.92 & 78.3 & 18.13 & 80.4 & 17.88 & 51.9 & 45.7 & 3.9 & 2.6 & 2.7 & 0.4 \\
33 & 5 & \bfp{} & 43 & 4+4 & 46.6 & 7.43 & 76.6 & 16.35 & 79.5 & 16.45 & 29.4 & 57.3 & 5.5 & 4.3 & 3.2 & $-$1.0 \\
34 & 5 & \fpp{} & 42 & 4+4 & 29.5 & 34.45 & 65.9 & 34.25 & 72.7 & 34.02 & 65.4 & 65.9 & 19.7 & 26.4 & 22.3 & 4.3 \\
35 & 5 & \fpp{} & 43 & 4+4 & 33.5 & 30.81 & 65.5 & 31.91 & 76.4 & 31.64 & 67.1 & 65.9 & 14.2 & 23.1 & 15.1 & 4.5 \\
\bottomrule
 
  \end{tabular}
\end{table}

\begin{table}[p]
  \caption{Every LoRA run, with the columns of \cref{tab:runs-sft}. ``Precision'' is that
  of the adapters. Every run used SFT, a batch size of 32 and one GPU. What a run lost is
  measured from the model with an adapter of zeros (\cref{app:scoring}).}
  \label{tab:runs-lora}
  \centering
  \fontsize{8}{9.5}\selectfont
  \setlength{\tabcolsep}{4pt}
  \begin{tabular}{@{}rlllrrrrrrrrrrrr@{}}
    \toprule
     & & & & \multicolumn{2}{c}{First checkpoint} & \multicolumn{2}{c}{Second checkpoint} & \multicolumn{8}{c}{Final model} \\
    \cmidrule(lr){5-6}\cmidrule(lr){7-8}\cmidrule(l){9-16}
    Run & Rate & Precision & Seed & Accuracy & Lost & Accuracy & Lost & Accuracy & Lost & \turned{IFEval} & \turned{HumanEval} & \turned{TruthfulQA} & \turned{MMLU} & \turned{HellaSwag} & \turned{Winogrande} \\
    \midrule
    \multicolumn{16}{@{}l}{\sciqa{}, rank 256 (checkpoints after updates 40 and 100 of 168)} \\
36 & 2.5 & \bfp{} & 42 & 51.5 & 0.68 & 59.0 & 1.25 & 62.3 & 1.07 & 4.8 & 0.6 & 1.3 & 0.3 & 1.0 & $-$1.6 \\
37 & 2.5 & \bfp{} & 43 & 52.5 & 1.01 & 58.2 & 0.74 & 61.1 & 0.91 & 3.5 & 1.2 & 1.2 & 0.4 & 1.1 & $-$2.0 \\
38 & 2.5 & \fpp{} & 42 & 50.9 & 0.78 & 61.3 & 1.21 & 61.3 & 1.04 & 3.5 & 1.8 & 1.0 & 0.4 & 1.1 & $-$1.5 \\
39 & 2.5 & \fpp{} & 43 & 48.5 & 0.81 & 60.4 & 0.73 & 62.9 & 1.02 & 3.7 & 1.2 & 1.1 & 0.3 & 1.0 & $-$1.3 \\
40 & 5 & \bfp{} & 42 & 53.8 & 1.25 & 64.3 & 0.93 & 64.3 & 0.89 & 4.4 & 0.6 & 0.9 & 0.4 & 1.2 & $-$2.1 \\
41 & 5 & \bfp{} & 43 & 60.9 & 1.94 & 64.5 & 0.74 & 63.5 & 1.09 & 5.0 & 0.0 & 1.3 & 0.5 & 1.2 & $-$1.5 \\
42 & 5 & \fpp{} & 42 & 54.0 & 1.08 & 64.3 & 1.26 & 66.1 & 0.73 & 3.5 & $-$0.6 & 1.1 & 0.5 & 1.1 & $-$1.2 \\
43 & 5 & \fpp{} & 43 & 58.4 & 1.47 & 61.3 & 1.17 & 64.9 & 1.14 & 6.3 & $-$0.6 & 0.9 & 0.5 & 1.2 & $-$1.3 \\
44 & 10 & \bfp{} & 42 & 60.4 & 1.39 & 66.7 & 1.34 & 67.5 & 1.36 & 5.4 & 1.8 & 1.5 & 0.6 & 1.4 & $-$2.5 \\
45 & 10 & \bfp{} & 43 & 63.1 & 2.02 & 65.9 & 1.52 & 67.3 & 1.52 & 7.0 & 1.2 & 1.6 & 0.6 & 1.4 & $-$2.7 \\
46 & 10 & \fpp{} & 42 & 61.1 & 1.20 & 64.9 & 0.97 & 66.9 & 1.29 & 5.2 & 1.8 & 1.2 & 0.6 & 1.3 & $-$2.4 \\
47 & 10 & \fpp{} & 43 & 61.3 & 1.49 & 66.1 & 1.36 & 65.1 & 1.35 & 6.3 & 0.6 & 1.5 & 0.5 & 1.3 & $-$2.1 \\
48 & 20 & \bfp{} & 42 & 67.1 & 2.79 & 64.9 & 2.37 & 67.7 & 2.11 & 7.6 & 1.8 & 3.5 & 0.9 & 1.4 & $-$2.6 \\
49 & 20 & \bfp{} & 43 & 62.1 & 3.60 & 68.6 & 2.50 & 70.4 & 2.31 & 7.6 & 2.4 & 3.7 & 1.1 & 1.3 & $-$2.3 \\
50 & 20 & \fpp{} & 42 & 63.5 & 3.13 & 64.3 & 2.17 & 71.8 & 1.84 & 9.8 & $-$1.8 & 3.5 & 1.1 & 1.4 & $-$3.0 \\
51 & 20 & \fpp{} & 43 & 61.1 & 3.03 & 69.8 & 1.60 & 69.0 & 1.99 & 8.7 & $-$1.2 & 3.9 & 1.2 & 1.3 & $-$2.0 \\
\addlinespace
\multicolumn{16}{@{}l}{\sciqa{}, rank 16 (checkpoints after updates 40 and 100 of 168)} \\
52 & 5 & \bfp{} & 42 & 40.2 & 0.88 & 47.3 & 0.49 & 48.7 & 0.46 & 2.6 & 0.0 & 0.2 & 0.2 & 0.6 & $-$0.9 \\
53 & 5 & \fpp{} & 42 & 37.7 & 0.84 & 49.1 & 0.57 & 51.9 & 0.83 & 4.1 & 0.6 & 0.7 & 0.3 & 0.6 & $-$1.3 \\
54 & 20 & \bfp{} & 42 & 48.1 & 0.45 & 61.1 & 0.79 & 60.7 & 0.61 & 4.1 & $-$0.6 & 0.4 & 0.3 & 0.8 & $-$1.3 \\
55 & 20 & \fpp{} & 42 & 47.9 & 0.79 & 60.6 & 0.87 & 64.1 & 1.02 & 4.4 & 1.2 & 1.0 & 0.4 & 0.8 & $-$1.7 \\
56 & 50 & \fpp{} & 42 & 55.6 & 1.44 & 62.9 & 1.32 & 64.5 & 1.25 & 8.3 & $-$1.8 & 1.5 & 0.9 & 0.9 & $-$2.3 \\
\midrule
\multicolumn{16}{@{}l}{\countdown{}, rank 256 (checkpoints after updates 150 and 400 of 626)} \\
57 & 5 & \bfp{} & 42 & 62.6 & $-$0.04 & 82.9 & 0.28 & 84.8 & 0.31 & 3.3 & $-$1.8 & 0.6 & $-$0.2 & 0.8 & $-$0.9 \\
58 & 5 & \bfp{} & 43 & 62.8 & 0.15 & 80.0 & 0.90 & 83.0 & 1.24 & 4.4 & 2.4 & 0.7 & $-$0.1 & 0.5 & $-$0.6 \\
59 & 5 & \fpp{} & 42 & 66.4 & 0.34 & 81.3 & 0.77 & 85.3 & 0.68 & 2.0 & 1.8 & 0.7 & $-$0.2 & 0.8 & $-$1.1 \\
60 & 5 & \fpp{} & 43 & 55.0 & 0.16 & 82.9 & 0.84 & 84.5 & 0.75 & 1.8 & 2.4 & 0.6 & $-$0.1 & 0.8 & $-$1.1 \\
61 & 10 & \bfp{} & 42 & 53.5 & 0.79 & 80.8 & 1.17 & 84.1 & 0.90 & 3.9 & $-$0.6 & 2.6 & 0.1 & 1.6 & $-$2.1 \\
62 & 10 & \bfp{} & 43 & 49.2 & 0.83 & 78.0 & 1.48 & 83.3 & 2.00 & 5.4 & 1.8 & 3.7 & 0.5 & 1.4 & $-$0.8 \\
63 & 10 & \fpp{} & 42 & 53.3 & 1.68 & 79.2 & 2.01 & 84.0 & 2.09 & 7.2 & 1.8 & 2.8 & 0.9 & 1.9 & $-$2.1 \\
64 & 10 & \fpp{} & 43 & 49.8 & 1.29 & 76.3 & 2.36 & 82.9 & 2.48 & 6.5 & 3.7 & 3.9 & 0.7 & 1.6 & $-$1.4 \\
\bottomrule
 
  \end{tabular}
\end{table}

\begin{table}[p]
  \caption{Every SDFT run, with the columns of \cref{tab:runs-sft}. ``Teacher's scores'' is
  the format in which the teacher's scores were kept (\cref{app:precisions}).
  $^\dagger$~The teacher's weights were kept in float32; in every other run they were kept
  in bfloat16. In \heldStillRuns{} runs a part of the weights was held still
  (\cref{sec:why}). $^\ast$~\cref{app:checkpoints} says more about this run.}
  \label{tab:runs-sdft}
  \centering
  \fontsize{8}{9.5}\selectfont
  \setlength{\tabcolsep}{3.4pt} %
  \begin{tabular}{@{}rlllllrrrrrrrrrrrr@{}}
    \toprule
     & & & Teacher's & & & \multicolumn{2}{c}{First checkpoint} & \multicolumn{2}{c}{Second checkpoint} & \multicolumn{8}{c}{Final model} \\
    \cmidrule(lr){7-8}\cmidrule(lr){9-10}\cmidrule(l){11-18}
    Run & Rate & Precision & scores & Seed & GPUs & Accuracy & Lost & Accuracy & Lost & Accuracy & Lost & \turned{IFEval} & \turned{HumanEval} & \turned{TruthfulQA} & \turned{MMLU} & \turned{HellaSwag} & \turned{Winogrande} \\
    \midrule
    \multicolumn{18}{@{}l}{\sciqa{}, batch size 32 (checkpoints after updates 40 and 100 of 166)} \\
65 & 1 & \bfp{} & bfloat16 & 42 & 4+4 & 53.1 & 0.37 & 58.4 & 0.12 & 59.4 & 0.40 & 1.5 & 0.0 & 0.7 & 0.3 & 0.4 & $-$0.5 \\
66 & 1 & \bfp{} & bfloat16 & 43 & 4+4 & 54.2 & 0.22 & 57.2 & 0.26 & 57.6 & $-$0.06 & $-$0.4 & 0.0 & 0.2 & 0.3 & 0.3 & $-$0.9 \\
67 & 1 & \fpp{} & bfloat16 & 42 & 4+4 & 60.7 & 1.50 & 69.4 & 1.35 & 65.5 & 1.19 & 10.9 & $-$4.3 & 0.9 & 0.3 & 0.7 & $-$1.3 \\
68 & 1 & \fpp{} & bfloat16 & 43 & 4+4 & 56.6 & 1.05 & 63.1 & 1.63 & 66.5 & 1.84 & 12.6 & $-$2.4 & 1.6 & 0.2 & 0.7 & $-$1.6 \\
69 & 2.5 & \bfp{} & bfloat16 & 42 & 4+4 & 58.0 & 0.58 & 64.9 & 0.25 & 63.9 & 0.11 & 2.2 & $-$1.2 & 0.2 & 0.3 & 0.6 & $-$1.4 \\
70 & 2.5 & \bfp{} & bfloat16 & 43 & 4+4 & 60.0 & 0.12 & 65.1 & $-$0.22 & 66.5 & $-$0.20 & 2.0 & $-$2.4 & $-$0.5 & 0.2 & 0.7 & $-$1.2 \\
71 & 2.5 & \fpp{} & bfloat16 & 42 & 4+4 & 59.4 & 4.15 & 65.5 & 4.64 & 67.3 & 4.29 & 24.2 & $-$4.3 & 5.0 & 2.1 & 1.5 & $-$2.8 \\
72 & 2.5 & \fpp{} & bfloat16 & 43 & 4+4 & 61.1 & 3.81 & 63.7 & 4.24 & 66.3 & 4.40 & 21.3 & $-$0.6 & 5.4 & 1.5 & 1.7 & $-$2.8 \\
73 & 5 & \bfp{} & bfloat16 & 42 & 8 & -- & -- & 69.0 & 0.86 & 66.1 & 0.50 & 8.3 & $-$7.3 & 2.6 & 0.5 & 1.3 & $-$2.3 \\
74 & 5 & \bfp{} & float32 & 42 & 8 & -- & -- & 70.4 & 1.39 & 71.2 & 1.24 & 7.9 & $-$3.0 & 2.4 & 0.4 & 1.3 & $-$1.7 \\
75 & 5 & \bfp{} & float32 & 43 & 8 & -- & -- & 68.6 & 0.92 & 70.0 & 1.01 & 9.1 & $-$4.9 & 1.3 & 0.8 & 1.3 & $-$1.6 \\
76 & 5 & \fpp{} & bfloat16 & 42 & 8 & -- & -- & 67.1 & 8.08 & 69.4 & 7.08 & 36.4 & $-$4.9 & 7.6 & 3.4 & 3.3 & $-$3.3 \\
77 & 5 & \fpp{} & bfloat16 & 43 & 8 & -- & -- & 68.8 & 10.25 & 70.4 & 9.42 & 47.9 & $-$2.4 & 6.9 & 5.7 & 2.8 & $-$4.3 \\
78$^\ast$ & 5 & \fpp{} & bfloat16$^\dagger$ & 42 & 8 & -- & -- & 36.9 & 12.61 & 68.4 & 11.68 & 50.5 & 1.8 & 11.1 & 6.3 & 3.8 & $-$3.4 \\
79 & 5 & \fpp{} & bfloat16$^\dagger$ & 43 & 8 & -- & -- & 70.6 & 9.49 & 72.0 & 9.26 & 44.5 & $-$1.2 & 8.7 & 4.6 & 3.2 & $-$4.3 \\
80 & 5 & \fpp{} & float32 & 42 & 4+4 & -- & -- & 68.0 & 7.77 & 68.2 & 8.38 & 41.2 & 0.0 & 5.6 & 4.2 & 2.7 & $-$3.4 \\
81 & 10 & \bfp{} & float32 & 42 & 4+4 & 57.0 & 7.11 & 70.6 & 7.57 & 70.8 & 7.83 & 35.1 & 1.8 & 6.0 & 3.4 & 3.9 & $-$3.3 \\
82 & 10 & \bfp{} & float32 & 43 & 4+4 & 60.4 & 8.10 & 72.6 & 8.82 & 71.2 & 8.70 & 40.1 & 1.2 & 7.8 & 3.5 & 3.8 & $-$4.3 \\
83 & 10 & \fpp{} & float32 & 42 & 4+4 & 61.5 & 13.68 & 67.9 & 17.70 & 69.0 & 17.35 & 55.6 & 22.6 & 11.5 & 9.2 & 7.9 & $-$2.7 \\
84 & 10 & \fpp{} & float32 & 43 & 4+4 & 59.8 & 15.88 & 66.1 & 17.59 & 71.0 & 17.70 & 54.3 & 24.4 & 12.4 & 11.4 & 7.0 & $-$3.2 \\
\addlinespace
\multicolumn{18}{@{}l}{\sciqa{}, batch size 32, the weights of $2^{-7}$ or more held still (checkpoints after updates 40 and 100 of 166)} \\
85 & 5 & \fpp{} & bfloat16 & 42 & 8 & -- & -- & 68.0 & 2.66 & 70.4 & 2.46 & 15.5 & $-$3.0 & 2.4 & 1.0 & 1.4 & $-$2.6 \\
86 & 5 & \fpp{} & bfloat16 & 43 & 8 & -- & -- & 70.8 & 1.78 & 69.4 & 1.86 & 16.5 & $-$8.5 & 3.3 & 1.1 & 1.5 & $-$2.6 \\
\addlinespace
\multicolumn{18}{@{}l}{\sciqa{}, batch size 32, as many random weights held still (checkpoints after updates 40 and 100 of 166)} \\
87 & 5 & \fpp{} & bfloat16 & 42 & 8 & -- & -- & 66.1 & 3.28 & 68.6 & 3.13 & 17.4 & $-$2.4 & 3.1 & 1.0 & 1.3 & $-$1.5 \\
88 & 5 & \fpp{} & bfloat16 & 43 & 8 & -- & -- & 69.2 & 3.19 & 69.8 & 3.64 & 18.3 & $-$0.6 & 3.5 & 1.0 & 1.4 & $-$1.8 \\
\addlinespace
\multicolumn{18}{@{}l}{\sciqa{}, batch size 16 (checkpoints after updates 80 and 200 of 334)} \\
89 & 5 & \bfp{} & float32 & 42 & 4+4 & 68.0 & 1.74 & 70.6 & 0.64 & 69.6 & 1.45 & 6.5 & $-$3.7 & 4.4 & 0.9 & 2.0 & $-$1.3 \\
90 & 5 & \bfp{} & float32 & 43 & 4+4 & 67.9 & 1.02 & 71.0 & 1.22 & 69.6 & 0.94 & 5.5 & $-$4.9 & 4.2 & 0.5 & 2.0 & $-$1.7 \\
91 & 5 & \bfp{} & float32 & 44 & 4+4 & 71.4 & 0.77 & 70.2 & 1.35 & 69.8 & 1.43 & 5.5 & $-$1.8 & 3.4 & 0.9 & 2.3 & $-$1.7 \\
92 & 5 & \fpp{} & float32 & 42 & 4+4 & 60.6 & 8.98 & 70.6 & 13.36 & 71.6 & 12.46 & 41.8 & 17.7 & 7.8 & 5.3 & 5.6 & $-$3.5 \\
93 & 5 & \fpp{} & float32 & 43 & 4+4 & 62.3 & 8.51 & 66.7 & 12.55 & 70.4 & 12.13 & 42.3 & 13.4 & 9.5 & 4.6 & 5.0 & $-$2.1 \\
94$^\ast$ & 5 & \fpp{} & float32 & 44 & 4+4 & 66.1 & 7.95 & 54.6 & 14.81 & 63.9 & 14.49 & 51.4 & 18.9 & 9.3 & 5.4 & 5.2 & $-$3.2 \\
\midrule
\multicolumn{18}{@{}l}{\countdown{}, batch size 32 (checkpoints after updates 150 and 400 of 624)} \\
95 & 2.5 & \bfp{} & float32 & 42 & 4+4 & 62.4 & 0.39 & 64.9 & 0.23 & 66.0 & 0.07 & 0.7 & $-$0.6 & 0.5 & 0.3 & 0.3 & $-$0.8 \\
96 & 2.5 & \fpp{} & float32 & 42 & 4+4 & 71.4 & 2.53 & 76.9 & 4.47 & 83.6 & 3.71 & 12.4 & 6.1 & 2.1 & 1.6 & 2.3 & $-$2.1 \\
97 & 5 & \bfp{} & float32 & 42 & 4+4 & 62.5 & 4.97 & 67.9 & 6.97 & 68.7 & 7.44 & 31.8 & 11.0 & 0.6 & 1.2 & 1.6 & $-$1.5 \\
98 & 5 & \bfp{} & float32 & 43 & 4+4 & 61.5 & 1.78 & 68.6 & 1.26 & 69.5 & 1.47 & 1.7 & 4.9 & 0.7 & 0.6 & 1.7 & $-$0.9 \\
99 & 5 & \fpp{} & float32 & 42 & 4+4 & 70.0 & 12.71 & 83.7 & 16.77 & 86.6 & 16.04 & 40.1 & 40.2 & 5.5 & 7.1 & 6.3 & $-$3.1 \\
100 & 5 & \fpp{} & float32 & 43 & 4+4 & 70.9 & 14.11 & 84.7 & 16.17 & 86.9 & 16.26 & 38.4 & 45.7 & 3.7 & 6.5 & 6.1 & $-$2.9 \\
\bottomrule
 
  \end{tabular}
\end{table}

\section{Results at Every Scored Checkpoint}
\label{app:checkpoints}

\runin{Which checkpoints are scored.} A checkpoint is a copy of the weights that a run
saves during training (\cref{app:statistics}). Over the \numRuns{} runs we scored
\scoredSets{} sets of weights on the six benchmarks: the final model of each run, and
\scoredEarlier{} checkpoints before the end. Two checkpoints are scored in every run that
saved them: after updates 40 and 100 on \sciqa{} at the batch size of 32, after updates 80
and 200 at the batch size of 16, and after updates 150 and 400 on \countdown{}.
\cref{tab:runs-sft,tab:runs-lora,tab:runs-sdft} give the accuracy and what was lost at
these two and at the end. Our first runs saved a checkpoint every 100 updates, so
\scoredSecondOnly{} runs have only the second of the two: the \scoredSecondOnlySft{} SFT
runs on one machine, and the \scoredSecondOnlySdft{} SDFT runs on \sciqa{} at
$5\times10^{-5}$ with a batch size of 32. A further \scoredOthers{} checkpoints were
scored, most of them for a comparison at similar accuracy (\cref{tab:checkpoints-other}).

\begin{table}[t]
  \caption{The further scored checkpoints, by the run's number in
  \cref{tab:runs-sft,tab:runs-lora,tab:runs-sdft}: the update after which the checkpoint was
  saved, its accuracy on the new task, in percent, and what it had lost on the six-benchmark
  average, in points. $^\dagger$~For these two the record holds what the checkpoint kept
  more than the model that it was compared with. What it lost is that model's loss less
  this difference.}
  \label{tab:checkpoints-other}
  \centering
  \small
  \begin{tabular}{@{}rrrrc@{\hspace{3em}}rrrr@{}}
    \toprule
    Run & Update & Accuracy & Lost & & Run & Update & Accuracy & Lost \\
    \midrule
    4 & 20 & 52.1 & 1.28 &  & 60 & 300 & 74.6 & 0.46 \\
4 & 80 & 65.3 & 2.34 &  & 61 & 200 & 63.0 & 1.18 \\
8 & 60 & 66.5 & 4.70 &  & 61 & 300 & 75.2 & 0.84 \\
9 & 60 & 65.7 & 4.14 &  & 63 & 300 & 72.5 & 2.67 \\
11 & 60 & 63.7 & 2.04 &  & 65 & 60 & 55.4 & 0.18 \\
11 & 160 & 69.6 & 1.54$^\dagger$ &  & 71 & 120 & 63.9 & 4.53 \\
14 & 80 & 66.7 & 11.96 &  & 83 & 120 & 67.5 & 19.01 \\
16 & 120 & 66.1 & 12.30$^\dagger$ &  & 91 & 120 & 65.9 & 0.89 \\
23 & 240 & 64.3 & 12.72 &  & 92 & 160 & 68.0 & 12.19 \\
26 & 300 & 74.5 & 4.87 &  & 94 & 120 & 64.5 & 14.16 \\
32 & 200 & 55.2 & 20.06 &  & 94 & 160 & 66.9 & 15.04 \\
32 & 300 & 72.3 & 18.48 &  & 96 & 75 & 64.8 & 2.58 \\
33 & 200 & 62.3 & 18.50 &  & 96 & 100 & 70.1 & 2.41 \\
33 & 300 & 74.0 & 17.06 &  & 99 & 100 & 69.2 & 9.40 \\
45 & 60 & 64.7 & 1.59 &  & 99 & 200 & 77.5 & 16.22 \\
57 & 300 & 77.2 & 0.20 &  & 100 & 200 & 77.6 & 15.55 \\
59 & 200 & 71.2 & 0.71 &  &  &  &  &  \\
\bottomrule

  \end{tabular}
\end{table}

\runin{The two precisions at every scored checkpoint.} \cref{fig:checkpoints} draws the
scored checkpoints of full fine-tuning with SFT. In full fine-tuning, with SFT and with
SDFT, \orderedSettings{} settings were run in both precisions, where a setting is a task, a
method, a learning rate and a batch size. These settings account for \orderedSets{}
of the \scoredSets{} scored sets of weights, including final models. Checkpoints
from the same run are not independent. In each setting, the one with \fpp{} that had lost
least had still lost more than the one with \bfp{} that had lost most. The smallest such
distance is \orderedLeast{} points, for SDFT on \sciqa{} at $10^{-5}$. This comparison was
not planned. It is not at similar accuracy, and it has no interval and none of the three
phrases of \cref{sec:design}. In \orderedMixed{} of these settings the runs differ in
something else as well: in their machines, and with SDFT in the formats of the teacher
(\cref{tab:runs-sft,tab:runs-sdft}). The \heldStillRuns{} runs with weights held still are
not among these settings. The comparisons at similar accuracy are in
\cref{app:precision-detail,app:sdft-detail}.

\begin{figure}[t]
  \centering
  \includegraphics[width=\textwidth]{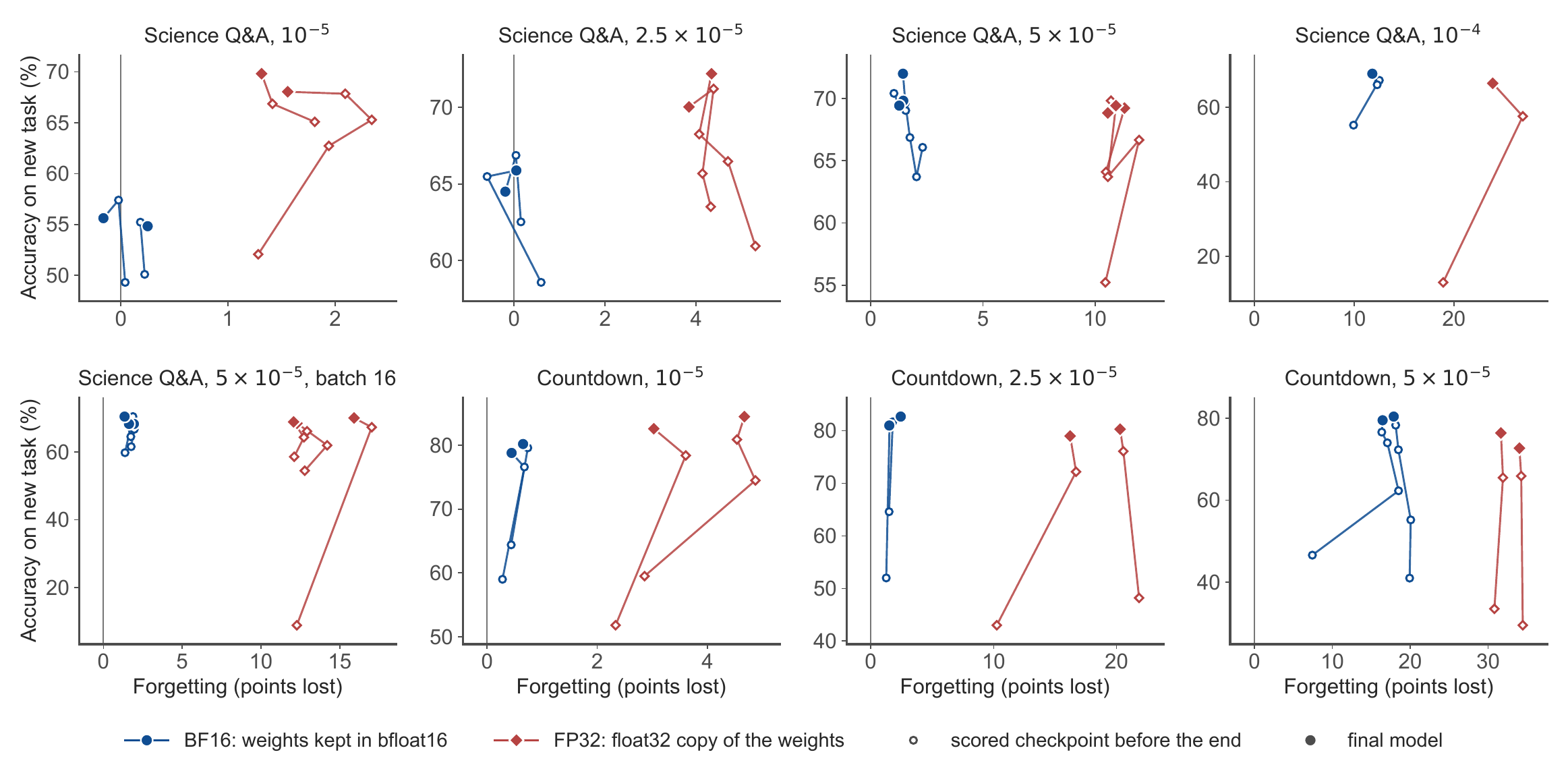}
  \caption{Every scored checkpoint of full fine-tuning with SFT, on the axes of
  \cref{fig:factors}: what the model had lost on the six-benchmark average, and its accuracy
  on the new task. A panel is one task, learning rate and batch size, which is 32 unless
  the panel says 16. A line joins the scored checkpoints of one run in the order of
  training, and ends at the run's final model. Every panel has its own axes. In every
  panel, each scored checkpoint with \fpp{} lies to the right of each scored checkpoint with
  \bfp{}. The path that begins at an accuracy of \spikeAccuracy\%, at the batch size of 16,
  is run~\runSpike{}, of which one update went wrong (see the text). The run at
  $5\times10^{-6}$ has no run with \bfp{} beside it and is not drawn.}
  \label{fig:checkpoints}
\end{figure}

\runin{Checkpoints with a low accuracy.} On \sciqa{}, \lowCheckpoints{} scored checkpoints
have an accuracy more than \lowWindow{} points under that of their run's final model. The
scorer reads an answer after its last answer tag (\cref{app:scoring}), so the form of the
answers can change a score as well as their content. In run~\runSpike{}, one update went
wrong: at update~\spikeUpdate{} the run logged a loss of \spikeLoss{} and a gradient norm
of \spikeNorm{}, where the run with \bfp{} on the same batches logged \spikeLossBf{} and
\spikeNormBf{}. After update~80, none of its \sciTestItems{} answers has a closing tag, and
\spikeRight{} are counted right. By update~\spikeRecovered{} the run had recovered, and its
final model has \spikeFinalRight{} answers right. The run is in every comparison that its
setting enters, and no comparison at similar accuracy takes its checkpoint after update~80.
In run~\runNamed{}, after update~100, \namedAnswers{} answers name the answer tag in their
reasoning. The scorer reads the text after the last tag, and counts \namedRight{} answers
right; the letter after the first tag is right in \namedFirst{}. Run~\runDip{} has
\dipRight{} answers right after update~40, fewer than the starting model's
\sciUntouchedRight{}, and \dipFinalRight{} at its end. Its record gives no cause. One final
model also lost the form of its answers: in run~\runNoTag{}, \sdftSeedNoTag{} of the
\sciTestItems{} final answers have no answer tag (\cref{app:sdft-detail}).

\section{Details of the Two Ablations}
\label{app:ablations}

\begin{table}[t]
  \caption{The freezing test: SDFT on \sciqa{} at $5\times10^{-5}$ with a batch size of 32,
  one run a cell. What each setting lost on the six-benchmark average, in points; its
  accuracy on \sciqa{}; and how far its weights moved: the Euclidean size of the change of
  all weights over that of the starting weights, after rounding to bfloat16. The weights
  held still are \freezeShare\% of the model.}
  \label{tab:freezing}
  \centering
  \small
  \begin{tabular}{@{}lrrrrrr@{}}
    \toprule
     & \multicolumn{2}{c}{Lost} & \multicolumn{2}{c}{Accuracy (\%)} & \multicolumn{2}{c}{Weights' move (\%)} \\
    \cmidrule(lr){2-3}\cmidrule(lr){4-5}\cmidrule(l){6-7}
    Setting & Seed 42 & Seed 43 & Seed 42 & Seed 43 & Seed 42 & Seed 43 \\
    \midrule
    Every weight trained, \fpp{} & 7.08 & 9.42 & 69.4 & 70.4 & 1.28 & 1.32 \\
As many random weights held still, \fpp{} & 3.13 & 3.64 & 68.6 & 69.8 & 0.81 & 0.80 \\
The weights of $2^{-7}$ or more held still, \fpp{} & 2.46 & 1.86 & 70.4 & 69.4 & 0.78 & 0.79 \\
Every weight trained, \bfp{} & 1.24 & 1.01 & 71.2 & 70.0 & 0.65 & 0.63 \\
\bottomrule

  \end{tabular}
\end{table}

\begin{table}[t]
  \caption{The reset test: each edit undoes part of the weight change in the same model
  trained with SDFT and \fpp{} on \sciqa{} at one seed. ``Change kept'' is the share of
  the model's summed squared change; for the random choice it is the expected share.}
  \label{tab:reset}
  \centering
  \small
  \begin{tabular}{@{}lrrr@{}}
    \toprule
    Model & Change kept (\%) & \sciqa{} (\%) & IFEval (\%) \\
    \midrule
    The model trained with \fpp{}, unedited & 100 & 69.4 & 37.5 \\
The changes of its weights of $2^{-7}$ or more undone & 40 & 64.5 & 58.2 \\
The changes of as many random weights undone & 42 & 58.8 & 59.3 \\
Only the changes of its weights of $2^{-7}$ or more kept & 60 & 64.7 & 50.8 \\
The starting model & 0 & 32.3 & 73.9 \\
\bottomrule

  \end{tabular}
\end{table}

\begin{table}[t]
  \caption{How far the weights moved beside what was lost: full fine-tuning with SFT on
  \sciqa{} at a batch size of 32, one run a row. The rows are in the order of how far the
  weights moved, measured as in \cref{tab:freezing}. ``Lost'' is in points of the
  six-benchmark average, and a negative number is a gain.}
  \label{tab:distance}
  \centering
  \small
  \begin{tabular}{@{}llrrrr@{}}
    \toprule
    Precision & Learning rate & Seed & Weights' move (\%) & Lost & Accuracy (\%) \\
    \midrule
    \bfp{} & $10^{-5}$ & 42 & 0.15 & 0.25 & 54.8 \\
\bfp{} & $10^{-5}$ & 43 & 0.15 & $-$0.16 & 55.6 \\
\fpp{} & $5\times10^{-6}$ & 42 & 0.21 & 0.43 & 67.9 \\
\fpp{} & $10^{-5}$ & 42 & 0.37 & 1.56 & 68.0 \\
\fpp{} & $10^{-5}$ & 43 & 0.38 & 1.31 & 69.8 \\
\bfp{} & $2.5\times10^{-5}$ & 42 & 0.38 & 0.05 & 65.9 \\
\bfp{} & $2.5\times10^{-5}$ & 43 & 0.39 & $-$0.19 & 64.5 \\
\fpp{} & $2.5\times10^{-5}$ & 42 & 0.83 & 4.34 & 72.2 \\
\fpp{} & $2.5\times10^{-5}$ & 43 & 0.84 & 3.84 & 70.0 \\
\bfp{} & $5\times10^{-5}$ & 42 & 0.91 & 1.44 & 72.0 \\
\fpp{} & $5\times10^{-5}$ & 42 & 1.66 & 10.93 & 69.4 \\
\bfp{} & $10^{-4}$ & 42 & 2.47 & 11.81 & 69.0 \\
\fpp{} & $10^{-4}$ & 42 & 3.33 & 23.88 & 66.5 \\
\bottomrule

  \end{tabular}
\end{table}

\runin{Which weights move.} Across the \precPairs{} matched full SFT pairs, the
share of final weights that differed from the start was \changedPairsBfMin\% to
\changedPairsBfMax\% with \bfp{} and \changedPairsFpMin\% to \changedPairsFpMax\%
with \fpp{}, comparing both in bfloat16. A weight may move and return to its initial value.

In \cref{fig:why} (left), at $5\times10^{-5}$, \changedSmallBf\% of weights
below $2^{-7}$ in magnitude changed with \bfp{} and \changedSmallFp\% with
\fpp{}. For larger weights the shares were \changedLargeBf\% and \changedLargeFp\%.
The larger the learning rate, the larger the weights that changed with \bfp{}.
At $10^{-5}$, $2.5\times10^{-5}$ and $10^{-4}$, the shares that changed among
weights of magnitude at least $2^{-7}$ were zero, \changedLargeMidBf\% and
\changedLargeHighBf\% with \bfp{}, versus \changedLargeLowFp\%, \changedLargeMidFp\%
and \changedLargeHighFp\% with \fpp{}. Both ablations use SDFT at $5\times10^{-5}$
and batch size 32. In one \bfp{} SDFT run at this setting, \sdftBfBandChanged\% of
weights from $2^{-7}$ to $2^{-6}$ changed, and none of the larger ones.

\runin{The freezing test.} Over two seeds (\cref{sec:why,tab:freezing}), we saw
no difference in accuracy from either freeze. Freezing random weights closed
\freezeRandomShare\% of the \freezeGap{}-point gap between normal \fpp{} training
and the \bfp{} reference; freezing the largest closed \freezeLargeShare\%.
The teacher's scores were in float32 with \bfp{} and bfloat16 in all three
\fpp{} settings. Only the separate comparison in \cref{app:sdft-detail} holds
their format fixed across student precisions at this setting. The random freeze
reduced forgetting by \readFreezeRandom{} points, below the two-seed threshold of
\freezeRuleBar{}. At both seeds, the further the weights moved, the more the model
forgot. The two freezes moved the weights almost equally far.

\runin{The reset test.} \cref{tab:reset} gives each edited model. The edit of the largest
weights keeps \resetKeptLarge\% of the model's change, and the edit of as many random weights
is expected to keep \resetKeptRandom\%. On IFEval the two edited models score
\resetLarge\% and \resetRandom\%, where the unedited model scores \resetUnedited\% and the
starting model \resetUntouched\%. Undoing a part of the
change also costs accuracy on \sciqa{}. On IFEval the two choices differ by
\readResetBetween{} points, an interval that includes zero. Over the unedited model and the
three edited ones, a model lost \resetPerTenthLow{} to \resetPerTenthHigh{} points of IFEval
for each tenth of the change that it kept.

\runin{Distance and loss.} \cref{tab:distance} compares the size of the weight
change with forgetting in the \distRuns{} full SFT runs of the \sciqa{} learning-rate
control. With \fpp{}, larger moves meant more forgetting at every step of the
learning rate at each seed. With \bfp{} this holds from
$2.5\times10^{-5}$ up, and the runs at the two lowest rates all lost under \distLowBound{}
points. Across the precisions the distance does not order the runs. With \bfp{} at
$5\times10^{-5}$ the weights moved \distBfMoved\%, and with \fpp{} at $2.5\times10^{-5}$
they moved \distFpMoved\%, at seed 42. The two final models are \distAnswersApart{} answer
apart, and they lost \distBfLostExact{} and \distFpLostExact{} points. With \fpp{} at
$10^{-5}$ and \bfp{} at $2.5\times10^{-5}$ the weights moved \distLowFpMoved\% and
\distLowBfMoved\% at seed 42, and the runs lost \distLowFpLost{} and \distLowBfLost{}
points. At seed 43 they moved \distLowFpMovedOther\% and \distLowBfMovedOther\%, and the
first lost \distLowFpLostOther{} points where the second gained \distLowBfGainedOther{}. In
this pair the model trained with \fpp{} has \distLowAnswersApart{} and
\distLowAnswersApartOther{} more answers right, so the two are not at similar accuracy. And
\bfp{} at $5\times10^{-5}$ lost about as much as \fpp{} at $10^{-5}$, with a higher
accuracy, though its weights moved \distTimes{} times as far. Within each of these pairs
the learning rate differs too. So how far the weights move does not account for the whole
effect of the precision. That the distance moved in weight space does not by itself predict
forgetting is reported by \citet{jin2026predicts} for LoRA fine-tuning across optimizers.

\runin{Beside earlier work.} \citet{aguilar2026guarded} trained a smaller model
with stochastic rounding and froze feed-forward weights above an estimated
rounding threshold. As in our study, retention improved but the advantage over
random masks of the same size was uncertain. His mask recovered about a seventh
of the loss from full fine-tuning, and freezing our largest weights recovered about
three quarters. The share frozen, model, method, task, learning rate and training
length all differed.

\end{document}